\documentclass{article} 
\usepackage{iclr2027_conference,times}
\usepackage{url}
\usepackage{graphicx}
\usepackage{booktabs}
\usepackage{amsmath,amssymb,amsfonts}
\usepackage{microtype}
\usepackage{xcolor}
\usepackage{float}
\usepackage{hyperref}
\usepackage{cleveref}

\iclrfinalcopy 

\title{Decoder-Predicted Skip Alignment for Multiscale Dynamics with Advection}

\author{
  Alexander Khrabry\\
  Princeton University \\
  Princeton, NJ \\
  \texttt{akhrabry@princeton.edu}
  \And
  Igor Kaganovich \\
  Princeton Plasma Physics Laboratory \\
  Princeton, NJ \\
  \texttt{ikaganov@pppl.gov}
}

\hypersetup{ pdftitle={}, pdfauthor={Alexander Khrabry}, pdfsubject={}, pdfkeywords={}, pdfcreator={}, pdfproducer={} }

\begin{document}

\maketitle

\begin{abstract}
A central challenge in learning the dynamics of turbulence is its multiscale nature: accurate prediction requires accounting for interactions across features of vastly different scales. Hierarchical multiresolution encoder–decoder architectures, such as convolutional U-Nets or Swin U-Nets, efficiently learn multiscale interactions by processing features at corresponding scale levels while maintaining a computational cost that scales linearly with system size. Skip connections transfer same-scale information from the encoder to the decoder. However, in time-dependent flows, advection transports structures between the input and prediction times. Encoder features derived from the input can therefore become spatially misaligned with decoder features used to reconstruct the future state. Because conventional skip connections fuse features at matching grid indices, this misalignment can hinder the transfer of relevant fine-scale information. We address this spatial mismatch directly by introducing decoder-predicted displacement fields that warp encoder feature maps, spatially aligning them with the decoder features before fusion through skip connections. We tested this proposed skip alignment on two 2D turbulent systems and one 3D system with advection across settings with single-state and multiple future-state predictions, as well as data-supervised and equation-supervised training. Skip alignment substantially reduces rollout error and enables efficient PDE training on Kolmogorov flow without data supervision. For data-supervised Kolmogorov-flow forecasting, it reduces model rollout error by up to a factor of four, and an aligned model with 16 hidden channels outperforms an unaligned model with 64 channels. 

\textit{Code for the skip-aligned models is available upon request.}
\end{abstract}

\vspace{\baselineskip}

\section{Introduction}
\label{sec:introduction}

Fast prediction of unsteady turbulent dynamics is important for engineering flows, weather and climate forecasting \citep{kochkov2021mlcfd,lam2023graphcast,kochkov2024neuralgcm}, and low-temperature and fusion plasma modeling \citep{faraji2025plasma,clavier2025gait}. These applications motivate learned surrogate models that efficiently predict a system’s evolution from an initial state. A central challenge is the multiscale nature of turbulence: accurate prediction requires accounting for interactions across vastly different spatial and temporal scales. Numerical simulations must resolve the smallest relevant scales in both space and time, making them computationally expensive \citep{moin1998dns}. This cost strengthens the demand for efficient surrogates while often limiting the quantity, spatial resolution, or temporal sampling of available training data. Effective surrogates must therefore learn from limited or coarsely resolved data and support stable autoregressive rollouts that accurately predict instantaneous fields over short horizons and faithfully reproduce the system’s statistics over long horizons \citep{kochkov2021mlcfd,schiff2024dyslim,khrabry2026heap}.

\textbf{Learning multiscale dynamics: the efficiency and bottleneck of hierarchical models.}
Global self-attention can capture interactions across spatial scales, but attending over all ($N$) spatial grid points incurs ($O(N^2)$) computational cost \citep{vaswani2017attention} (assuming fixed token size). Fourier neural operators (FNOs) model global interactions through spectral operations at ($O(N\log N)$) cost \citep{li2021fno}, but can oversmooth predictions and fail to capture local details \citep{liu2024localized}; their periodic spectral representation can also complicate the treatment of non-periodic boundaries. Hierarchical multiresolution encoder–decoder architectures offer an efficient alternative. Examples include convolutional U-Nets \citep{ronneberger2015unet}, used in PDE-Refiner \citep{lippe2023pderefiner}, and architectures based on shifted-window attention \citep{liu2021swin,cao2023swinunet}, used in Poseidon and PDE-Transformer \citep{herde2024poseidon,holzschuh2025pdetransformer}. With fixed depth, channel widths, and kernel or window sizes, these architectures have computational cost linear in $N$. Their multiresolution structure provides a useful inductive bias for multiscale dynamics: fine-scale information is processed locally, while coarser representations facilitate communication over larger spatial distances. Distant fine-scale features can thus exchange information through coarser representations without explicit all-to-all interactions at the finest resolution.

The encoder processes current-time inputs and progressively reduces spatial resolution, while the decoder restores it to predict future fields. At each resolution level, convolutions or windowed attention learn interactions within local neighborhoods, while downsampling and upsampling operations transfer information between levels. Same-resolution skip connections supply encoder features to the decoder to help recover fine spatial details. However, in time-dependent flows, advection transports structures between the input and prediction times. Encoder features derived from the input can therefore be spatially misaligned with decoder features used to reconstruct the future state, particularly when structures move by several grid cells during a prediction interval. Because conventional skip connections fuse features at matching grid indices, this misalignment can hinder the transfer of relevant fine-scale information. SineNet identifies temporal misalignment in skip connections as a major limitation of U-Net forecasting and mitigates it by distributing temporal evolution across multiple U-Net stages \citep{zhang2024sinenet}. We address the spatial mismatch directly by introducing decoder-predicted displacement fields that warp encoder feature maps to spatially align them with the decoder features before fusing through skip connections. Our intuition is that, as the decoder progressively reconstructs the future state, its coarse-resolution features provide context about how structures have moved since the input time. At each up-sampling step, these features are used to predict displacement maps for the skip connection at the next (finer resolution) level. These skip-alignment maps specify where to sample the corresponding input-time encoder features before fusing them with the up-sampled decoder features.

\textbf{Physics-informed training from incomplete data.}
Available training data may be spatially coarse, irregularly sampled in time, or separated by long temporal intervals, yielding few or no current–future state pairs at the spatial and temporal resolutions required for supervised training. Physics-informed learning addresses this limitation by incorporating the governing equations into the training objective, thereby reducing reliance on solver-generated or experimental data \citep{raissi2019pinn,zhu2019physicsconstrained}. This principle enables models to learn temporal evolution from current states without paired future-state targets \citep{geneva2020autoregressive,li2021pino}. Going further, \citet{wandel2021learning} demonstrate training without any precomputed simulation data, using pure equation-based supervision rather than data supervision. Their method maintains a pool of input states that are progressively advanced using the model’s own predictions, with each state advanced by one time step per training epoch. Building on this approach, we develop a training scheme that uses spatially coarse current-time observations and supervision from the governing equations, without paired future-state targets. The proposed skip alignment is crucial for accurate prediction in this challenging regime and provides further improvements under conventional data-supervised training.

\textbf{Our contributions:}
1) We introduce decoder-predicted skip alignment to resolve the spatial mismatch between input-time encoder features and future-oriented decoder features in hierarchical architectures for forecasting advective systems. Skip alignment improves accuracy across convolutional and Swin-based backbones, particularly when multiple future time steps are predicted per model call. For data-supervised Kolmogorov-flow forecasting, it reduces prediction error by up to a factor of four, and an aligned model with 16 hidden channels outperforms an unaligned model with 64 channels.

2) We also train skip-aligned hierarchical models using combined data–equation supervision without future-state targets and full equation supervision. Predicting intermediate states within a fixed outer forecast interval reduces temporal discretization error and lowers prediction error in skip-aligned models: increasing the number of subintervals from one to eight lowers the 64-step rollout error of the aligned convolutional model on Kolmogorov flow by more than 40\%. The corresponding unaligned model does not benefit from temporal refinement and, at eight subintervals, produces 203\% larger seed-mean error (111\% larger best-seed error). Skip alignment also enables effective training from highly reduced-resolution data. Replacing 64×64 training fields with 2×2 block averages increases the best 64-step rollout error by only 17\%; reducing each field to its spatial mean increases it by only 62\%.

\section{Related work: advective transport in surrogate models}
\label{sec:related_work}

Several recent surrogate architectures incorporate transport-aware mechanisms, but at different locations within the network. Here, we summarize the closest approaches and contrast them with our skip-alignment method. Appendix~\ref{app:expanded_related_work}
discusses related work on learned feature alignment, temporal querying,
and equation-supervised learning from incomplete observations.

\textbf{SineNet} \citep{zhang2024sinenet} identifies temporal misalignment between encoder and decoder features in U-Net skip connections as an important source of forecasting error. It mitigates this issue by stacking multiple U-shaped blocks, termed \emph{waves}, so that features evolve progressively and undergo less temporal evolution within each wave. In contrast, we learn spatial correspondence directly at each skip connection within a single encoder--decoder hierarchy.

\textbf{ADRNet} \citep{zakariaei2024advection} evolves hidden features through sequential reaction, advection, and diffusion updates motivated by operator splitting. Its advection component uses learned semi-Lagrangian warping to transport these features. The architecture performs a sequence of full-resolution updates and is therefore closer to a residual network than to a multiresolution U-Net. Its warping advances the hidden state at each step, whereas ours aligns encoder features with the receiving decoder representation.

\textbf{FLOWERS} \citep{muser2026flowers} uses multi-head warping as its principal spatial-mixing operation. Each head predicts a displacement field and samples transformed features at the displaced coordinates. Warp-based residual blocks replace conventional resolution-preserving convolutional blocks within a U-Net-like multiscale hierarchy. Thus, warping mediates spatial communication throughout the network, whereas we apply it selectively at skip connections while retaining conventional within-stage processing.

\textbf{Advectra} \citep{koren2026advectra} addresses transport by learning a regularized kinematic coordinate map that separates the source and target coordinate systems. The resulting approximately co-moving latent frame supports asymmetric input aggregation and output reconstruction, together with geometry-aware ordering of latent state-space updates. Advectra therefore modifies the global latent representation rather than aligning same-resolution features at skip connections. We could not identify an official public implementation and therefore omit it from our experimental comparison.

\section{Method}
\label{sec:method}
\begin{figure*}[t]
\centering
\scalebox{1}[0.95]{ \includegraphics[width=\textwidth]{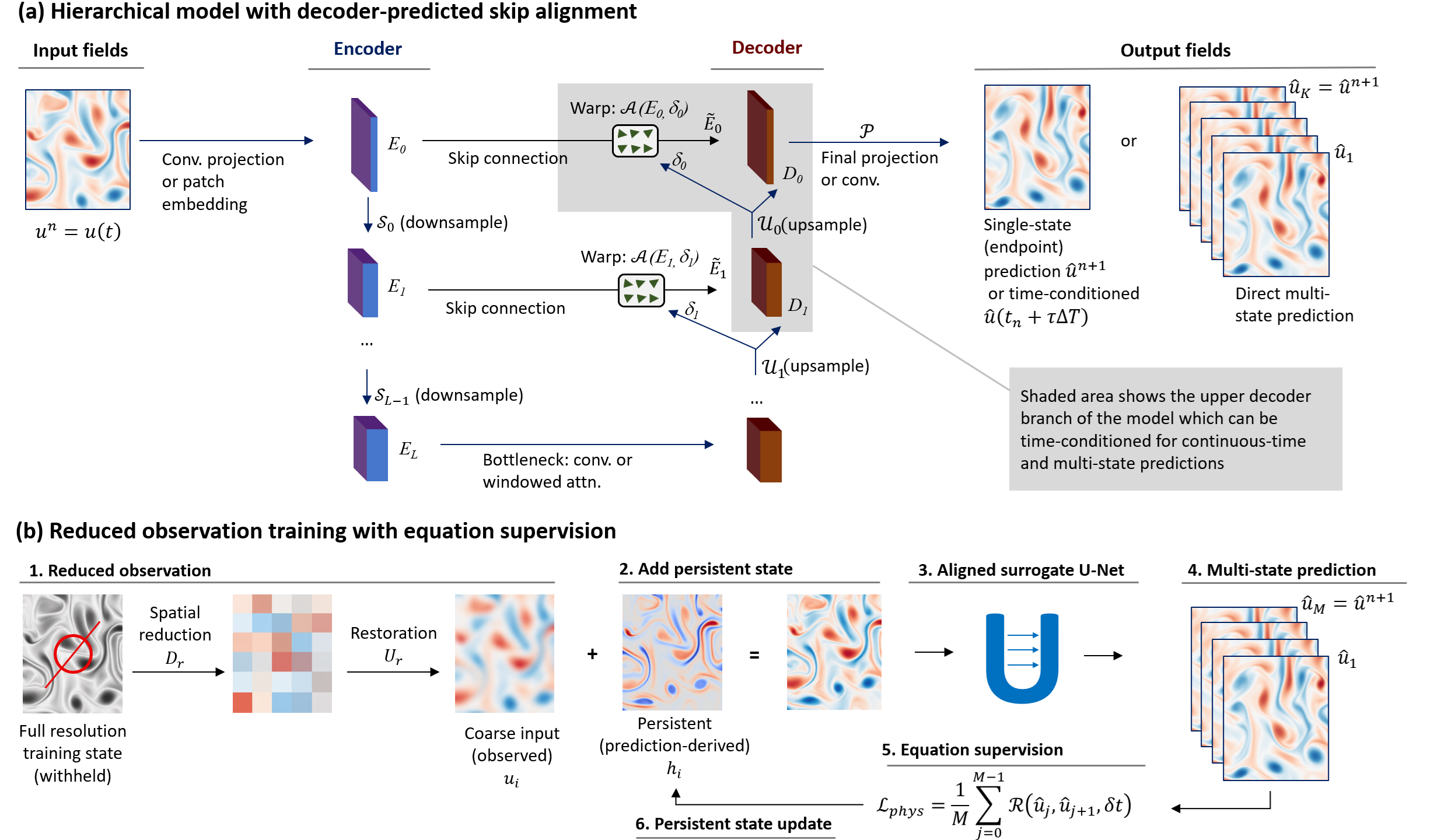} }
    \caption{Overview of the spatially aligned and temporally resolved surrogate and its equation-supervised training regimes.}
    \label{fig:method_overview}
\end{figure*}

Figure~\ref{fig:method_overview} summarizes the method. Decoder-predicted warping aligns each input-time encoder skip with a future-oriented decoder representation. Direct or queried-time output produces states inside a larger outer interval, and adjacent states define shorter intervals for equation supervision. When training observations are spatially reduced, prediction-derived fine-detail states supply missing spatial content. Secondary variants and implementation details appear in the appendices.

\subsection{Spatially aligned hierarchical surrogate}
\label{sec:alignment}
Let $E_\ell$ and $D_\ell$ denote the encoder and decoder representations at resolution level $\ell$, with $\ell=0$ corresponding to the finest resolution. Each encoder and decoder stage preserves spatial resolution using padded stride-1 convolutions in conventional U-Nets or blocks that alternate between regular and shifted-window self-attention in Swin U-Nets \citep{liu2021swin}. We use circular padding for convolutions on periodic domains and zero padding on bounded, nonperiodic domains.
At resolution level $\ell$, conventional skip connections in both architectures fuse the input-time encoder representation $E_\ell$ directly with the corresponding future-oriented decoder representation. In our models, the upsampling operator $\mathcal U_\ell$ produces both the decoder representation $D_\ell$ and a bounded displacement field $\delta_\ell$. The alignment operator $\mathcal A$ uses this field to resample $E_\ell$:
\begin{equation}
 (D_\ell,\delta_\ell)=\mathcal U_\ell(D_{\ell+1}),\qquad
 \widetilde E_\ell(\mathbf{x})=\mathcal A(E_\ell,\delta_\ell)(\mathbf{x})=E_\ell\!\left(\mathbf{x}+\delta_\ell(\mathbf{x})\right),
 \label{eq:skip_alignment}
\end{equation}
We then fuse the aligned encoder representation $\widetilde E_\ell$ with $D_\ell$ before the decoder block at level $\ell$. The intuition is that the decoder can use future-oriented information from the bottleneck and coarser decoder stages to infer where to sample relevant input-time features.
Our main models predict independent displacement fields for each latent channel at every skip connection. Additionally, we perform three ablations: a spatially shared displacement field, for which all channels at a given resolution sample from the same locations; encoder-predicted alignment, $\delta_\ell=h_\ell(E_\ell)$, which tests whether correspondence can be inferred without access to the future-oriented decoder representation; and alignment restricted to the finest-resolution skip connection. Parameterization, initialization, interpolation, boundary handling, and complete ablation definitions are provided in Apendix~\ref{app:alignment_implementation}.

\subsection{Temporally resolved prediction}
\label{sec:temporal_method}
Let $u^n=u(t_n)$ denote the current state and $\Delta t_{\mathrm{data}}$ the interval between stored fields. One invocation spans $\Delta T=N_{\mathrm{out}}\Delta t_{\mathrm{data}}$; we separate this outer interval from the temporal spacing of states returned inside it. We consider two output parameterizations:
\begin{equation}
 \mathcal P(D_0)\longrightarrow[\widehat u_1,\ldots,\widehat u_K],\qquad
 \widehat u(t_n+\tau\Delta T)=\mathcal G_\theta(u^n,\tau),\quad \tau\in(0,1].
 \label{eq:temporal_outputs}
\end{equation}
Direct multi-state prediction jointly emits $K$ states at prescribed offsets through one final projection. Queried-time prediction instead returns the state associated with a supplied offset $\tau$. Direct output is efficient when required times are fixed, whereas queried-time conditioning provides one shared parameterization across requested offsets. Repeating the complete hierarchy for every query would remove much of this computational benefit. We therefore use late conditioning: the encoder, bottleneck, and lower decoder construct one query-independent multiscale representation, while the upper decoder branch is reevaluated for each offset. The query modulates normalized upper-decoder features through feature-wise affine conditioning \citep{huang2017adain}. At the finest time-conditioned upsampling stage, we use separate displacement fields to warp the encoder skip feature and the upsampled decoder feature, aligning both to the requested forecast time $\tau$ before fusion. Conditioning only the upper branch allows us to reuse the multiscale trunk while adapting the fine-scale alignment to the forecast times $\tau$.
For an ordered sequence of query times $0=\tau_0<\cdots<\tau_K=1$, with $\widehat u_0=u^n$, only the final prediction $\widehat u_K$ serves as input to the next autoregressive call. Intermediate predictions are retained as trajectory outputs or used to form pairs of adjacent states for equation supervision. To process multiple query times in parallel, we expand the shared features along a query dimension and fold that dimension into the batch dimension. To reduce training cost further, we sample one query time per batch element, without replacement within each batch. At evaluation, we use the full requested sequence. Appendix~\ref{app:time_conditioning_details} details the tensorization, temporal sampling, conditioning variants, and displacement parameterization.

\subsection{Temporally resolved equation supervision without future targets}
\label{sec:physics_method}

We use the temporally resolved prediction scheme described above to train without paired future targets. Given a current state, the model predicts one or more future states. The training loss penalizes the spatially and temporally discretized PDE residual evaluated over successive pairs of states, starting with the supplied current state and the first prediction.
For a fixed prediction horizon, a residual evaluated across a single full-size future time step may not resolve the nonlinear evolution between its endpoints. We therefore use intermediate predictions to evaluate equation consistency over shorter adjacent intervals. Dividing each stored-data interval into $M$ subintervals gives:
\begin{equation}
 K=N_{\mathrm{out}}M,\qquad \delta t=\frac{\Delta t_{\mathrm{data}}}{M}=\frac{\Delta T}{K}.
 \label{eq:internal_dt}
\end{equation}
After prepending the supplied state as $\widehat u_0=u^n$, the objective is
\begin{equation}
 \mathcal L_{\mathrm{phys}}=\frac{1}{K}\sum_{j=0}^{K-1}\mathcal R(\widehat u_j,\widehat u_{j+1},\delta t),
 \label{eq:physics_loss}
\end{equation}
where $\mathcal R$ is a system-specific discrete residual. Increasing $M$ refines the generated trajectory used by the objective while leaving $\Delta T$ unchanged. Thus, temporal refinement neither requires more complete encoder--decoder invocations nor turns the model into an ordinary surrogate with a smaller outer step; one invocation represents its internal evolution more explicitly. We use a Crank--Nicolson-type discretization, evaluating temporal differences between adjacent predictions and spatial terms at the midpoint state~\citep{crank1947practical}; see Appendix~\ref{app:systems} for details. To reduce training cost, we sample one pair of adjacent time indices $(j,j+1)$ per batch element, without replacement within each batch, and evaluate the PDE residual only for the corresponding pair of states.
Training data is only used to provide current states from which generated evolution begins, while future states are used only for evaluation.

\subsection{Training from low-resolution observations}
\label{sec:reduced_method}

Assume that only low-resolution training data is available. Let $u_i^{r}$ denote a low-resolution training observation $i$, where $i$ identifies the source trajectory and starting-time index. Because the training datasets we use from literature contain high-resolution solver-generated states, we emulate low-resolution observations by applying average pooling $\mathcal D_r$ to the corresponding ground-truth full-resolution state $u_i$, reducing its resolution by a factor $r$ in each spatial direction. Because the model operates on the full-resolution grid, we interpolate $u_i^{r}$ back to this grid using $\mathcal U_r$. This restoration recovers the required tensor dimensions but not the spatial information removed by pooling. Each training example is additionally associated with a fine-detail state $h_i$, initialized to a spatially uniform zero field, except in the limiting $1\times1$ of complete spatial-resolution loss, where it is initialized with low-amplitude Gaussian noise:
\begin{equation}
 u_i^{r}=\mathcal D_r(u_i),\qquad
 u_i^{\mathrm{restored}}=\mathcal U_r(u_i^{r}),\qquad
 h_i^{\mathrm{init}}\in\{0,\epsilon_i\},\quad
 \epsilon_i\sim\mathcal N(0,\sigma_{\mathrm{init}}^2 I).
 \label{eq:coarse_observation}
\end{equation}

At each epoch, we construct the input for training example $i$ by adding its associated fine-detail state $h_i$ to the spatially restored observation $u_i^{\mathrm{restored}}$. After the model update, we refresh $h_i$ using the high-frequency component of the prediction $u_i^{\mathrm{pred}}$, defined as the residual between the prediction and its downsampled-and-restored counterpart. An optional relaxation parameter $\alpha$ controls the update rate; we use $\alpha=1$ by default:
\begin{equation}
 u_i^{\mathrm{inp}}=u_i^{\mathrm{restored}}+h_i,\qquad
 h_i\leftarrow \alpha(u^{\mathrm{pred}}-\mathcal U_r\mathcal D_r(u^{\mathrm{pred}})) + (1-\alpha)h_i.\qquad
 \label{eq:unresolved_cache}
\end{equation}

The fine-detail states ${h_i}$ are detached and updated outside the computation graph. They supply the missing fine-detail component  when the corresponding training example is revisited during training. In the limiting case of reduction to a $1\times1$ grid, the reduced observation contains only the spatial mean, which is zero for the systems considered here. The model input is determined entirely by $h_i$, which is updated directly from the model prediction at each training step. In this case, a small white-noise perturbation only initiates symmetry breaking; subsequent unresolved structure develops naturally from equation-constrained model predictions. Reduction and restoration, cache-update schedules, temporal curricula, noise, and controls are detailed in Appendix~\ref{app:reduced_observation_details}.

\section{Experimental Setup}
\label{sec:experimental_setup}

\textbf{Systems.}
We evaluate three systems with multiscale advective dynamics. Two-dimensional Kolmogorov flow obeys the incompressible Navier--Stokes equations in vorticity form, with sinusoidal forcing and linear drag. We use a Reynolds number of $\mathrm{Re}=1000$, a forcing wavenumber of $n_f=8$, and a drag coefficient of $\gamma=0.1$. The dataset contains independently initialized trajectories represented by scalar vorticity on a periodic $256\times256$ grid. Two-dimensional Hasegawa--Wakatani (HW) turbulence obeys the modified Hasegawa--Wakatani equations, with resistive coupling restricted to nonzonal modes. We use a coupling coefficient of $\alpha=0.1$, a background density-gradient parameter of $\kappa=0.5$, and hyperdiffusion coefficients of $D_n=D_\omega=10^{-4}$. The state contains density and electrostatic potential on a periodic $256\times256$ grid. The training and test sets consist of nonoverlapping time segments from a single statistically developed simulation. Three-dimensional buoyant smoke obeys the incompressible Navier--Stokes equations coupled to a scalar advection equation. The smoke density drives vertical buoyancy with coefficient $\eta=0.5$, and the kinematic viscosity is $\nu=0.003$. The dataset from \citet{li2023factformer} contains transient trajectories of smoke rising in a closed domain, with scalar smoke density and three velocity components on a $64^3$ grid. We report rollout errors over 64 steps for Kolmogorov flow and 16 steps for HW turbulence. Appendix~\ref{app:systems} describes the benchmark equations, datasets, and evaluation protocols. Appendix~\ref{app:smoke_data} gives the details of the 3D smoke benchmark.

\textbf{Models and baselines.}
We evaluate convolutional and Swin U-Nets with and without skip alignment. The models are matched in width, depth, optimization, data partition, temporal output parameterization, and random seed, isolating the effect of skip alignment. Our baselines include three advection-aware models (SineNet, FLOWERS, and ADRNet), a Fourier neural operator (FNO), and a vision transformer (ViT). Appendix~\ref{app:experimental_protocol} provides model and training details.

\textbf{Selection and replication.}
Learning rates are selected under a common validation protocol separate from final reporting. Reported results use seeds 2, 12, and 22, each determining model initialization and a trajectory or temporal-segment partition shared across directly compared configurations. Variation across the three runs therefore reflects both optimization and partition sensitivity.

\textbf{Evaluation.}
Relative $L_2$ errors are normalized per state channel and averaged across channels and test samples. Forecasts are autoregressive; multi-state models retain all returned states for evaluation, but only each block’s final state initializes the next invocation. Results report the seed mean (filled markers), best-seed (open stars), and sample standard deviation over the three seeds. Long-rollout spectra are computed separately for each held-out trajectory before averaging. Partition records, timing, and complete descriptions of the metrics appear in Appendix~\ref{app:experimental_protocol}.

\section{Results and Discussion}
\label{sec:results}

\subsection{Effects of skip-alignment in data-supervised training}
\label{sec:aligned_data_supervised}

We first assess how skip alignment affects forecast accuracy and computational cost across a range of prediction intervals, using models that predict a single future state per call. On Kolmogorov flow, 3D buoyant smoke, and Hasegawa--Wakatani (HW) turbulence, adding skip alignment to U-Nets at fixed width reduces rollout error by tens of percent, with a moderate increase in computational cost. Ablations in Appendix~\ref{app:alignment_design_ablation} show that per-channel displacement fields reduce rollout error relative to channel-shared fields and that alignment at every resolution improves accuracy relative to alignment at the finest resolution alone.

Second, we examine whether a model can efficiently advance the system over a longer interval in a single call while also predicting the intermediate states. For a fixed interval per call, predicting intermediate states incurs a modest accuracy penalty relative to predicting only the final state. Skip alignment largely offsets this penalty. Aligned models that predict intermediate states match or outperform unaligned models that predict only the final state on Kolmogorov flow and 3D buoyant smoke, and achieve comparable accuracy on HW turbulence.

We next vary model size within each architecture to trace the trade-off between rollout error and training cost. We compare the resulting curves across a broader set of architectures, including transformers, Fourier neural operators, and advection-aware models. The aligned U-Net offers a more favorable trade-off across the configurations tested.
Finally, we assess how closely the learned displacements reflect physical advection in Kolmogorov flow and HW turbulence by comparing them with advective displacements estimated from the governing equations.

\begin{figure*}[hbt!]
\centering
\includegraphics[width=\textwidth]{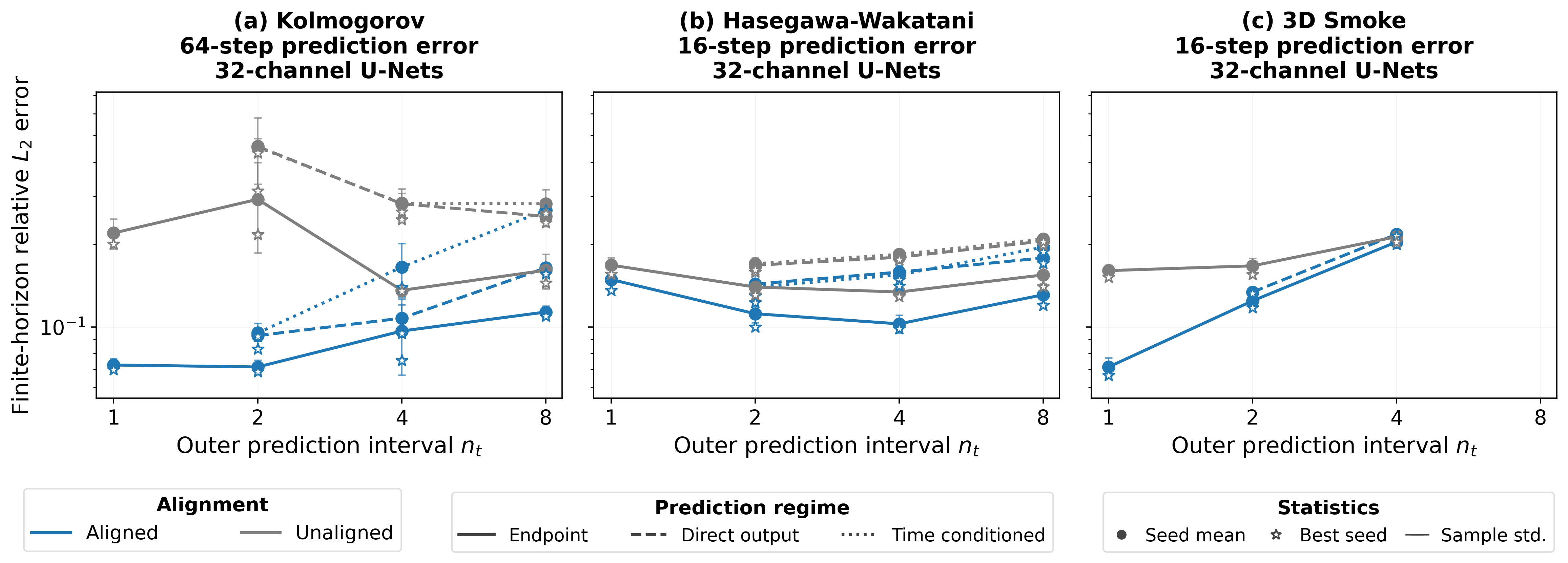}
\caption{\textbf{Skip alignment reduces rollout error across forecast intervals.}
Final-time relative $L_2$ error for aligned (blue) and unaligned (gray) 32-channel U-Nets on (a) Kolmogorov flow, (b) Hasegawa--Wakatani turbulence, and (c) 3D buoyant smoke, plotted against $n_t=N_{\mathrm{out}}$, the outer forecast interval length in stored time steps per model call. Solid curves correspond to endpoint-only models, which predict the state at the end of the outer interval. Dashed and dotted curves correspond to models that additionally predict intermediate states, either jointly through a single output projection (dashed) or at queried times (dotted).}
\label{fig:aligned_outer_intervals}
\end{figure*}

\subsubsection{Skip alignment lowers rollout error at each model's best forecast interval}
Different models can achieve their lowest rollout errors at different forecast intervals, where the forecast interval is the time advanced per model call, $\Delta T=N_{\mathrm{out}}\Delta t_{\mathrm{data}}$. To give each model the same opportunity to reach its best accuracy, we evaluate aligned and unaligned models over the same range of intervals and compare their lowest observed errors. We hold the physical rollout horizon fixed within each system. A longer interval can make each prediction harder, but it requires proportionally fewer autoregressive calls over which errors can accumulate. Fig.~\ref{fig:aligned_outer_intervals} shows the seed-mean relative $L_2$ error at the final rollout time for aligned and unaligned U-Nets with 32 hidden channels, trained for endpoint-only or multi-state prediction. Later in this section, we examine how the trade-off between rollout error and training cost varies with model size.

For aligned models that predict only the state at the end of each forecast interval, the lowest rollout errors among the tested intervals occur at $N_{\mathrm{out}}=2$ for Kolmogorov flow, 4 for Hasegawa--Wakatani (HW) turbulence, and 1 for 3D buoyant smoke. The corresponding minima for the unaligned models occur at $N_{\mathrm{out}}=4$, 4, and 1, respectively. Comparing each variant at its own best tested interval, skip alignment reduces rollout error by 47\% on Kolmogorov flow, 23\% on HW turbulence, and 55\% on 3D smoke. Alignment also lowers mean error at every matched interval, with the smallest reduction (4\%) on 3D smoke at $N_{\mathrm{out}}=4$.

Skip alignment also lowers rollout error in models that predict multiple states per call wherever both aligned and unaligned variants are evaluated at the same forecast interval. On Kolmogorov flow and HW turbulence, we compare two ways of returning these states: predicting them jointly through a single output projection (direct multi-state prediction) and predicting them at requested times (queried-time prediction). The two methods give broadly similar rollout errors, with the clearest difference on Kolmogorov flow, where direct prediction is more accurate for aligned models at $N_{\mathrm{out}}=4$ and 8. We use direct multi-state prediction in the comparisons below.

Fig.~\ref{fig:aligned_outer_intervals} shows two practical benefits of aligned multi-state prediction. On HW turbulence, the model with $N_{\mathrm{out}}=2$ achieves 4\% lower final-time rollout error with half as many calls as the aligned model that predicts one state per call ($N_{\mathrm{out}}=1$), while preserving full temporal resolution. At $N_{\mathrm{out}}=4$ and 8, it preserves the same resolution with one-quarter and one-eighth as many calls, respectively, at the cost of just 6\% and 20\% higher error. On 3D buoyant smoke, the multi-state model returns intermediate states at full temporal resolution using the same number of calls as the aligned model that predicts only the last state of each forecast interval, with a 7--8\% increase in final-time rollout error. 

At the same forecast interval, aligned direct multi-state models yield lower final-time rollout error than their unaligned multi-state counterparts in every tested comparison. They also yield lower error than unaligned models that predict only the last state per call on Kolmogorov flow at $N_{\mathrm{out}}=2$ and 4 and on 3D buoyant smoke at $N_{\mathrm{out}}=2$. Relative to these single-output models, their error is about 2\% higher at the longest tested interval on both Kolmogorov flow and 3D buoyant smoke, and 3--18\% higher across the tested intervals on HW turbulence.

\subsubsection{Skip alignment improves the accuracy--cost trade-off; aligned U-Nets outperform SOTA models}
To compare architectures at comparable training costs, we vary model size within each architecture and evaluate the resulting accuracy--cost trade-off curves. As above, we measure accuracy using the seed-mean relative $L_2$ error at a fixed rollout horizon. We measure cost as the mean wall-clock training time on an NVIDIA A100 GPU. We vary the number of hidden channels at the finest resolution for all architectures except SineNet, for which we vary the number of waves while holding the finest-resolution width fixed at 16 channels. To ensure a fair comparison, all hierarchical models follow the same channel-scaling rule, doubling the channel count at each successive coarser resolution. Appendix~\ref{app:sinenet_flowers_comparison} gives architectural and training details.

\begin{figure*}[hbt!]
\centering
\includegraphics[width=\textwidth]{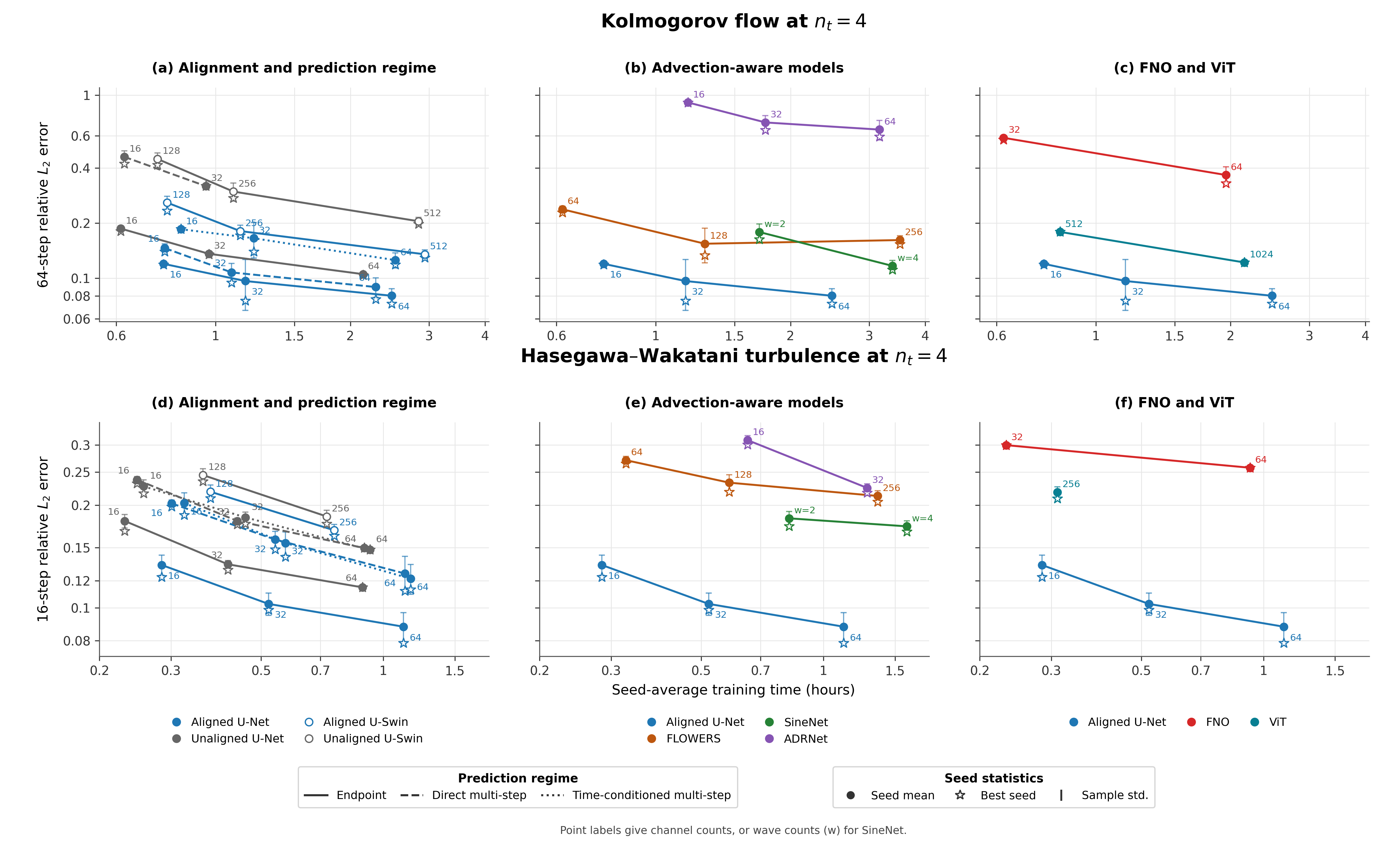}
\caption{\textbf{Training cost--accuracy trade-offs at $n_t=4$.}
The curves show how final-time relative $L_2$ error and mean training time on an NVIDIA A100 GPU vary with each model’s size. Each model call advances the simulation by 4 stored time steps, and errors are evaluated after 64 steps on Kolmogorov flow (a--c) and 16 steps on Hasegawa--Wakatani turbulence (d--f). Panels (a,d) compare skip alignment and prediction regimes in convolutional and Swin U-Nets. Panels (b,e) and (c,f) compare the aligned U-Net with advection-aware baselines and with FNO and ViT, respectively, using models that return only the final state of each forecast interval. The aligned U-Net achieves the lowest rollout error on both systems and outperforms the tested baselines at comparable training costs. Complete parameter sweeps and costs appear in Appendices~\ref{app:complete_supervised_results}--\ref{app:multistate_ablation_results}, and ~\ref{app:sinenet_flowers_comparison}.}
\label{fig:accuracy_cost}
\end{figure*}

Figure~\ref{fig:accuracy_cost} shows the 64-step rollout error for Kolmogorov flow in the top row (a--c) and the 16-step rollout error for Hasegawa--Wakatani (HW) turbulence in the bottom row (d--f). Each model call advances the simulation by four stored time steps ($N_{\mathrm{out}}=4$). The left column (a,d) compares aligned and unaligned convolutional and Swin U-Nets and includes direct and queried-time multi-state predictions for the convolutional backbone. Skip alignment lowers rollout error at every matched width and prediction regime shown for both backbones, with a modest increase in training time. The convolutional U-Nets achieve lower errors at comparable training times on these grids. One possible explanation is that the $256\times256$ grids limit the depth of the Swin hierarchy. The $8\times8$ patches produce a $32\times32$ token grid at the finest level. Halving each spatial dimension leaves a single $16\times16$ attention window at the second level, and further downsampling would make the token grid smaller than the fixed window. Larger grids would accommodate more resolution levels with the same patch and window sizes, potentially allowing Swin U-Nets to make better use of windowed attention across scales. The matched comparisons thus establish that skip alignment benefits the tested windowed-attention backbone, with the relative performance of the two backbones assessed at the particular grid resolution used here.

The middle column (b,e) compares the aligned U-Net with the advection-aware baselines SineNet, FLOWERS, and ADRNet. On Kolmogorov flow, the 32-channel aligned U-Net reaches a 64-step error of $0.097$ in $1.16$ training hours, compared with $0.117$ in $3.38$ hours for the most accurate baseline, the four-wave SineNet (b). On HW turbulence, the same comparison gives a 16-step error of $0.103$ in $0.52$ hours versus $0.173$ in $1.60$ hours (e). Among the advection-aware baselines, FLOWERS has the shortest training times, while SineNet reaches the lowest errors. ADRNet has the highest minimum error on both systems. It is the only single-resolution convolutional architecture among these baselines. Its use of full-resolution features throughout may make it harder to model long-range interactions, which hierarchical models can capture through coarser representations.

The right column (c,f) compares the aligned U-Net with FNO and a vision transformer (ViT). ViT achieves lower errors than FNO on both systems. At similar training times, the 16-channel aligned U-Net reduces rollout error relative to ViT by 33\% on Kolmogorov flow ($0.120$ versus $0.179$ at $0.76$ and $0.83$ hours) and by 39\% on HW turbulence ($0.133$ versus $0.218$ at $0.28$ and $0.31$ hours). This same aligned U-Net also achieves lower error than the best tested FNO on each system, with shorter training times.

Appendices~\ref{app:complete_supervised_results}--\ref{app:multistate_ablation_results}, and ~\ref{app:sinenet_flowers_comparison} report results at other forecast intervals and provides additional multi-state comparisons across model widths.

\subsubsection{Physical interpretation of learned skip shifts}
To test whether the learned shifts reflect physical advection, we compare them with finite-time displacements obtained by tracing trajectories backward over the same forecast interval using velocities derived from the simulated fields. We use endpoint-prediction U-Nets with channel-shared alignment, which gives one displacement field per skip resolution.  Appendix~\ref{app:learned_displacement_diagnostics} describes the model configurations and how we compute the finite-time displacements.

\begin{figure*}[hbt!]
\centering
\includegraphics[width=0.8\textwidth]{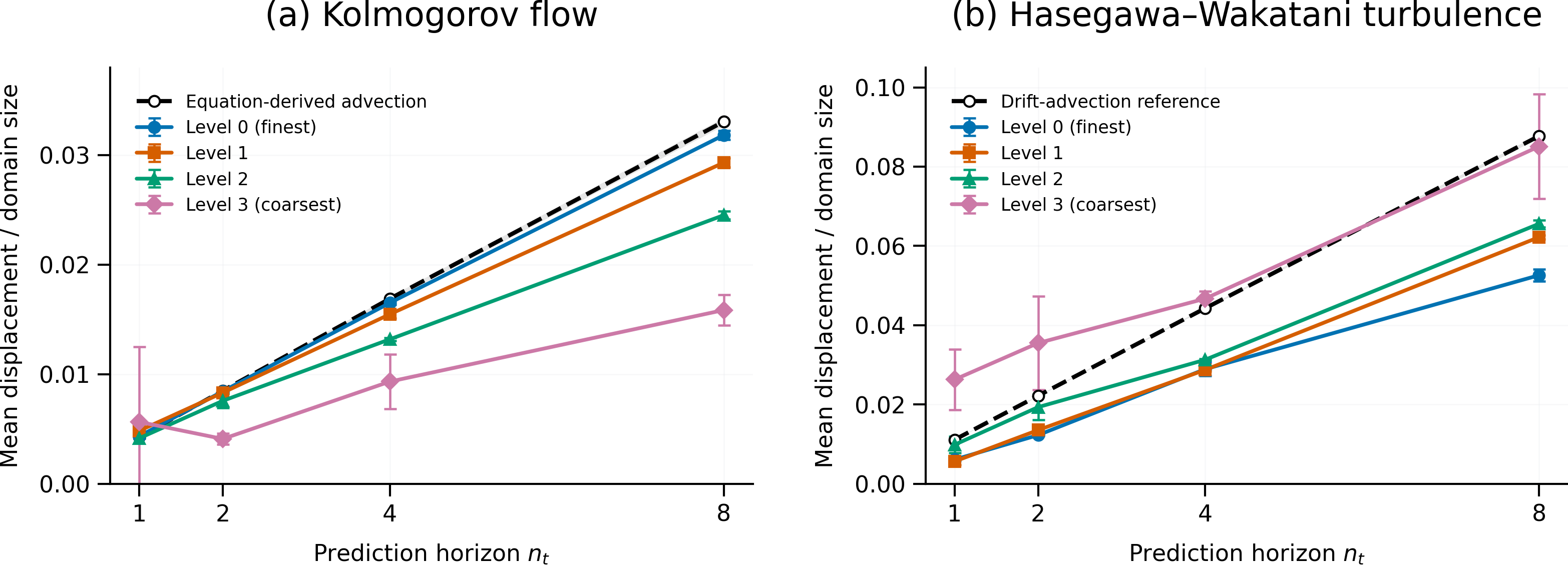}
\caption{\textbf{Learned skip shifts and physical advection.}
Mean displacement magnitude normalized by domain size for  (a) Kolmogorov flow and (b) HW turbulence. Solid curves show channel-shared   shifts at four skip resolutions. Dashed curves show finite-time displacements induced by the fluid velocity in (a) and the $\mathbf{E}\times\mathbf{B}$ drift in (b). Error bars and shading indicate standard deviations. The horizontal axis uses $n_t=N_{\mathrm{out}}$, and the panels use different vertical scales.}
\label{fig:skip_displacements}
\end{figure*}

On Kolmogorov flow, the mean shift magnitude at the finest skip is within 4\% of the advective reference at every tested interval (Fig.~\ref{fig:skip_displacements}(a)). The finest skip thus learns the characteristic distance of advective transport. For intervals of two or more stored time steps, the shifts decrease at coarser resolutions. One plausible explanation is that the deeper decoder features are closer to the bottleneck and may represent a less advanced stage of the forecast, leaving less temporal separation to correct at the corresponding skips.

On HW turbulence, the finest shifts are about 55--65\% of the displacement induced by the $\mathbf{E}\times\mathbf{B}$ drift over the forecast interval, with no consistent decrease at coarser resolutions (Fig.~\ref{fig:skip_displacements}(b)). The drift directly advects density and vorticity, while the model predicts density and electrostatic potential. The potential has no direct self-advection term and is related nonlocally to vorticity through an elliptic equation. Its features may therefore require smaller shifts than those implied by the drift, which could help explain why the shared shift is smaller at the finest level. These comparisons concern mean displacement magnitudes. Pointwise agreement with the physical flow map remains unresolved.

\subsection{Effects of skip-alignment in equation-supervised training on Kolmogorov flow}

We examine how skip alignment affects the accuracy of equation-supervised models. As described in Section~\ref{sec:physics_method}, the model predicts one or more future states within a fixed outer forecast interval. The training loss in Eq.~\eqref{eq:physics_loss} penalizes the spatially and temporally discretized PDE residual over successive pairs of states.

\begin{figure*}[hbt!]
\centering
\includegraphics[width=\textwidth]{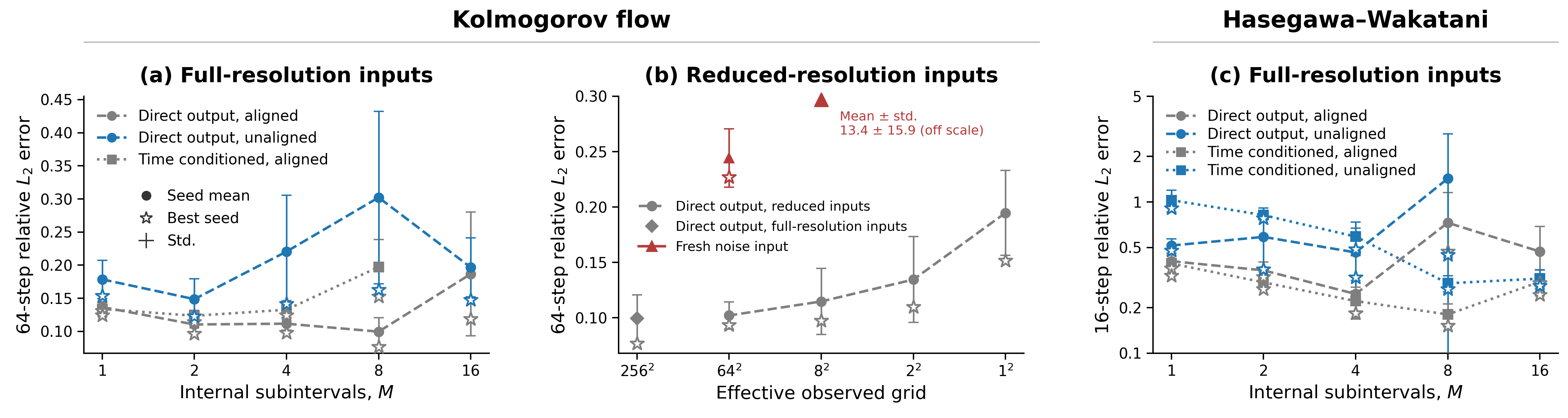}
\caption{\textbf{Equation supervision and reduced observations.}
(a) Kolmogorov step-64 error versus internal subintervals M. (b) Step-64 error after training from reduced current states; red markers show the best tested fresh-noise controls without persistent state. The full-resolution reference uses 96 epochs, and reduced-observation models use 144. (c) Hasegawa–Wakatani step-16 error under a matched 96-epoch budget.}
\label{fig:physics_refinement_reduced}
\end{figure*}

Fig.~\ref{fig:physics_refinement_reduced} summarizes two findings. First, predicting intermediate states improves rollout accuracy for aligned models. Comparing the best configuration of each architecture, skip-aligned U-Nets achieve roughly 40\% lower seed-mean rollout errors than unaligned U-Nets on Kolmogorov flow and HW turbulence. On Kolmogorov flow, the unaligned model gains no accuracy from temporal refinement. At eight subintervals, its seed-mean and best-seed errors are 203\% and 111\% higher, respectively, than those of the aligned model at the same temporal refinement level. Second, skip-aligned U-Nets can be trained on Kolmogorov flow from spatially coarse current-time observations and, in the limiting case, without data supervision, using their own predictions to generate full-resolution training inputs. We discuss both findings in more detail below.

\subsubsection{Skip alignment improves equation-supervised training with full-resolution current-time fields}
\label{sec:temporal_refinement_results}

We fix the outer forecast interval at one stored-data interval and vary the number of internal subintervals $M$. We compare aligned and unaligned convolutional U-Nets with 32 hidden channels at the finest resolution. All models are trained for 96 epochs at a learning rate of $10^{-4}$ for the HW turbulence and $5\times10^{-4}$ for the Kolmogorov flow. Appendix~\ref{app:physics_training_details} provides additional training details.

Temporal refinement reduces test rollout error for aligned models on both systems, with the best results at $M=8$ (Fig.~\ref{fig:physics_refinement_reduced}~(a,c)). On Kolmogorov flow, direct multi-state prediction is more stable at higher refinement and reaches its lowest error at $M=8$, whereas time-conditioned multi-state prediction reaches its lowest error at $M=4$. On HW turbulence, time conditioning performs better at higher refinement. These results motivate treating both the output scheme and $M$ as system-dependent hyperparameters.

At matched values of $M$ and with the same output scheme, aligned U-Nets consistently achieve lower best-seed and seed-mean rollout errors on both systems. For Kolmogorov flow, these matched comparisons use direct multi-state prediction. In practice, the output scheme and $M$ would be tuned for the model in use. We therefore additionally compare aligned and unaligned U-Nets at their respective best configurations, selecting for each the tested combination of output scheme and $M$ with the lowest seed-mean rollout error. On both systems, the best aligned configuration achieves approximately 40\% lower seed-mean rollout error than the best unaligned configuration. An additional ablation in Appendix~\ref{app:physics_alignment_ablation_results} shows that the per-channel displacement fields used here reduce rollout error on Kolmogorov flow relative to channel-shared fields.

\subsubsection{Training using reduced-resolution current-time fields on the Kolmogorov flow}

We use the best-performing aligned U-Net from the preceding experiments, with $M=8$, to test whether equation supervision can train a full-resolution forecaster from spatially coarse current-time observations. We coarsen the solver-generated fields from $256\times256$ to $64\times64$, $8\times8$, and $2\times2$, and include a limiting $1\times1$ case with no solver-generated observations. As described in Section~\ref{sec:reduced_method}, the model operates on the full-resolution grid and uses its own predictions to update the fine-detail state $h_i$ associated with each training input. In the $1\times1$ case, we initialize these states with low-amplitude Gaussian noise to break symmetry across inputs.

All models in this experiment are trained for 144 epochs. For the $2\times2$ and $1\times1$ cases, we use a larger physical time step during the first few epochs to accelerate the initial development of fine-scale structure. Appendix~\ref{app:reduced_observation_details} describes the training schedule and reports curriculum ablations. The experiment tests whether prediction-derived fine-detail states can recover power at spatial scales missing from the observations and support accurate multi-step forecasts. The spatial spectra of the generated training inputs show recovery of these scales (Appendix~\ref{app:reduced_observation_trajectory_examples}, Fig.~\ref{fig:app_kolmogorov_uniform_observation_spectrum}).

Rollout accuracy degrades gradually as the observation grid is coarsened (Fig.~\ref{fig:physics_refinement_reduced}~(b)). Relative to training with $64\times64$ observations, the lowest observed 64-step rollout error increases by 17\% at $2\times2$ and by 62\% in the $1\times1$ case.

As a control, we disable the linked fine-detail states $h_i$ and add freshly sampled full-resolution Gaussian noise to the interpolated inputs (triangles in Fig.~\ref{fig:physics_refinement_reduced}~(b)). At $64\times64$, the best tested noise level reduces the seed-mean 64-step rollout error from $1.114$ without added noise to $0.244$. Linked fine-detail states yield a lower error of $0.102$. At $8\times8$, fresh noise produces finite rollouts for some seeds, with severe failures across other seeds and a mean error of $13.4$. Complete noise sweeps and seed-level results appear in Appendix~\ref{app:reduced_observation_controls}.

These results show that linked fine-detail states allow the model to learn full-resolution dynamics from current-time observations with little spatial information and, in the $1\times1$ case, without solver-generated observations. A representative $1\times1$ rollout and its spatial spectra appear in Appendix~\ref{app:reduced_observation_trajectory_examples}.

\section{Conclusion}
\label{sec:conclusion}

We introduced decoder-predicted skip alignment for hierarchical surrogates of unsteady multiscale systems. The method uses decoder features associated with future states to determine where to sample encoder features associated with the input state, improving spatial correspondence while retaining convolutional or shifted-window processing at each resolution. Across fluid and plasma benchmarks, skip alignment improved autoregressive forecasts with both convolutional and Swin U-Net backbones. 

In both 2D and 3D systems featuring strong forced or thermal convection (specifically Kolmogorov flow and buoyant smoke in a box), skip alignment reduced long-horizon rollout error severalfold with a modest increase in training and inference costs at matched model width. In the width comparisons, aligned models with 16 channels at the finest resolution achieved lower rollout errors and substantially lower computational costs than unaligned models with 64 channels.

Multi-state prediction likewise benefited from skip alignment. Across several tested forecast intervals on Kolmogorov flow and 3D buoyant smoke, aligned models predicting  intermediate states matched or exceeded the accuracy of unaligned models predicting only the final state. This enables advancing long rollouts in fewer sequential model evaluations while still producing a prediction at every time step.

Finally, in equation-supervised training, the best aligned configurations reduced mean rollout error by about 40\% relative to their unaligned counterparts on both Kolmogorov flow and Hasegawa–Wakatani turbulence. Carrying forward fine-scale information from the model’s own predictions enabled training full-resolution forecasters from coarse current-time observations and, in the limiting case, without solver-generated training data.

\subsection*{Acknowledgements}

This material is based upon work supported by the U.S. Department of Energy, Office of Science, under Award Number DE-SC0024522.

\subsection*{Reproducibility statement}

  Code for the skip-aligned models is available upon request. 
  
  For the reported 2D experiments, each model was trained and evaluated on a single NVIDIA A100 GPU with 80\,GB of memory. For the reported 3D experiments, each model was trained and evaluated on a single NVIDIA B200 GPU. The FNO baselines were implemented using \texttt{neuraloperator} version~2.0.0.

\subsection*{AI use statement}

Generative AI tools were used to assist with language revision, organization of the related-work discussion, and identification of potentially relevant literature. The authors manually reviewed the cited papers, checked the technical claims and bibliography entries, and revised all AI-assisted text. Generative AI was not used to generate experimental data or reported results. The authors take responsibility for the final content of this work, including text and artifacts produced with AI assistance.

\bibliographystyle{iclr2027_conference}
\bibliography{literature}

\vspace{\baselineskip}

\begingroup
\newcommand{\contentsentry}[1]{%
  \noindent\hyperref[#1]{\makebox[1.6em][l]{\ref*{#1}}\nameref*{#1}}%
  \nobreak\hspace{0.5em}\dotfill\hspace{0.5em}%
  \makebox[2em][r]{\pageref{#1}}\par
}
\section*{Paper Contents}
{\small
\contentsentry{sec:introduction}
\contentsentry{sec:related_work}
\contentsentry{sec:method}
\contentsentry{sec:experimental_setup}
\contentsentry{sec:results}
\contentsentry{sec:conclusion}
}

\vspace{\baselineskip}
\section*{Appendix Contents}
{\small
\contentsentry{app:systems}
\contentsentry{app:expanded_related_work}
\contentsentry{app:alignment_implementation}
\contentsentry{app:time_conditioning_details}
\contentsentry{app:physics_training_details}
\contentsentry{app:temporal_derivatives}
\contentsentry{app:reduced_observation_details}
\contentsentry{app:supplementary_experimental_results}
\contentsentry{app:sinenet_flowers_comparison}
\contentsentry{app:learned_displacement_diagnostics}
\contentsentry{app:3d_isotropic_turbulence}
\contentsentry{app:reduced_observation_training_controls}
}
\endgroup

\clearpage

\appendix
\section{Benchmark systems, datasets, and residuals}
\label{app:systems}
We describe the governing equations, numerical datasets, and evaluation setups for Kolmogorov flow, three-dimensional buoyant smoke, and Hasegawa--Wakatani plasma turbulence.

\subsection{Kolmogorov flow}
\label{app:kolmogorov_data}

We use two-dimensional Kolmogorov flow as the primary test system. This canonical model describes an incompressible viscous fluid driven by a unidirectional, spatially periodic body force on the doubly periodic domain
\begin{equation}
    \Omega=(0,2\pi)^2.
\end{equation}
The state is represented by the scalar vorticity
\begin{equation}
    \omega=\partial_{x_1}u_2-\partial_{x_2}u_1,
\end{equation}
where $\mathbf{u}=(u_1,u_2)$ is the two-dimensional divergence-free velocity field. The nondimensional governing equations are
\begin{align}
    \frac{\partial\omega}{\partial t}
    +\mathbf{u}\cdot\nabla\omega
    &=
    \frac{1}{\mathrm{Re}}\nabla^2\omega
    -n_f\cos(n_f x_2)-\gamma\omega,
    \label{eq:app_kolmogorov_vorticity}\\
    \nabla\cdot\mathbf{u}&=0,
    \label{eq:app_kolmogorov_incompressibility}
\end{align}
with Reynolds number $\mathrm{Re}=1000$, forcing wavenumber $n_f=8$, and linear drag coefficient $\gamma=0.1$ \citep{li2023factformer,khrabry2026heap,khrabry2026dwnet}. The velocity is recovered from the vorticity through the periodic streamfunction $\psi$,
\begin{equation}
    -\nabla^2\psi=\omega,
    \qquad
    \mathbf{u}
    =
    \left(
        \partial_{x_2}\psi,
        -\partial_{x_1}\psi
    \right).
    \label{eq:app_kolmogorov_streamfunction}
\end{equation}
In our array convention, $x_1$ is the first spatial dimension and $x_2$ is the second, or last, spatial dimension. The sinusoidal term injects energy at forcing wavenumber $n_f$, while the linear drag limits the accumulation of energy at the largest spatial scales.

\paragraph{Numerical data.}
We use the Kolmogorov-flow dataset released with FactFormer \citep{li2023factformer}. The source trajectories were generated using the modified pseudo-spectral Kolmogorov-flow solver distributed with the physics-informed neural operator codebase \citep{li2021pino,li2023factformer}. The underlying numerical simulation was run on a $2048\times2048$ grid with an integration time step of $10^{-4}$. The released learning data are available as vorticity fields on a $256\times256$ periodic grid and at the larger saved-state interval
\begin{equation}
    \Delta t_{\mathrm{data}}=\frac{1}{32}=0.03125.
\end{equation}
The fields used here are therefore reduced outputs of a substantially finer numerical simulation. We refer to them as high-resolution fields only relative to the additional spatially reduced observations constructed in our coarse-conditioned experiments.

The released array contains 120 trajectories, each comprising 320 stored vorticity fields,
\begin{equation}
    \omega^n\in\mathbb{R}^{1\times256\times256}.
\end{equation}
Initial vorticity fields were sampled from a prescribed Gaussian random field. 

\paragraph{Train--test split and temporal sampling.}
We partition the 120 simulated trajectories at the trajectory level before constructing temporal examples. For each model initialization, 10 complete trajectories are sampled uniformly without replacement using a NumPy random-number generator initialized with the run seed; the remaining 110 trajectories form the training split. Both sets of trajectory indices are sorted and saved with the run metadata. This trajectory-level partition prevents temporal windows from the same simulated trajectory from appearing in both the training and test sets.

For a model invocation spanning $N_{\mathrm{out}}$ stored-data intervals and using one input state, each trajectory provides
\begin{equation}
    N_{\mathrm{start}}=320-N_{\mathrm{out}}
\end{equation}
valid starting indices. Every admissible starting index is first enumerated within its assigned trajectory split. When the number of available examples exceeds the prescribed experimental budget, we sample without replacement at most 4000 training examples and 50 test examples. These subsets are reproducible: the pair-selection random seeds are the run seed plus 10001 for training and plus 20001 for testing. Training examples are shuffled reproducibly between batches, whereas test examples are evaluated without shuffling.

A temporal example begins from $\omega^n$ and covers the physical interval
\begin{equation}
    \Delta T
    =N_{\mathrm{out}}\Delta t_{\mathrm{data}}
    =\frac{N_{\mathrm{out}}}{32}.
\end{equation}
For queried-time, direct block-prediction, and physics-informed models, the dataset returns the consecutive stored reference states inside this interval. For fixed-horizon endpoint prediction, the target is only the state at offset $N_{\mathrm{out}}$.

\paragraph{Generation of test trajectories.}
After training, test trajectories are generated independently for all 10 held-out simulated trajectories. Each model rollout is initialized from the first stored vorticity field of the corresponding test trajectory. No later reference fields are supplied to the model during generation. The model is then applied autoregressively: after each invocation, its final predicted state replaces the current state and serves as the input to the next invocation.

The precise autoregressive update depends on the prediction regime. A fixed-horizon endpoint model advances by $N_{\mathrm{out}}$ stored intervals per invocation. A queried-time or direct block-prediction model returns $N_{\mathrm{out}}$ consecutive predictions in one call; all of these states are retained for evaluation, and the final state of the block initializes the next call. A physics-informed model generates $M$ internal substeps per stored-data interval. Only every $M$th internal state is compared with the stored reference data, while the final internal state of the complete block is supplied to the next autoregressive invocation. Thus, all models ultimately produce fields at the same saved-data checkpoints despite potentially using different numbers of complete model evaluations and internal predictions.

The standard test rollout contains 304 forecast states. Prediction step $j$ is compared with stored state $\omega^j$ from the same held-out trajectory, while the supplied initial state $\omega^0$ is excluded from forecast-error and trajectory-statistics calculations. The corresponding physical rollout duration is
\begin{equation}
    T_{\mathrm{rollout}}
    =304\Delta t_{\mathrm{data}}
    =9.5.
\end{equation}
At each saved-data checkpoint, we compute the relative $L_2$ error between the generated and reference vorticity fields and average it over the 10 held-out trajectories. Before measuring inference time, three untimed model calls are performed to remove one-time model, accelerator, and memory-allocation overhead. Reported cumulative and incremental generation times are synchronized with the accelerator.

When trajectory statistics are reported, they are computed separately for each held-out rollout and then averaged over the 10 trajectories, rather than concatenating independent trajectories in time. The reported quantities include the time-averaged spatial Fourier spectrum, the spatially averaged temporal Fourier spectrum, and the normalized temporal autocorrelation. An example rollout from the spatially uniform training-observation regime and its spatial spectra appear in Appendix~\ref{app:reduced_observation_trajectory_examples}.

\subsection{Three-dimensional buoyant smoke flow}
\label{app:smoke_data}

We use the three-dimensional buoyant-smoke benchmark introduced by
\citet{li2023factformer}. Smoke rises in a closed cubic domain
$\Omega=(0,8)^3$. The velocity $\mathbf{u}$ and smoke density $d$ obey the
incompressible Navier--Stokes equations coupled to scalar advection,
\begin{align*}
    \partial_t\mathbf{u}+(\mathbf{u}\cdot\nabla)\mathbf{u}
    &= -\frac{1}{\rho}\nabla p+\nu\nabla^2\mathbf{u}
       +\eta d\,\mathbf{e}_z,\\
    \nabla\cdot\mathbf{u}&=0,\\
    \partial_t d+\mathbf{u}\cdot\nabla d&=0,
\end{align*}
where $p$ is pressure, $\rho$ is the constant fluid density, $\nu=0.003$ is
the kinematic viscosity, $\eta=0.5$ is the buoyancy coefficient, and
$\mathbf{e}_z$ is the upward unit vector. Stationary, impermeable no-slip walls
were implemented through the homogeneous Dirichlet condition
$\mathbf{u}=\mathbf{0}$ on $\partial\Omega$. This sets both the normal and
tangential velocity components to zero. For the smoke density, it specifies
the homogeneous Neumann condition $\partial_{\mathbf{n}}d=0$ on
$\partial\Omega$.\footnote{Section~4.1 of the dataset paper reverses the
boundary-condition assignments in Appendix~E.}

\paragraph{Numerical data.}
The source trajectories were generated with an advection--projection solver
implemented in $\Phi$Flow and adapted from the PDEArena solver
\citep{gupta2022multiscale}. The dataset contains 2,000 source training
trajectories and 200 source test trajectories, with 20 saved frames per
trajectory and a saved-frame interval of $\Delta t_{\mathrm{data}}=0.75$\,s.
Each state used for forecasting contains four channels,
$(d,u_x,u_y,u_z)$, on a $64\times64\times64$ grid.

\paragraph{Forecasting task.}
We supply one saved state as input and evaluate autoregressive rollouts of
aligned and unaligned convolutional U-Nets trained with data supervision.
Figure~\ref{fig:aligned_outer_intervals}(c) compares endpoint-only and
direct multi-state prediction across outer forecast intervals. Here
$N_{\mathrm{out}}$ counts saved-frame intervals advanced in one model call.

\subsection{Hasegawa--Wakatani plasma turbulence}
\label{app:hw_data}

The Hasegawa--Wakatani system is a reduced model of resistive drift-wave turbulence in a magnetized plasma with a background density gradient perpendicular to the confining magnetic field \citep{hasegawa1983plasma,khrabry2026heap}. We consider the normalized density perturbation $n(x,z,t)$ and electrostatic potential $\phi(x,z,t)$ in a two-dimensional plane perpendicular to the magnetic field. The normalized vorticity is related to the potential by
\begin{equation}
    \omega=\nabla_\perp^2\phi.
\end{equation}

The production data were generated using the modified Hasegawa--Wakatani equations
\begin{align}
    \frac{\partial n}{\partial t}
    +[\phi,n]
    -C
    +\kappa\frac{\partial\phi}{\partial z}
    +D_n\nabla_\perp^4 n
    &=0,
    \label{eq:app_hw_density_continuous}\\
    \frac{\partial\omega}{\partial t}
    +[\phi,\omega]
    -C
    +D_\omega\nabla_\perp^4\omega
    &=0,
    \label{eq:app_hw_vorticity_continuous}\\
    \omega&=\nabla_\perp^2\phi,
    \label{eq:app_hw_poisson_continuous}
\end{align}
where the resistive coupling is applied only to the nonzonal components,
\begin{align}
    \widetilde n&=n-\langle n\rangle_z,\\
    \widetilde\phi&=\phi-\langle\phi\rangle_z,\\
    C&=\alpha(\widetilde\phi-\widetilde n).
    \label{eq:app_hw_modified_coupling}
\end{align}
Here, $\langle\cdot\rangle_z$ denotes the average over the periodic $z$ direction, $\alpha$ is the resistive or adiabatic-response coupling parameter, $\kappa$ is the normalized background density-gradient drive, and $D_n$ and $D_\omega$ are density and vorticity hyperdiffusion coefficients. The Poisson bracket follows the coordinate convention used by the numerical solver,
\begin{equation}
    [f,g]
    =
    \frac{\partial f}{\partial z}\frac{\partial g}{\partial x}
    -
    \frac{\partial f}{\partial x}\frac{\partial g}{\partial z}.
    \label{eq:app_hw_poisson_bracket}
\end{equation}

Although velocity is not evolved as an independent field, the equations contain nonlinear convective transport. In the adopted normalization, the electrostatic potential determines an incompressible $\mathbf{E}\times\mathbf{B}$ drift velocity, up to the coordinate-orientation convention, and the Poisson-bracket terms describe advection of density and vorticity by this potential-generated flow. The background density gradient supplies free energy for the resistive drift-wave instability. After saturation, nonlinear $\mathbf{E}\times\mathbf{B}$ advection redistributes fluctuation energy among modes and spatial scales, including transfer into large-scale, approximately zonally symmetric structures. Because the modified coupling acts on nonzonal drift-wave fluctuations but does not directly damp the zonal components, coherent zonal flows can develop and regulate turbulent cross-field transport. This drift-wave--zonal-flow self-organization is a characteristic mechanism in reduced models of magnetically confined plasma dynamics. The normalized parameters used below characterize the reduced model and should not be interpreted as dimensional operating parameters of a particular confinement device.

\paragraph{Physical parameters.}
The data used in this work were generated with
\begin{equation}
    \alpha=0.1,
    \qquad
    \kappa=0.5,
    \qquad
    D_n=D_\omega=10^{-4},
    \label{eq:app_hw_parameters}
\end{equation}
using the modified coupling in Eq.~\eqref{eq:app_hw_modified_coupling}. Small positive hyperdiffusion coefficients suppress grid-scale accumulation while preserving the multiscale turbulent dynamics.

\paragraph{BOUT++ data generation.}
The equations were solved using BOUT++ \citep{dudson2009bout} on the doubly periodic physical domain
\begin{equation}
    (x,z)\in[0,64)\times[0,64).
\end{equation}
The physical mesh contained $256\times256$ cells with $\Delta x=\Delta z=0.25$. The internal BOUT++ mesh contained 260 cells in the distributed $x$ direction because two guard cells were included on each side of the 256 physical cells. The $z$ direction contained 256 periodic cells, and the singleton BOUT++ parallel direction contained one cell. The calculation was distributed over 16 MPI ranks in $x$. The machine-learning arrays were reconstructed by ordering the rank-local files by processor index, combining their physical subdomains, and removing local guard cells.

The stored metric coefficients were uniform and Cartesian. The continuous perpendicular Laplacian consequently reduces to $\partial_x^2+\partial_z^2$, but the numerical operator used by BOUT++, denoted $L_B$, was a hybrid finite-difference--spectral operator,
\begin{equation}
    (L_B f)_{i,k}
    =
    \frac{f_{i-1,k}-2f_{i,k}+f_{i+1,k}}{\Delta x^2}
    +
    \mathcal{F}_z^{-1}\!\left[-k_z^2\widehat f_i(k_z)\right].
    \label{eq:app_hw_bout_laplacian}
\end{equation}
Thus, the $x$ contribution used second-order centered finite differences, whereas the periodic $z$ contribution used Fourier-spectral second differentiation. The hyperdiffusion terms were evaluated by applying this same operator twice, $L_B^2f=L_B(L_Bf)$. The calculation therefore used neither a fully spectral two-dimensional Laplacian nor a conventional finite-difference five-point Laplacian.

The density-gradient term used the second-order centered derivative selected by BOUT++,
\begin{equation}
    (D_z\phi)_{i,k}
    =
    \frac{\phi_{i,k+1}-\phi_{i,k-1}}{2\Delta z}.
\end{equation}
The nonlinear terms used the conservative Arakawa discretization of the Poisson bracket with the sign convention in Eq.~\eqref{eq:app_hw_poisson_bracket}. BOUT++ evolved $n$ and $\omega$, while $\phi$ was obtained at every right-hand-side evaluation by solving the discrete elliptic equation
\begin{equation}
    L_B\phi=\omega.
\end{equation}

Time integration used the adaptive PVODE solver with relative and absolute tolerances of $10^{-5}$ and $10^{-12}$, respectively. The native BOUT++ output interval was
\begin{equation}
    \Delta t_{\mathrm{BOUT}}=0.1.
\end{equation}
The complete output contained 50,001 saved states from $t=0$ to approximately $t=5000$. The first production job reached its wall-time limit, after which a restart-and-append continuation completed the trajectory. The restart did not change the equations, parameters, spatial discretization, or time-integration settings.

\paragraph{Exported fields and temporal segmentation.}
The exported machine-learning state contains density and electrostatic potential,
\begin{equation}
    u(t)=
    \begin{bmatrix}n(t)\\ \phi(t)\end{bmatrix}
    \in\mathbb{R}^{2\times256\times256},
\end{equation}
and the full exported array has shape $(50001,2,256,256)$ with dimension order $(t,c,x,z)$ and single-precision storage. Vorticity is not retained as a separate learning channel and is reconstructed when needed as $\omega=L_B\phi$.

Because a doubly periodic Laplacian has a constant null mode, the BOUT++ inversion imposes a numerical gauge condition at one physical $x$ location. This produces a small, fixed, one-row discrepancy between the independently evolved vorticity and $L_B\phi$. We omit this time-independent discrepancy when reconstructing vorticity because it is an inversion-gauge artifact rather than a physical term in the Hasegawa--Wakatani equations.

The learning dataset was constructed from the late-time portion of this single long simulation. We first retained every fifth BOUT++ output, giving the effective learning interval
\begin{equation}
    \Delta t_{\mathrm{data}}
    =5\Delta t_{\mathrm{BOUT}}
    =0.5.
    \label{eq:app_hw_learning_dt}
\end{equation}
The first 5,000 states of the temporally subsampled sequence were omitted, and the following 5,000 states were retained. In terms of the native BOUT++ output, these data extend from approximately $t=2500$ to $t=4999.5$. This removes the initial instability growth, nonlinear saturation, and early transient evolution, restricting the learning data to the late-time turbulent regime.

The retained sequence was divided into ten contiguous, nonoverlapping temporal segments of 500 states each, producing a learning array of shape
\begin{equation}
    (10,500,2,256,256).
\end{equation}
Each segment spans 499 intervals, or 249.5 normalized time units. These segments are trajectory-like units for the training pipeline, but they are not independently initialized BOUT++ realizations: all ten originate from one continuous statistically developed simulation. Segmenting the long sequence provides nonoverlapping temporal blocks for model training and evaluation while preserving local temporal continuity.

\paragraph{Training and test partition.}
The ten temporal segments were partitioned before temporal prediction pairs were constructed. For each run, four complete segments were sampled without replacement for testing using a seeded random-number generator, and the remaining six segments were used for training. All windows from a segment remained in the same partition, preventing direct overlap between training and test windows. The selected indices were stored in the run metadata. The particular segment assignment could change with the run seed; details are retained in the run records rather than emphasized in the main comparison.

For example, one representative $n_t=4$ run used training segments $\{0,1,3,5,6,7\}$ and held-out segments $\{2,4,8,9\}$. With one input history state, each 500-state segment contains $500-1-4+1=496$ valid starts, giving 2,976 available training pairs and 1,984 available test pairs. All training pairs were used in that run, while 50 test pairs were sampled for epoch-level evaluation. This test-pair cap does not apply to the final autoregressive rollout.

\paragraph{Autoregressive evaluation.}
Final evaluation was performed independently on all four held-out segments. Each rollout began from the first state of a held-out segment and was advanced autoregressively without access to later reference states. The standard rollout contained 256 predicted states, corresponding to
\begin{equation}
    T_{\mathrm{rollout}}
    =256\Delta t_{\mathrm{data}}
    =128
\end{equation}
normalized time units. For direct multi-step prediction with local horizon $n_t$, one call returns $n_t$ consecutive future states; every state is retained for evaluation and the final state initializes the next call. A 256-state rollout therefore requires $256/n_t$ complete calls when $n_t$ divides 256.

Because the Hasegawa--Wakatani dynamics are chaotic, sufficiently long generated trajectories are not expected to retain pointwise correspondence with a particular reference realization. Here, one prediction step at $n_t=1$ corresponds to $0.5$ normalized time units, whereas the dimensionless Lyapunov time is shorter than one normalized time unit~\citep{pedersen1996lyapunov}. We therefore complement finite-horizon pointwise rollout errors with statistical comparisons. Spatial Fourier spectra, temporal Fourier spectra, and temporal autocorrelations are computed independently for each held-out rollout and then averaged over the four held-out segments. This per-segment calculation avoids artificial temporal correlations across boundaries between distinct portions of the segmented sequence. A representative field rollout and its model-level spatial spectra are shown in Appendix~\ref{app:hw_trajectory_example}.

\paragraph{BOUT++-matched physics residual.}
For physics-informed experiments, the discrete residual was designed to reproduce both the modified Hasegawa--Wakatani configuration and the numerical spatial operators of the BOUT++ data-generating solver to a high degree. The Hasegawa--Wakatani residual uses $\Delta t_{\mathrm{data}}=0.5$, $\alpha=0.1$, $\kappa=0.5$, $D_n=D_\omega=10^{-4}$, and the same modified coupling used in the simulation. Zonal averages are removed along the final spatial dimension before the resistive coupling is evaluated.

The residual uses a direct PyTorch translation of the BOUT++ Arakawa bracket, including its sign and array-orientation conventions. A numerical comparison of the translated stencil with the corresponding BOUT++ expression agreed to floating-point roundoff on test fields. The residual also reproduces the BOUT++ centered derivative for the density-gradient term and the hybrid perpendicular Laplacian in Eq.~\eqref{eq:app_hw_bout_laplacian}. The biharmonic terms are evaluated by applying this hybrid operator twice. Vorticity and its time derivative are reconstructed as
\begin{equation}
    \omega=L_B\phi,
    \qquad
    \frac{\partial\omega}{\partial t}
    =L_B\!\left(\frac{\partial\phi}{\partial t}\right).
\end{equation}

The residual between two generated states separated by $\delta t$ uses the temporal midpoint state
\begin{equation}
    u_{1/2}=\frac{u_{\mathrm{prev}}+u_{\mathrm{next}}}{2}
\end{equation}
and the finite-difference derivative
\begin{equation}
    \left.\frac{\partial u}{\partial t}\right|_{1/2}
    \approx
    \frac{u_{\mathrm{next}}-u_{\mathrm{prev}}}{\delta t}.
\end{equation}
When the model generates multiple internal states within one stored-data interval, $\delta t$ is reduced according to the number of internal substeps. This construction closely matches the generating equations and their spatial discretization, but it is not the internal algebraic residual of adaptive PVODE. The saved fields do not expose PVODE's internal stages, so a nonzero residual can remain because of temporal sampling and midpoint truncation error. The small gauge-row discrepancy from the periodic potential inversion is also deliberately omitted because it is numerical rather than physical.

\section{Additional Related Work}
\label{app:expanded_related_work}

\subsection{Learned feature alignment and transport}
\label{app:related_alignment}

Section~\ref{sec:related_work} compares skip alignment with SineNet,
ADRNet, FLOWERS, and Advectra. Other hierarchical PDE predictors
reorganize how multiscale representations evolve. HEAP advances
scale-specific latent fields jointly, while DW-Net transfers features
within and across successive U-shaped waves
\citep{khrabry2026heap,khrabry2026dwnet}.

Spatial Transformer Networks and deformable convolutions establish
differentiable sampling at learned coordinates
\citep{jaderberg2015stn,dai2017dcn}. AlignSeg, SFNet, and FaPN use learned
sampling to align features before aggregation in dense visual prediction
\citep{huang2021alignseg,li2020sfnet,huang2021fapn}. Video models also use
warping to align features across observed frames or to synthesize new
frames \citep{gadde2017netwarp,wang2019edvr,liu2017voxelflow}.

In our forecasting setting, the target field is unobserved. The
future-oriented decoder predicts where to sample the input-time encoder
features at the same resolution, immediately before skip fusion
(Eq.~\ref{eq:skip_alignment}). Convolutions or shifted-window attention
continue to process features within each stage. The learned offsets
describe correspondence between latent features. We compare their
magnitudes with equation-derived advective displacements in
Appendix~\ref{app:learned_displacement_diagnostics}.

\subsection{Intermediate states and temporal querying}
\label{app:related_temporal}

Direct multi-state output follows temporal bundling in learned PDE solvers
\citep{brandstetter2022message}. Coordinate queries and time conditioning
are established in operator learning
\citep{lu2021deeponet,park2023continuous,herde2024poseidon}. Our queried-time
variant shares the encoder, bottleneck, and lower decoder across offsets
within an outer forecast interval. It reevaluates the upper decoder branch
for each offset, with separate warps for the encoder skip and the upsampled
decoder features at the finest stage
(Section~\ref{sec:temporal_method}). The reported accuracy comparisons
cover offsets represented during training.

Physics-informed models use temporal collocation to constrain predicted
evolution \citep{raissi2019pinn,wang2021pideeponet,li2021pino}. In our
discrete formulation, adjacent states generated within one outer interval
define the finite-difference residual intervals. Adding intermediate
states shortens these intervals while keeping the autoregressive advance
fixed (Section~\ref{sec:physics_method}).

\subsection{Equation supervision from reduced current-time observations}
\label{app:related_physics}

Equation-supervised surrogates have learned time evolution from current
fields without paired future-state targets
\citep{geneva2020autoregressive,ren2022phycrnet}.
\citet{wandel2021learning} maintain a pool of training states advanced by
the model itself. Our reduced-observation procedure uses a related
mechanism: for each training example, we retain the unresolved component
of a prediction and add it to the restored current-time observation on
subsequent visits (Section~\ref{sec:reduced_method}).

The distinction from related work is the information available during
training. In PINO's hybrid setting, coarse solution examples provide
supervision alongside finer-grid equation residuals. Its physics-only
Kolmogorov setting supplies full-resolution initial conditions
\citep{li2021pino}. Physics-informed reconstruction methods use coarse or
sparse observations at multiple times, or a supplied coarse trajectory,
to constrain the evolution being reconstructed
\citep{kelshaw2022pisr,kelshaw2024pccnn,ren2023physr,page2025dynamics}.

In our reduced-observation experiments, each example supplies a spatially
reduced current-time field. The model uses its own predictions to supply
unresolved spatial content and learns from equation residuals without
paired future targets or later observations from that example. Evaluation
starts from full-resolution held-out states. The experiment therefore
tests whether reduced training observations suffice to learn a
full-resolution transition, with the test-time initial state supplied
(Appendix~\ref{app:reduced_observation_results_appendix}).

\section{Architecture and spatial-alignment implementation details}
\label{app:alignment_implementation}
\subsection{Convolutional backbone}
All principal aligned and unaligned convolutional U-Net models use one input state and the same system-dependent physical channels for input and prediction. Kolmogorov flow has one channel, Hasegawa--Wakatani turbulence has two, and 3D buoyant smoke has four. Each predicted state has the same number of physical channels as its input state. Endpoint models return one state, queried-time models return one state per query, and direct multi-state models use a time-major projection with $KC$ channels, which is reshaped into $K$ states with $C$ channels each.

The convolutional hierarchy uses residual encoder, decoder, and bottleneck feature blocks. Each encoder feature block contains one $3\times3$ convolution, each decoder feature block contains two $3\times3$ convolutions, and the bottleneck contains two $3\times3$ convolutions. Every feature convolution is followed by one-group Group Normalization and GELU activation. When input and output channel counts differ, the residual branch uses a $1\times1$ projection; otherwise, it uses the identity. GELU is applied after residual addition.

Downsampling uses a $2\times2$, stride-2 convolution followed by one-group Group Normalization and GELU. Upsampling uses a $2\times2$, stride-2 transpose convolution. At each decoder level, equal-resolution encoder and decoder representations are concatenated before the decoder feature block. Channel width doubles after every resolution reduction. For base width $w$ and $L$ factor-two resolution transitions, the channel sequence is
\begin{equation}
    (w,2w,\ldots,2^Lw).
\end{equation}
Kolmogorov models use $L=5$ transitions and hence six represented resolutions, with channel sequence $(w,2w,4w,8w,16w,32w)$. Hasegawa--Wakatani models use $L=4$ transitions and hence five represented resolutions, $(w,2w,4w,8w,16w)$. Increasing the Hasegawa--Wakatani hierarchy from four to five transitions did not improve validation performance, indicating that four transitions were sufficient to span the characteristic spatial scales resolved in this dataset.

Periodic convolutional models use circular padding. The 3D smoke models use zero padding on the nonperiodic domain. The aligned and unaligned convolutional U-Nets are otherwise matched. The aligned U-Net augments decoder upsamplers with displacement-producing channels, whereas the unaligned U-Net disables displacement prediction and fuses unwarped skip features directly.

\subsection{Swin backbone}
The Swin backbone uses convolutional patch projection, hierarchical factor-two downsampling, transpose-convolution upsampling, alternating regular and shifted windows, Layer Normalization, windowed multi-head self-attention, and MLP sub-blocks. Periodic models allow shifted-window interaction across the physical seam. The aligned and unaligned versions retain the same hierarchy and within-level processing and differ only in skip alignment.

\paragraph{Decoder-predicted displacement.}
In the principal aligned configuration, the transpose convolution at decoder level $\ell$ emits both feature channels and raw displacement channels. Only the displacement-producing weights and biases are initialized to zero, so the initial warp is the identity while the feature-producing channels retain their ordinary initialization. For raw displacement $a_\ell$,
\begin{equation}
    \delta_\ell=\delta_{\max}\tanh(a_\ell),
\end{equation}
with default $\delta_{\max}=0.25$ in normalized grid coordinates. The implementation uses backward sampling: output position $\mathbf{x}$ reads from source position $\mathbf{x}+\delta_\ell(\mathbf{x})$. In direct-output models, the displacement warps the encoder skip before fusion. In the queried-time model, the finest query-dependent stage predicts separate displacement fields for the encoder and upsampled decoder representations before their fusion.

\paragraph{Encoder-predicted displacement.}
For the encoder-predicted ablation, a local convolutional shift module acts directly on $E_\ell$ and emits the raw displacement field. Its weights and biases are zero initialized and the same bounded sampling operation is applied. Thus decoder- and encoder-predicted variants differ primarily in the representation from which correspondence is inferred, not in the interpolation operator.

\paragraph{Shared and per-channel displacement.}
A spatially shared predictor emits one $d$-dimensional field for all skip channels. In the per-channel formulation used by the principal models, the decoder emits one field per latent feature channel. This additional flexibility reflects the semantic diversity of latent channels rather than an assumption that channels correspond to separate physical fluids. The reported ablations compare shared and per-channel fields.

\paragraph{Independent and accumulated fields.}
The principal models predict displacement independently at each resolution. The implementation also supports accumulated shifts, in which a coarser normalized displacement is interpolated to the next finer level and added to its predicted displacement. Because per-channel warping and accumulated shifts are distinct design choices in the current implementation, accumulated shifts are not used with per-channel displacement. Reported configurations state explicitly when accumulated shifts are enabled.

\paragraph{Sampling and boundaries.}
Sampling is bilinear in two dimensions and trilinear in three dimensions with corner-aligned normalized coordinates. On an axis with $N$ feature cells, normalized shift $\delta$ corresponds to $\delta(N-1)/2$ cell spacings. For periodic domains, source coordinates are wrapped modulo the spatial extent and sampling is performed from a threefold tiled feature tensor so that interpolation is continuous across the seam. Non-periodic sampling uses zero padding outside the domain. These conventions match the boundary treatment used by the corresponding model blocks.

\subsection{Baseline architecture configurations}
\label{app:baseline_architectures}
All baseline architectures receive the same physical input state and predict the same system-dependent output variables as the corresponding aligned and unaligned convolutional U-Nets.

\paragraph{Swin U-Nets.}
The Kolmogorov and Hasegawa--Wakatani experiments use matched unaligned and aligned Swin U-Nets. They operate on $256\times256$ fields using a factor-eight patch projection, producing a $32\times32$ patch grid, followed by one factor-two hierarchy transition to $16\times16$. The hierarchy therefore contains two represented patch-grid resolutions. These models use window size 16, head counts $(8,16)$, channel doubling, two Swin blocks per encoder stage, two bottleneck blocks, and two decoder blocks. They use rotary positional encoding and no additional absolute or window-local positional embedding.

\paragraph{Vision Transformers.}
The Kolmogorov and Hasegawa--Wakatani baseline uses $8\times8$ nonoverlapping patches, six global-attention blocks, 16 attention heads, an MLP expansion ratio of four, two-dimensional rotary positional encoding, and no additive positional embedding. The ViT uses neither a class token nor a convolutional decoder. A linear token-wise regression head predicts one output patch per token and rearranges the patches into the physical field. The reported ViTs predict the physical state directly rather than adding a predicted residual to the input. Their embedding widths vary across the reported accuracy--cost operating points.

\paragraph{Fourier Neural Operators.}
For Kolmogorov flow and Hasegawa--Wakatani turbulence, we evaluate two four-layer FNO configurations. The smaller FNO uses 32 hidden channels and retains 64 Fourier modes along each spatial dimension. The larger FNO uses 64 hidden channels and retains 128 modes along each spatial dimension. Both are implemented using \texttt{neuraloperator} version 2.0.0.

\section{Temporal output and time-conditioning details}
\label{app:time_conditioning_details}
\paragraph{Direct multi-state output.}
For $K$ prescribed future states and $C$ physical channels, a non-time-conditioned direct model uses $KC$ final output channels ordered by time and channel, $[t_1c_1,\ldots,t_1c_C,t_2c_1,\ldots,t_Kc_C]$, and reshapes them to $B\times K\times C\times H\times W$ (with the analogous three-dimensional shape). All $K$ states are produced by one complete hierarchy evaluation.

\paragraph{Queried-time tensorization.}
A time-conditioned model accepts a scalar query, a query vector shared across a batch, or per-example queries in $[0,1]$. In the late-branch configuration, the query-independent trunk is evaluated once. At decoder level 1, the upsampling and skip merge are shared, after which the merged feature is expanded along the query axis. The batch and query dimensions are flattened for the conditioned decoder-level-1 feature block and the finest decoder level, then restored after final projection. Thus the expensive encoder, bottleneck, and lower decoder are not recomputed for each query.

\paragraph{Conditioning.}
The scalar query modulates normalized activations through feature-wise affine conditioning \citep{huang2017adain,perez2018film}, with related time-conditioning precedents in diffusion backbones \citep{nichol2021improved}. Convolutional blocks apply modulation after Group Normalization and Swin attention and MLP blocks after Layer Normalization \citep{wu2018groupnorm,ba2016layernorm}. The default scalar-time projection is linear and predicts channel-wise scale and shift vectors applied as
\begin{equation}
    h\leftarrow h\odot\bigl(1+\gamma(\tau)\bigr)+\beta(\tau).
\end{equation}
The final output projection is not conditioned directly; it acts on the query-conditioned finest-resolution representation. An MLP scalar projection, additive conditioning, residual scaling, and broader conditioning scopes are secondary variants. Late conditioning is an efficiency-oriented restriction rather than an assumption that coarse representations are time independent.

\paragraph{Time-conditioned encoder--decoder warping.}
At the finest late-conditioned upsampling stage, the auxiliary time-conditioned transpose convolution emits feature channels together with separate raw displacements for the encoder skip and upsampled decoder feature. Each is independently bounded with the same $\tanh$ parameterization before sampling. The two tensors can be warped in a single batched grid-sampling call when their shapes agree. The implementation also supports an encoder-only queried warp and full-hierarchy time conditioning; the principal queried-time results use late conditioning with encoder--decoder warping at the finest level.

\paragraph{Random temporal sampling.}
Evaluating all queried offsets during every optimizer update repeats the conditioned branch $K$ times. To reduce this cost, queried-time training can sample candidate offsets without replacement. Sampling uses random permutations of the candidate grid, so offsets are unique within each complete or partial draw before a new permutation is used. In supervised queried-time training, a sampled query is paired with its corresponding target for that batch element. In physics-informed training, a sampled residual interval requests the previous and next endpoints needed to evaluate that interval; the final endpoint is additionally requested when required by another active training component. Full output grids are used during evaluation and trajectory generation.

\paragraph{Autoregressive generation.}
Fixed-horizon models retain only the endpoint and advance by $N_{\mathrm{out}}$ stored intervals per complete call. Direct multi-state and queried-time models retain every requested state inside the current block; those states are recorded for evaluation, while only the final state is appended to the history used for the next block. When a history longer than one state is configured, the oldest state is removed and the predicted endpoint is appended. All reported experiments use a one-state history.

\section{Equation-supervised training details}
\label{app:physics_training_details}
For physics-informed training, the model produces $K=N_{\mathrm{out}}M$ internal states for positive $N_{\mathrm{out}}$, with $M$ generated intervals per stored-data interval. Both direct block output and queried-time output are supported. The implementation can represent predicted states directly or as increments relative to the supplied current state; the latter avoids reconstructing temporal differences by subtracting two nearly equal absolute single-precision states inside residual implementations. Absolute predicted states are still used for spatial PDE terms and evaluation.

The current state is prepended to the generated sequence, and the residual is evaluated on adjacent intervals. For Kolmogorov and Hasegawa--Wakatani dynamics, the time derivative is formed by a centered difference between adjacent generated states, while nonlinear and spatial terms are evaluated at their arithmetic midpoint. For linear terms this has the Crank--Nicolson form \citep{crank1947practical}; for nonlinear terms it is midpoint evaluation and is not generally identical to trapezoidal Crank--Nicolson. Appendix~\ref{app:hw_data} gives the spatial discretization of the Hasegawa--Wakatani residual.

The reported equation-supervised experiments use no future-state data loss; future reference fields are used only for diagnostics and evaluation.

\section{Temporal derivative and residual evaluation}
\label{app:temporal_derivatives}
Queried-time prediction makes $\widehat u(\tau)$ differentiable with respect to its temporal query wherever the constituent network operations support the required derivative. Direct automatic differentiation with respect to $\tau$, however, is not uniformly available for the aligned architecture because its decoder-conditioned correspondence uses differentiable grid sampling, for which the required forward-mode derivative was unavailable in the PyTorch implementation used in this work.

We therefore evaluate temporal derivatives from adjacent generated states using finite differences. This uses the same intermediate states required for trajectory output, applies consistently to both direct multi-state and queried-time models, and preserves the discrete-time convention of the system-specific residuals. Finite differences are used throughout the reported equation-supervised experiments.

\section{Spatially reduced observations and persistent unresolved state}
\label{app:reduced_observation_details}
\paragraph{Reduction and restoration.}
For the reported Kolmogorov experiments, $\mathcal D_r$ applies nonoverlapping average pooling by factor $r$ independently in each spatial direction. The pooled values are treated as block-center samples and interpolated bilinearly back to the $256\times256$ model grid using non-corner-aligned coordinates. Circular padding and subsequent cropping preserve periodicity during interpolation. Reduction factors $r=4$, $32$, $128$, and $256$ correspond to effective observed grids of $64\times64$, $8\times8$, $2\times2$, and $1\times1$, respectively.

\paragraph{Example-indexed persistent state.}
Each dataset sample carries the pair $(q,t_0)$ consisting of its source trajectory index and starting-time index. The persistent unresolved state is stored in a dictionary using this pair as its key and is initialized to zero unless an experiment explicitly enables deterministic initial cache noise. When the example is encountered, its cached field is transferred from CPU memory to the model device and added only to the newest history state. The clean current state is first reduced and restored, optional fresh training noise is then added, and the cached unresolved field is added last. After the forward pass, loss evaluation, backpropagation, and optimizer update, the cache is updated from a selected absolute internal prediction produced by the preceding forward pass; no second forward pass with the updated parameters is performed. The selected prediction is reduced and restored with the same observation operator, and its pooling complement is detached, transferred to CPU memory, and stored for the next presentation of that example. No gradients propagate through cache history, and unresolved fields are not exchanged among examples.

For selected internal index $k_{\mathrm{copy}}$, the persistent unresolved state is updated as
\begin{equation}
 h_i\leftarrow\widehat u_i^{(k_{\mathrm{copy}})}-\mathcal U_r\mathcal D_r\!\left(\widehat u_i^{(k_{\mathrm{copy}})}\right).
\end{equation}
Thus, whenever an example is encountered, its stored field is replaced by the unresolved component of the selected prediction.

\paragraph{Cache-update time.}
The reported reduced-input Kolmogorov experiments use $N_{\mathrm{out}}=1$ and $M=8$. For $r=4$, the cache is updated from the first internal prediction, corresponding to one eighth of a stored-data interval. The coarse observation already contains substantial spatial organization in this regime, so the early update limits displacement between that component and the retained unresolved structures. For $r=32$, $r=128$, and $r=256$, the cache is updated from the eighth and final internal prediction, allowing a longer interval over which initially absent structure can develop. These are reduction-dependent design choices rather than conclusions of an isolated update-time ablation.

\paragraph{Physics-time curriculum.}
For severe reductions, the finite-difference interval used in the training residual is temporarily enlarged early in optimization,
\begin{equation}
    \delta t_{\mathrm{phys}}^{(e)}=m^{(e)}\frac{\Delta t_{\mathrm{data}}}{M},
\end{equation}
with $m^{(e)}$ decreased linearly to one. For $r=128$, it decreases from $10$ to $1$ over epochs 1--20; for $r=256$, over epochs 1--30; $r=4$ uses $m^{(e)}=1$ throughout. Validation and final autoregressive evaluation always reset the multiplier to one.

\paragraph{Symmetry breaking.}
When $r=256$, average pooling leaves each training state spatially constant. The reported run initializes the persistent cache to zero and adds independent zero-mean Gaussian white noise during training. At epoch $e$, its standard deviation relative to the population standard deviation of the corresponding channel in the clean training split is $0.1\,2^{-(e-1)/5}$. The noise is sampled freshly and is used only to break spatial symmetry; it does not encode the reference spatial spectrum or a withheld fine-scale realization.

\paragraph{Scope and additional controls.}
The reduced-observation experiment concerns the information required to train a full-resolution transition model. Full-resolution held-out states initialize evaluation rollouts, and no subsequent reference state is supplied to the model. Fresh input noise is used only where explicitly identified, including the spatially uniform observation experiment and the fresh-noise controls reported below. It is not part of the other persistent-unresolved-state configurations.

\section{Supplementary Experimental Results}
\label{app:supplementary_experimental_results}

\subsection{Trajectory splits and comparison protocol}
\label{app:experimental_protocol}

Each run seed determines model initialization and a trajectory or temporal-segment partition constructed before temporal windows are enumerated. Samples from one trajectory or segment never cross the train/test boundary within a run. Learning-rate selection uses validation seeds 32 and 42 under a common search budget, whereas final reporting uses seeds 2, 12, and 22. Metrics from the final runs are not used for learning-rate selection. Partitions are generated independently across seeds and may therefore overlap, but directly compared configurations use the same partition for each seed.

\paragraph{Relative $L_2$ error.}
For predicted and reference fields
on a spatial grid $\Omega_h$, we compute the relative field error separately
for every sample $b$ and physical channel $c$,
\begin{equation}
\mathcal E_{\mathrm{rel}}(\widehat u,u)
=
\frac{1}{BC}
\sum_{b=1}^{B}\sum_{c=1}^{C}
\left[
\frac{
\sum_{\mathbf{x}\in\Omega_h}
(\widehat u_{bc}(\mathbf{x})-u_{bc}(\mathbf{x}))^2
}{
\max\!\left(
\sum_{\mathbf{x}\in\Omega_h}u_{bc}(\mathbf{x})^{2},\epsilon
\right)
}
\right]^{1/2},
\qquad \epsilon=10^{-5}.
\label{eq:relative_error}
\end{equation}
The spatial sums cover all grid points in two or three dimensions. Errors are normalized
separately for each physical channel and then averaged with equal weight over
channels and samples, so larger-amplitude channels do not dominate
multichannel Hasegawa--Wakatani or smoke results. For multi-state outputs, the
same reduction additionally averages over all evaluated output times.
Complete evaluation scripts accompany the individual run records.

\paragraph{Supervised training loss.}
Endpoint-only, direct multi-state, and queried-time data-supervised models are
trained using the same relative-error reduction reported for evaluation,
given in Eq.~\eqref{eq:relative_error}. For direct multi-state models, the loss
is additionally averaged over all predicted output times. For queried-time
models trained with random temporal sampling, it is evaluated between each
sampled prediction and its corresponding target. The reported target-free
equation-supervised models do not use this data loss during training; they are
optimized using the system-specific equation residuals described above.

\paragraph{Autoregressive and statistical evaluation.}
Endpoint-only models return one state per invocation. Direct multi-state and
queried-time models retain all returned stored-data checkpoints, while the
last state of each outer block initializes the next invocation. Spatial and
temporal spectra and autocorrelations are computed independently for each
held-out trajectory or Hasegawa--Wakatani temporal segment before averaging;
segments are never concatenated across their boundaries. Accelerator timing
uses synchronized measurements after untimed warm-up calls.

\paragraph{Matched architectural comparisons.}
The principal comparisons are controlled architectural interventions. The aligned and unaligned convolutional U-Nets share the same residual backbone, hidden-channel width,
number of resolution transitions, optimizer, learning rate and schedule,
epoch count, trajectory split, and random seeds; they differ only in the
skip-alignment mechanism. The same matching is used for aligned and unaligned
Swin models. Kolmogorov convolutional hierarchies use five factor-two
resolution transitions, giving six represented resolutions. Hasegawa--Wakatani hierarchies use four transitions, giving five represented resolutions.
Increasing the Hasegawa--Wakatani hierarchy from four to five transitions did
not improve validation performance, indicating that four transitions were
sufficient to span the characteristic spatial scales resolved in this dataset.
These depths are fixed rather than optimized separately for aligned and
unaligned variants.

\paragraph{Optimization and computational setup.}
The supervised architecture comparisons on Kolmogorov flow and
Hasegawa--Wakatani turbulence use 48 training epochs and batch sizes of 2
and 4, respectively. Principal equation-supervised experiments use batch size 2.
Unless explicitly identified as an AdamW optimization, models are trained with
Adam. Learning rates are selected using the validation seeds, and final-test
trajectories are not used for learning-rate, architecture, or checkpoint
selection.

All reported results use the same custom epoch-wise learning-rate schedule.
Let $E$ denote the total number of training epochs,
$H=\max(1,\lfloor E/2\rfloor)$, and
$F=\max(1,\lfloor E/5\rfloor)$. At zero-based scheduler epoch $e$, the
learning rate is
\begin{equation}
    \eta_e
    =
    \eta_0
    \left[
        0.8-0.5\cos\!\left(\frac{2\pi e}{H}\right)
    \right]
    \begin{cases}
        1, & e < H,\\[1mm]
        \exp\!\left[-(e-H)/F\right], & e\geq H,
    \end{cases}
    \label{eq:app_learning_rate_schedule}
\end{equation}
where $\eta_0$ is the configured base learning rate. The oscillatory factor is
active throughout training, while its envelope decays exponentially during
the second half. The scheduler is implemented with PyTorch
\texttt{LambdaLR} and advanced once after each completed training epoch.
Learning-rate searches vary $\eta_0$ while retaining this schedule. The schedule does not impose a minimum learning-rate floor.

The reduced-observation Kolmogorov models use Adam with base learning rate
$5\times10^{-4}$, 144 epochs, and batch size 2. The supplemental 160-epoch
Hasegawa--Wakatani optimization uses AdamW with weight decay $0.1$ and base
learning rate $10^{-4}$. For the reported 2D experiments, each model was trained and evaluated on a single NVIDIA A100 GPU with 80\,GB of memory. For the reported 3D experiments, each model was trained and evaluated on a single NVIDIA B200 GPU. Reported wall-clock training and generation
times were measured on this hardware. The FNO environment uses
\texttt{neuraloperator} version 2.0.0.

\begin{table}[t]
\centering
\caption{Principal system and training settings for Kolmogorov flow and Hasegawa--Wakatani turbulence. Learning rates vary across model families and are selected using validation data.}
\label{tab:training_configurations}
\small
\begin{tabular}{lcc}
\toprule
Setting & Kolmogorov & Hasegawa--Wakatani \\
\midrule
Physical channels & 1 & 2 \\
Input history states & 1 & 1 \\
Convolutional transitions & 5 & 4 \\
Supervised epochs & 48 & 48 \\
Supervised batch size & 2 & 4 \\
Equation-supervised batch size & 2 & 2 \\
Domain & periodic & periodic \\
\bottomrule
\end{tabular}
\end{table}

\paragraph{Width and learning-rate selection.}
We evaluate predefined hidden-channel widths and retain the operating points to
characterize accuracy as a function of training time, inference time, memory,
and parameter count. Width is therefore a scaling variable rather than a
single selected hyperparameter. Learning rate is selected from the same
predefined search space and with the same two-seed budget for convolutional,
Swin, Fourier, and vision-transformer models. Training schedules, epoch
budgets, and input information are otherwise identical within each system and
prediction regime. The aligned and unaligned members of a matched pair use the
same selected learning rate. Final means and sample standard deviations use
seeds 2, 12, and 22; best-seed values are shown only as descriptive operating
points.

\subsection{Complete supervised results and seed robustness}
\label{app:complete_supervised_results}
The main text summarizes the principal 32-channel comparisons and the $n_t=4$ accuracy--cost view. This appendix expands the analysis across available widths, outer prediction intervals, output parameterizations, and evaluation horizons. Filled markers denote seed means, open stars denote best completed seeds, and error bars denote sample standard deviations. All convolutional comparisons and most ViT and FNO comparisons contain three completed seeds. A missing or zero-length error bar should be interpreted together with the reported run count rather than as evidence of negligible initialization sensitivity.

\begin{figure*}[t]
\centering
\includegraphics[width=\textwidth]{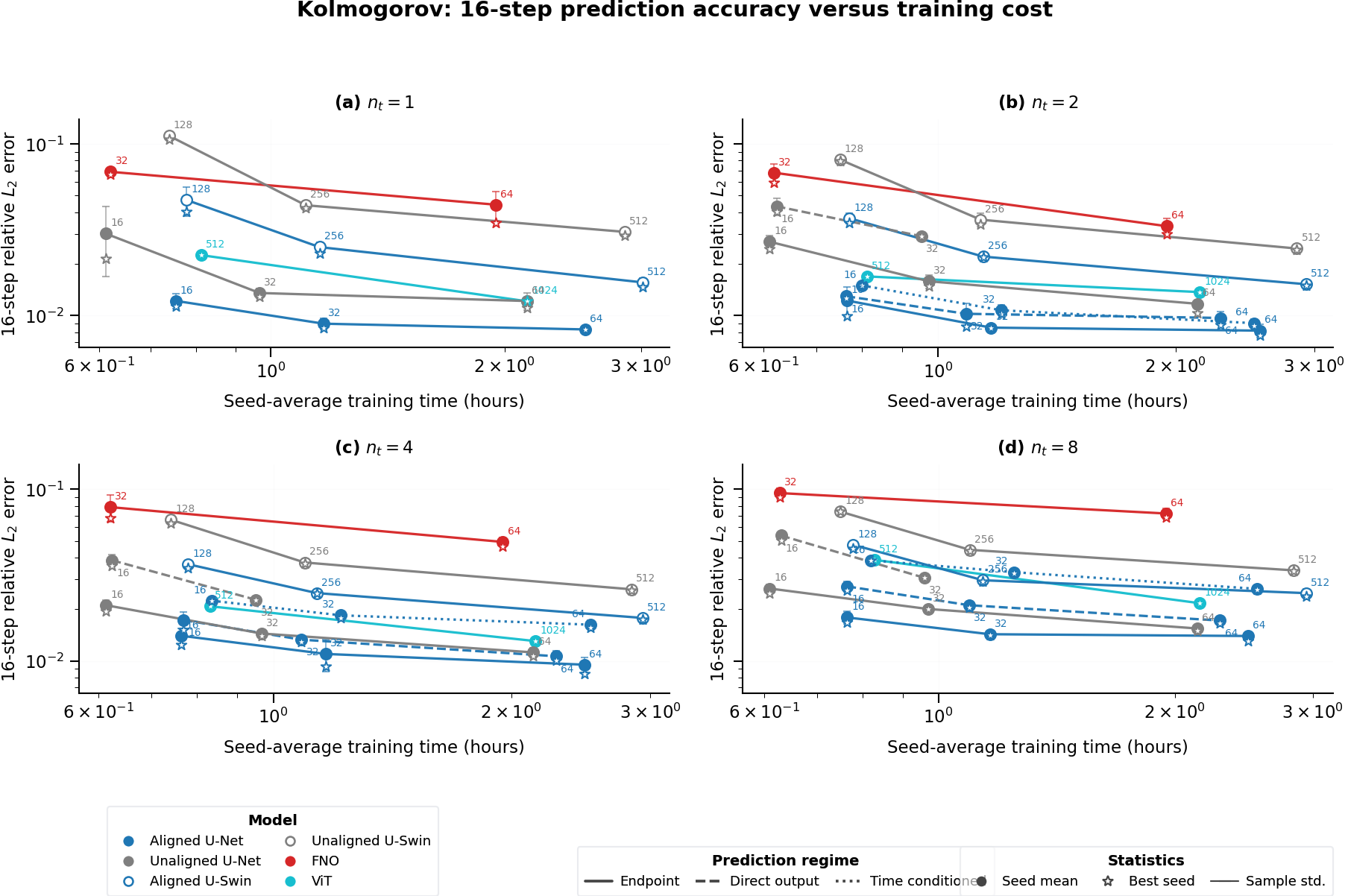}
\caption{\textbf{Kolmogorov short-horizon accuracy versus measured training cost.} Relative $L_2$ error after 16 stored-data forecast steps for $n_t\in\{1,2,4,8\}$. Curves connect widths within the same model family and prediction regime. Filled markers show seed means, open stars show best completed seeds, and error bars show sample standard deviations. Numeric labels give hidden-channel counts. Comparison with Fig.~\ref{fig:app_kolmogorov_64step_cost} shows that the aligned--unaligned separation generally increases over longer autoregressive rollout.}
\label{fig:app_kolmogorov_16step_cost}
\end{figure*}

\begin{figure*}[t]
\centering
\includegraphics[width=\textwidth]{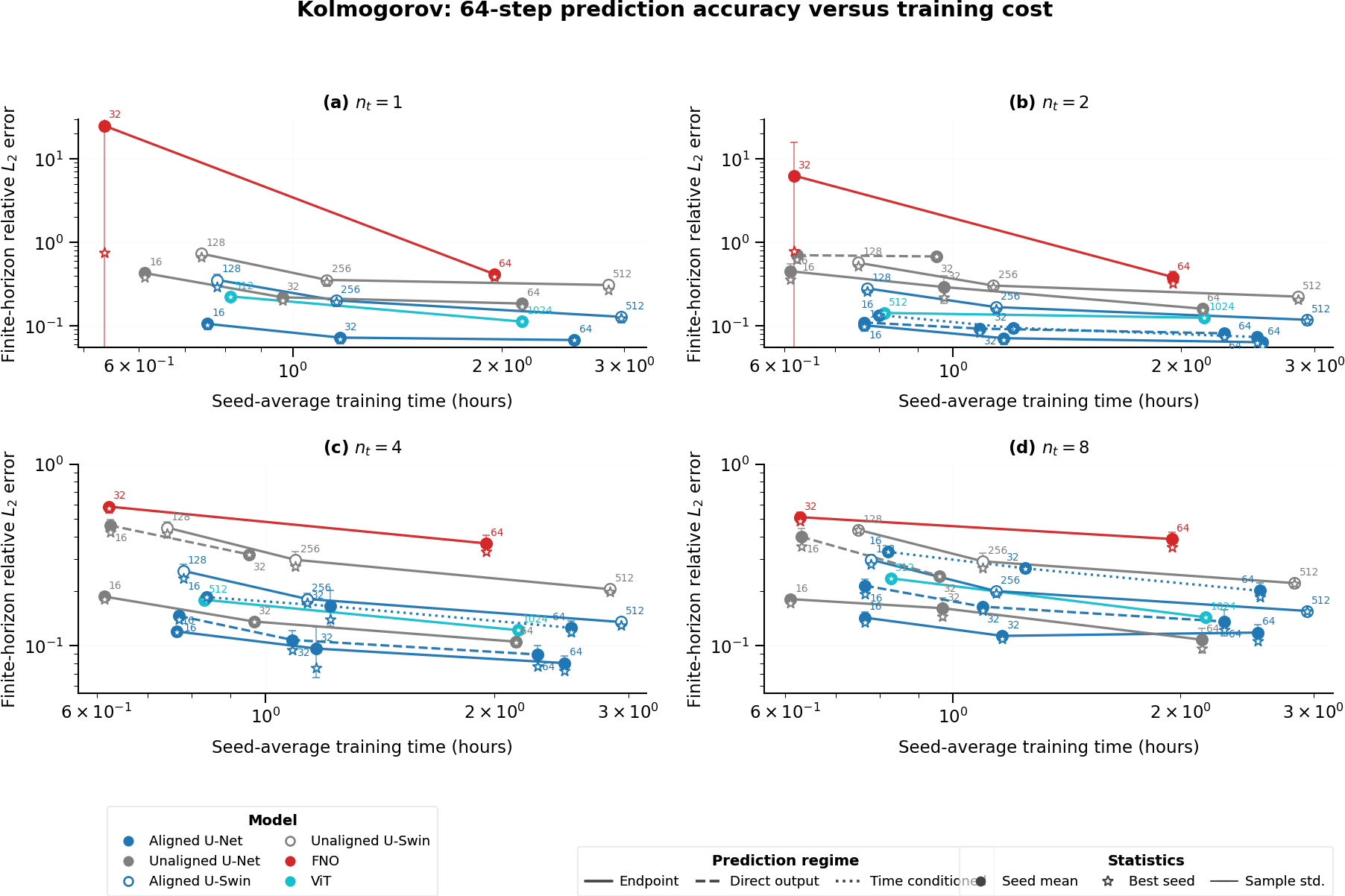}
\caption{\textbf{Kolmogorov longer-horizon accuracy versus measured training cost.} Relative $L_2$ error after 64 stored-data forecast steps for $n_t\in\{1,2,4,8\}$. Plotting conventions match Fig.~\ref{fig:app_kolmogorov_16step_cost}. Alignment improves the convolutional accuracy--cost region throughout the interval sweep, with the largest separations at shorter outer intervals and for multi-state prediction. Several FNO operating points that remain finite at short horizon become highly inaccurate or unstable by step 64.}
\label{fig:app_kolmogorov_64step_cost}
\end{figure*}

\paragraph{Kolmogorov dependence on evaluation horizon.}
Figures~\ref{fig:app_kolmogorov_16step_cost} and~\ref{fig:app_kolmogorov_64step_cost} report the same model families and outer intervals at rollout steps 16 and 64. At step 16, aligned and unaligned convolutional models are already separated at most matched operating points, but the differences are generally modest compared with step 64. The separation grows after repeated autoregressive composition, especially for $n_t=1$ and $2$ and for direct multi-state output. For example, the 32-channel endpoint models at $n_t=1$ differ by only about a factor of $1.5$ at step 16 but by about a factor of $3$ at step 64. The persistence of the ordering across both horizons, together with its amplification at step 64, shows that alignment improves rollout stability rather than merely the accuracy of the first few transitions.

\paragraph{Robustness across width and outer interval.}
The complete step-64 sweep supports the conclusions drawn from the 32-channel curves in the main figure. Aligned U-Nets improve over matched unaligned U-Nets across all displayed widths at $n_t=1$ and remain favorable throughout the interval sweep. At $n_t=1$, the seed-mean reduction is approximately $4.0\times$, $3.0\times$, and $2.7\times$ at widths 16, 32, and 64, respectively. A 16-channel aligned model also outperforms the 64-channel unaligned model, demonstrating that the gain is not explained by additional capacity. Moderate intervals preserve the aligned endpoint accuracy while reducing complete hierarchy evaluations, whereas $n_t=8$ increasingly exposes the difficulty of learning a longer transition.

\paragraph{Interpretation of best and average performance.}
Best-seed markers identify the best completed realization but are not used as the sole robustness statistic. The principal conclusions are supported by seed means wherever replicated runs are available. Some exploratory model families and several 32-channel unaligned multi-state configurations contain only one completed run; these points are retained to document the available operating points but are not used alone to establish robustness. The fully replicated 16-channel multi-state comparison discussed in Appendix~\ref{app:multistate_ablation_results} provides the cleaner aligned--unaligned test for that regime.

\subsection{Alignment-design ablations}
\label{app:alignment_design_ablation}
\label{app:alignment_ablation_results}
We compare the same four skip-alignment variants for Kolmogorov flow and Hasegawa--Wakatani turbulence. The ablation varies the representation used to predict displacement, whether one displacement is shared across latent channels or independently predicted for each channel, and whether alignment is applied only at the finest decoder merge or at every decoder resolution. These experiments compare aligned convolutional architectures only; aligned--unaligned comparisons are reported separately in the principal architecture results.

\paragraph{Variants and protocol.} Let $E_\ell$ denote the input-time encoder feature and $D_{\ell+1}$ the coarser, future-oriented decoder representation, with $\ell=0$ the finest decoder merge. In \emph{encoder-predicted alignment}, a local convolution acting on $E_\ell$ predicts the displacement used to sample that skip feature. In \emph{decoder-predicted alignment}, decoder upsampling jointly emits the upsampled decoder feature and displacement field, so correspondence is inferred from the future-oriented decoder path. A \emph{shared} displacement applies one two-component field to every latent channel at a resolution, whereas a \emph{per-channel} displacement predicts an independent field for each latent skip channel. \emph{Finest-level} alignment warps only the highest-resolution skip, whereas \emph{all-level} alignment independently warps every decoder skip.

\begin{figure*}[t]
\centering
\includegraphics[width=\textwidth]{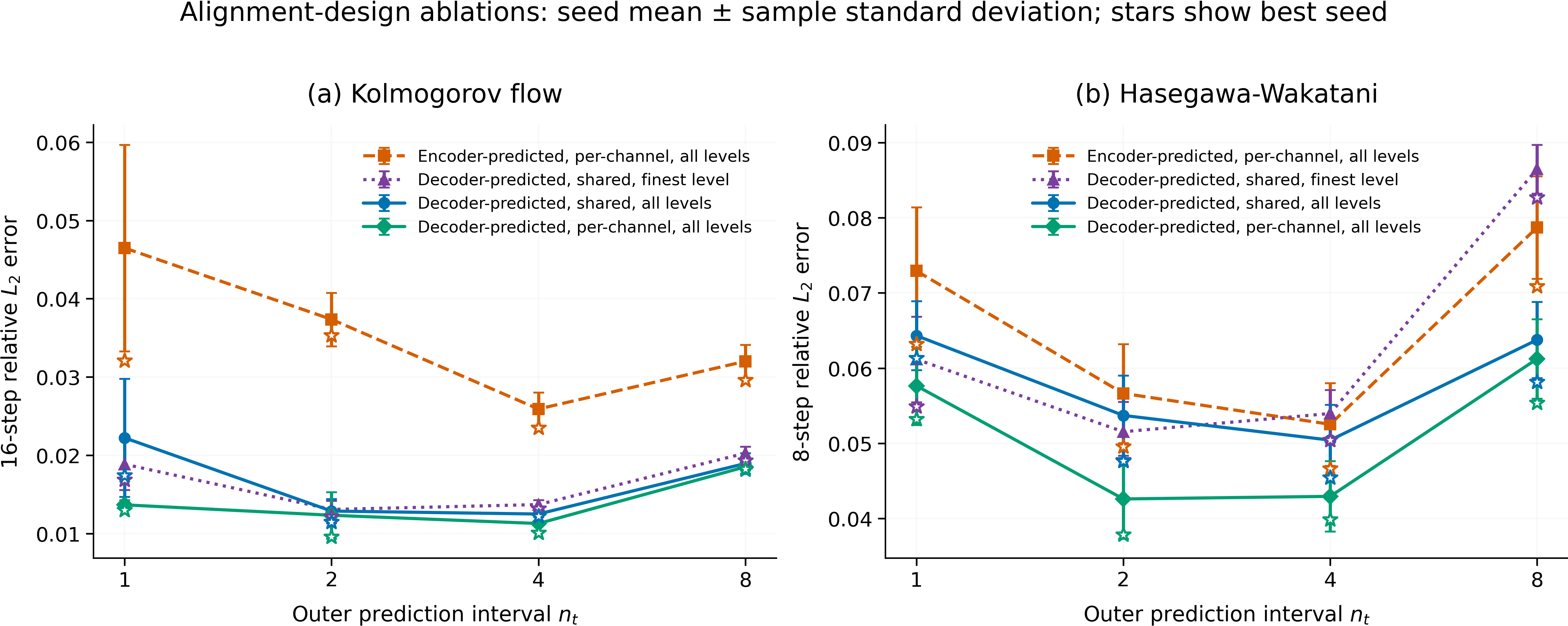}
\caption{\textbf{Alignment-design ablations.} These plots compare the performance of aligned convolutional models under four matched choices for skip alignment between encoder and decoder representations. Lines and filled markers show seed means, error bars show sample standard deviations, and open stars show the best completed seed. (a) Kolmogorov-flow relative $L_2$ error after 16 stored-data forecast steps. (b) Hasegawa--Wakatani relative $L_2$ error after eight stored-data forecast steps. The logarithmic horizontal axis gives the outer prediction interval $n_t$, the number of stored-data time steps advanced by one complete model invocation. Labels identify the representation used to predict displacement, whether displacement is shared or channel specific, and whether only the finest skip or all skip resolutions are aligned.}
\label{fig:alignment_design_ablation}
\end{figure*}

The outer prediction interval $n_t$ is the number of consecutive stored-data time steps advanced by one complete model invocation. Thus, a model with $n_t=4$ advances four saved-data intervals per invocation before its final prediction initializes the next autoregressive block. We evaluate $n_t\in\{1,2,4,8\}$. All Kolmogorov runs use 16 hidden channels and learning rate $10^{-3}$; all Hasegawa--Wakatani runs use 32 hidden channels and learning rate $10^{-3}$. Kolmogorov performance is measured by relative $L_2$ error after 16 stored-data forecast steps, and Hasegawa--Wakatani performance after eight stored-data forecast steps. Figure~\ref{fig:alignment_design_ablation} and Table~\ref{tab:alignment_design_ablation} report only the four parameter combinations present for both systems.

\begin{table*}[t]
\centering
\scriptsize
\setlength{\tabcolsep}{3.2pt}
\caption{\textbf{Numerical results for the matched alignment-design ablations in Figure~\ref{fig:alignment_design_ablation}.} Best is the lowest error among completed seeds. Mean and sample standard deviation are computed across the reported runs, and Seeds gives the number of unique completed seeds. Kolmogorov uses relative $L_2$ error after 16 stored-data forecast steps, and Hasegawa--Wakatani after eight stored-data forecast steps.}
\label{tab:alignment_design_ablation}
\begin{tabular}{llrrrr}
\toprule
System & Alignment variant & $n_t$ & Best & Mean $\pm$ std. & Seeds \\
\midrule
Kolmogorov & Encoder-predicted, per-channel, all levels & 1 & 0.0321 & 0.0465 $\pm$ 0.0132 & 3 \\
 & Encoder-predicted, per-channel, all levels & 2 & 0.0353 & 0.0374 $\pm$ 0.0034 & 3 \\
 & Encoder-predicted, per-channel, all levels & 4 & 0.0235 & 0.0259 $\pm$ 0.0021 & 3 \\
 & Encoder-predicted, per-channel, all levels & 8 & 0.0296 & 0.0320 $\pm$ 0.0021 & 3 \\
 & Decoder-predicted, shared, finest level & 1 & 0.0169 & 0.0189 $\pm$ 0.0033 & 3 \\
 & Decoder-predicted, shared, finest level & 2 & 0.0122 & 0.0131 $\pm$ 0.0011 & 3 \\
 & Decoder-predicted, shared, finest level & 4 & 0.0132 & 0.0137 $\pm$ 0.0006 & 3 \\
 & Decoder-predicted, shared, finest level & 8 & 0.0193 & 0.0203 $\pm$ 0.0008 & 3 \\
 & Decoder-predicted, shared, all levels & 1 & 0.0174 & 0.0222 $\pm$ 0.0075 & 3 \\
 & Decoder-predicted, shared, all levels & 2 & 0.0115 & 0.0129 $\pm$ 0.0016 & 3 \\
 & Decoder-predicted, shared, all levels & 4 & 0.0122 & 0.0125 $\pm$ 0.0004 & 3 \\
 & Decoder-predicted, shared, all levels & 8 & 0.0182 & 0.0189 $\pm$ 0.0013 & 3 \\
 & Decoder-predicted, per-channel, all levels & 1 & 0.0130 & 0.0137 $\pm$ 0.0006 & 3 \\
 & Decoder-predicted, per-channel, all levels & 2 & 0.0096 & 0.0123 $\pm$ 0.0030 & 3 \\
 & Decoder-predicted, per-channel, all levels & 4 & 0.0101 & 0.0113 $\pm$ 0.0011 & 3 \\
 & Decoder-predicted, per-channel, all levels & 8 & 0.0182 & 0.0185 $\pm$ 0.0004 & 3 \\
\midrule
Hasegawa--Wakatani & Encoder-predicted, per-channel, all levels & 1 & 0.0632 & 0.0729 $\pm$ 0.0085 & 3 \\
 & Encoder-predicted, per-channel, all levels & 2 & 0.0496 & 0.0566 $\pm$ 0.0066 & 3 \\
 & Encoder-predicted, per-channel, all levels & 4 & 0.0466 & 0.0525 $\pm$ 0.0055 & 3 \\
 & Encoder-predicted, per-channel, all levels & 8 & 0.0709 & 0.0787 $\pm$ 0.0068 & 3 \\
 & Decoder-predicted, shared, finest level & 1 & 0.0549 & 0.0612 $\pm$ 0.0057 & 3 \\
 & Decoder-predicted, shared, finest level & 2 & 0.0477 & 0.0515 $\pm$ 0.0040 & 3 \\
 & Decoder-predicted, shared, finest level & 4 & 0.0504 & 0.0540 $\pm$ 0.0032 & 3 \\
 & Decoder-predicted, shared, finest level & 8 & 0.0827 & 0.0865 $\pm$ 0.0033 & 3 \\
 & Decoder-predicted, shared, all levels & 1 & 0.0613 & 0.0643 $\pm$ 0.0046 & 3 \\
 & Decoder-predicted, shared, all levels & 2 & 0.0476 & 0.0537 $\pm$ 0.0053 & 3 \\
 & Decoder-predicted, shared, all levels & 4 & 0.0454 & 0.0504 $\pm$ 0.0047 & 3 \\
 & Decoder-predicted, shared, all levels & 8 & 0.0581 & 0.0638 $\pm$ 0.0051 & 3 \\
 & Decoder-predicted, per-channel, all levels & 1 & 0.0532 & 0.0576 $\pm$ 0.0052 & 3 \\
 & Decoder-predicted, per-channel, all levels & 2 & 0.0379 & 0.0426 $\pm$ 0.0053 & 3 \\
 & Decoder-predicted, per-channel, all levels & 4 & 0.0398 & 0.0429 $\pm$ 0.0047 & 3 \\
 & Decoder-predicted, per-channel, all levels & 8 & 0.0554 & 0.0612 $\pm$ 0.0053 & 3 \\
\bottomrule
\end{tabular}
\end{table*}

\paragraph{Predictor source has the dominant effect.} The clean matched comparison holds per-channel, all-level alignment fixed and changes only the representation used to predict displacement. Decoder prediction reduces the Kolmogorov seed mean by 70.6\%, 67.0\%, 56.4\%, and 42.1\% for $n_t=1,2,4,$ and $8$, respectively; the corresponding Hasegawa--Wakatani reductions are 21.0\%, 24.8\%, 18.3\%, and 22.2\%. The improvement persists across systems and outer intervals, supporting the use of a future-oriented decoder representation to infer correspondence.

\paragraph{Shared versus per-channel correspondence.} With decoder prediction and all-level alignment fixed, per-channel displacement improves the seed mean at every tested interval in both systems. The reductions are 2--38\% for Kolmogorov flow and 4--21\% for Hasegawa--Wakatani. The effect is secondary to predictor source but is consistent in direction, indicating that different latent channels benefit from independently selected source locations.

\paragraph{Finest-level versus all-level alignment.} With decoder prediction and shared displacement fixed, extending alignment from the finest skip to all decoder resolutions has the smallest and least uniform effect. For Kolmogorov flow, all-level alignment is worse at $n_t=1$ but modestly better for $n_t=2,4,$ and $8$. For Hasegawa--Wakatani, it is slightly worse at $n_t=1$ and $2$ but better at $n_t=4$ and substantially better at $n_t=8$. Coarser-level alignment therefore becomes most useful for longer outer transitions, while the finest skip can be sufficient at short intervals.

\paragraph{Overall interpretation.} Across the common parameter matrix, decoder prediction is the principal design choice, per-channel displacement provides a smaller consistent refinement, and all-level coverage provides a more interval-dependent refinement. The decoder-predicted per-channel all-level variant has the lowest seed mean at every tested $n_t$ for both systems except that the Kolmogorov shared and per-channel all-level means are nearly tied at $n_t=2$. Small differences among secondary variants should therefore not be overinterpreted, whereas the cross-system advantage of decoder-predicted correspondence is robust.

\subsection{Baseline and accuracy--cost comparisons}
\label{app:baseline_cost_results}
This section extends the main-text accuracy--cost comparison to additional outer intervals for Hasegawa--Wakatani turbulence and to long-rollout spectral errors for Kolmogorov flow and Hasegawa--Wakatani turbulence. Training time is measured wall-clock time for the reported implementation and hardware, so the horizontal axis should be interpreted as an empirical operating cost rather than an architecture-independent complexity measure.

\begin{figure*}[t]
\centering
\includegraphics[width=\textwidth]{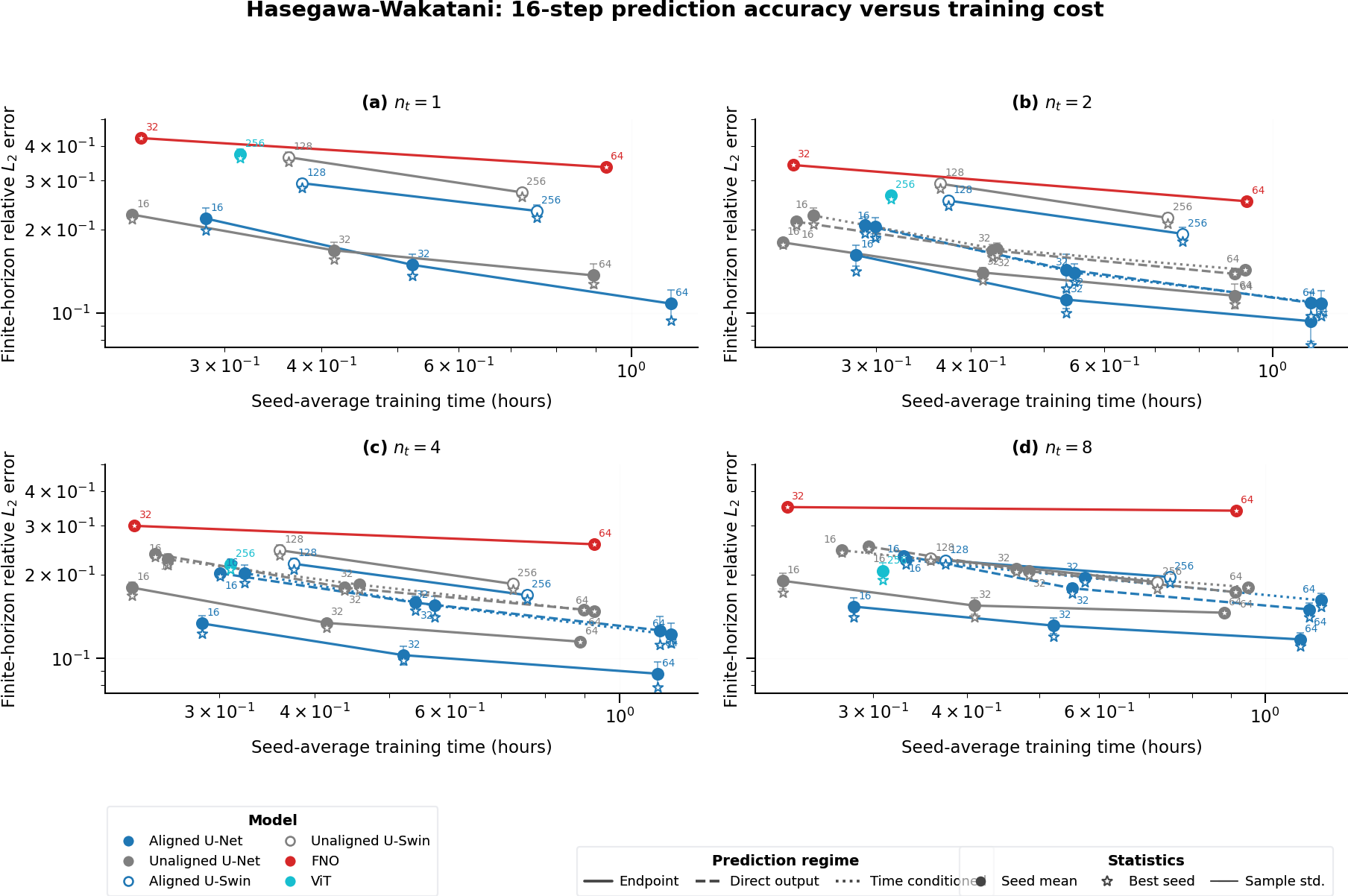}
\caption{\textbf{Hasegawa--Wakatani finite-horizon accuracy versus measured training cost.} Relative $L_2$ error after 16 stored-data forecast steps for $n_t\in\{1,2,4,8\}$. Filled markers show seed means, open stars show best completed seeds, error bars show sample standard deviations, and numeric labels give hidden-channel counts. The aligned convolutional models provide the strongest completed accuracy--cost region, while the shallow Swin results qualitatively demonstrate that alignment can also benefit windowed-attention hierarchies. Exact completed-run counts accompany the released numerical results.}
\label{fig:app_hw_16step_cost}
\end{figure*}

\paragraph{Hasegawa--Wakatani accuracy--cost results.}
Figure~\ref{fig:app_hw_16step_cost} reports step-16 error for all evaluated HW outer intervals. The aligned U-Net improves over its matched unaligned counterpart across the principal width and interval comparisons, while direct and queried-time multi-state prediction remain similar through moderate block lengths. The aligned--unaligned gap is smaller than for long-horizon Kolmogorov prediction but is consistent across the displayed 32-channel endpoint sweep. The shallow Swin comparisons provide a qualitative test with a different within-level mixer: the tested models use a factor-four patch projection followed by one factor-two hierarchy transition, giving two represented patch-grid resolutions. Alignment improves most matched Swin operating points, supporting transfer of the mechanism beyond convolution, but the experiment is not a general ranking of convolutional and attention-based hierarchies.

\subsubsection{Representative Hasegawa--Wakatani rollout and spatial spectra}
\label{app:hw_trajectory_example}

\begin{figure*}[t]
\centering
\includegraphics[width=\textwidth]{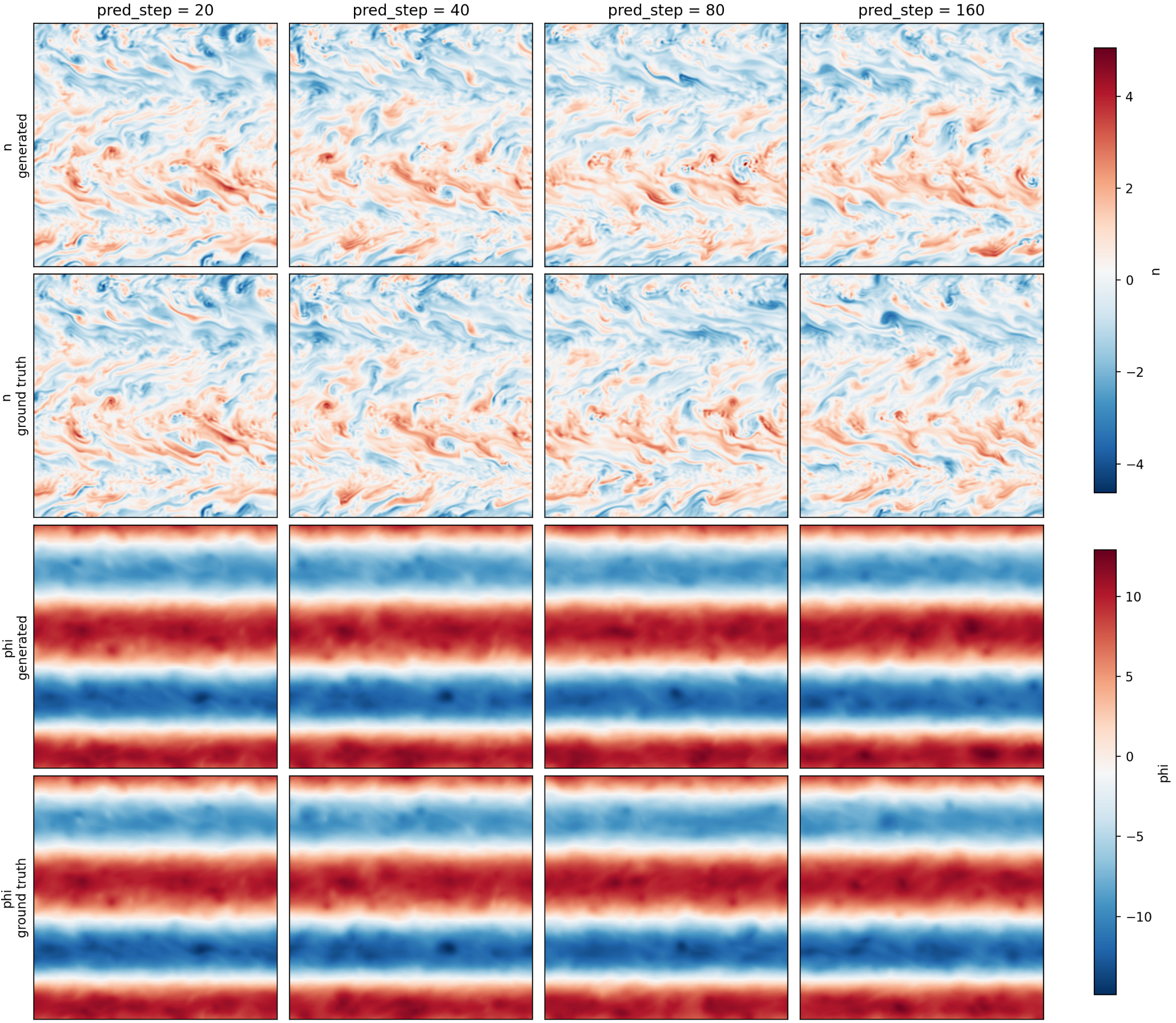}
\caption{\textbf{Transition from trajectory-level to statistical agreement in a
Hasegawa--Wakatani rollout.} Generated and reference density $n$ and
electrostatic potential $\phi$ at forecast steps 20, 40, 80, and 160. The
rollout is produced by the completed 32-channel aligned U-Net with the lowest
16-step relative $L_2$ error for $n_t=4$ endpoint-only prediction. Generated
fields are shown above their corresponding references, with a common color
scale within each physical channel. Through step 40, the prediction reproduces the same evolving structures at
approximately the same locations as the reference. Pointwise differences
become substantial by step 80, and by step 160 the generated trajectory no
longer corresponds to the particular reference realization. Because these
checkpoints extend many Lyapunov times beyond the initial condition, the later
fields should be interpreted together with the long-rollout statistical
comparisons rather than as exact pointwise forecasts.}
\label{fig:app_hw_supervised_trajectory}
\end{figure*}

Figure~\ref{fig:app_hw_supervised_trajectory} illustrates the transition from
trajectory-level to statistical agreement during a long
Hasegawa--Wakatani rollout. The displayed model is the completed 32-channel
aligned U-Net with the lowest 16-step relative $L_2$ error at $n_t=4$ under
endpoint-only prediction. Through step 40, the generated density and potential
closely track the reference fields, reproducing the same evolving structures
at approximately the same locations. By step 80, differences in the positions
and shapes of individual structures become substantial, although the generated
fields retain the characteristic multiscale density fluctuations and
large-scale zonal organization of the potential. At step 160, the generated
trajectory no longer corresponds pointwise to the particular reference
realization. Exact frame-by-frame agreement is not expected over such a long
rollout: because one prediction step corresponds to $0.5$ normalized time
units, the displayed steps 20, 40, 80, and 160 correspond to normalized times
10, 20, 40, and 80, respectively, all many times longer than the dimensionless
Lyapunov time of less than one normalized time
unit~\citep{pedersen1996lyapunov}. Agreement at the later horizons should
therefore be assessed through spatial and temporal statistics rather than
pointwise field comparisons.

\begin{figure}[t]
\centering
\includegraphics[width=0.78\textwidth]{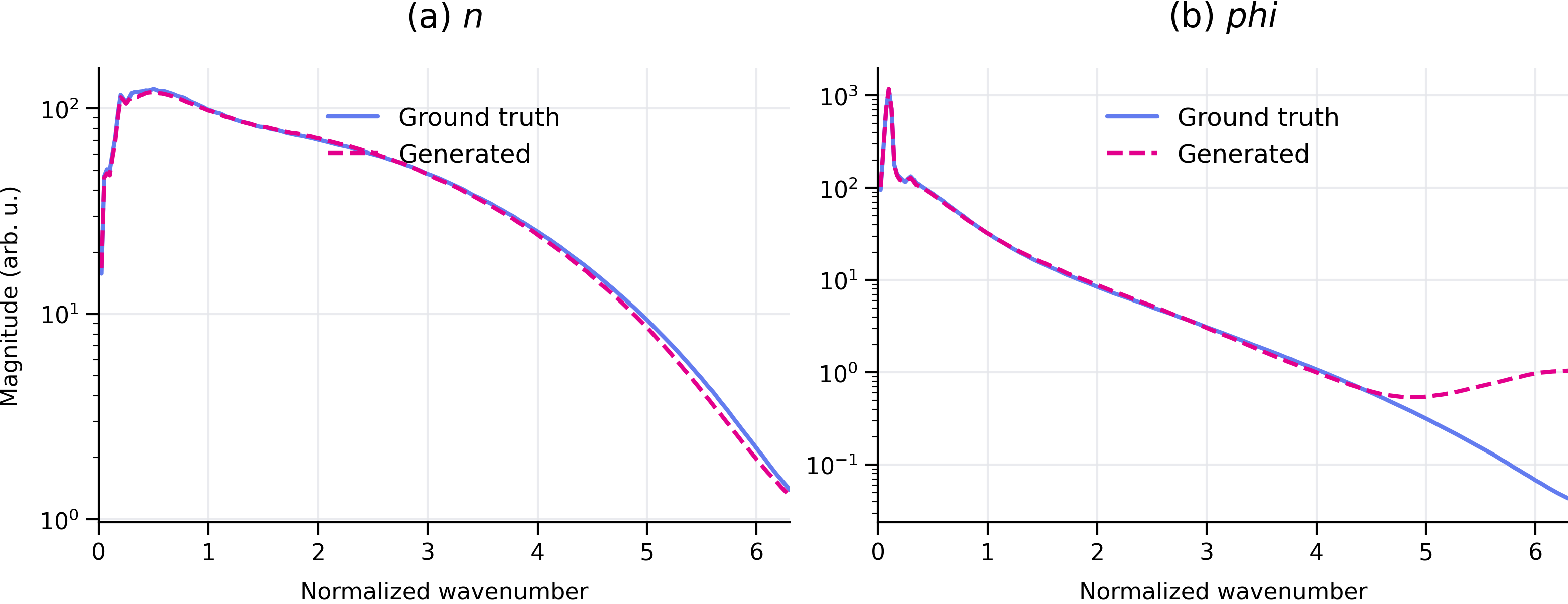}
\caption{\textbf{Long-rollout spatial spectra for the Hasegawa--Wakatani
trajectory model.} Time-averaged spatial spectra of (a) density $n$ and (b)
electrostatic potential $\phi$ for generated and reference rollouts from the
same model configuration as
Figure~\ref{fig:app_hw_supervised_trajectory}. Statistics are computed
separately for each of the four held-out temporal segments and then averaged.
The spectra agree closely across the dynamically significant wavenumber
range. The visible separation in the high-wavenumber tail of $\phi$ occurs at
magnitudes approximately three orders below the dominant harmonic and is
emphasized by the logarithmic vertical scale.}
\label{fig:app_hw_supervised_trajectory_spectra}
\end{figure}

The spatial spectra in
Figure~\ref{fig:app_hw_supervised_trajectory_spectra} remain closely matched
after pointwise correspondence with the particular reference trajectory is
lost. For both fields, generated and
reference spectra agree over the wavenumber range carrying nearly all spectral
magnitude. The visible high-wavenumber difference for $\phi$ is confined to a
very low-magnitude tail, approximately three orders below the dominant
harmonic, and would be visually negligible on a linear scale. The autonomous
rollout therefore preserves the principal distribution of spatial scales even
when comparison with the particular reference realization is no longer
meaningful.

The field panels show one held-out temporal segment and the model realization
selected by its lowest 16-step error. They are therefore illustrative rather
than an aggregate robustness result. In contrast, the spectra are computed
separately over all four held-out temporal segments and then averaged. The
seed-level finite-horizon and spectral comparisons elsewhere in this appendix
remain the basis for comparisons across model configurations.

\begin{figure*}[t]
\centering
\includegraphics[width=\textwidth]{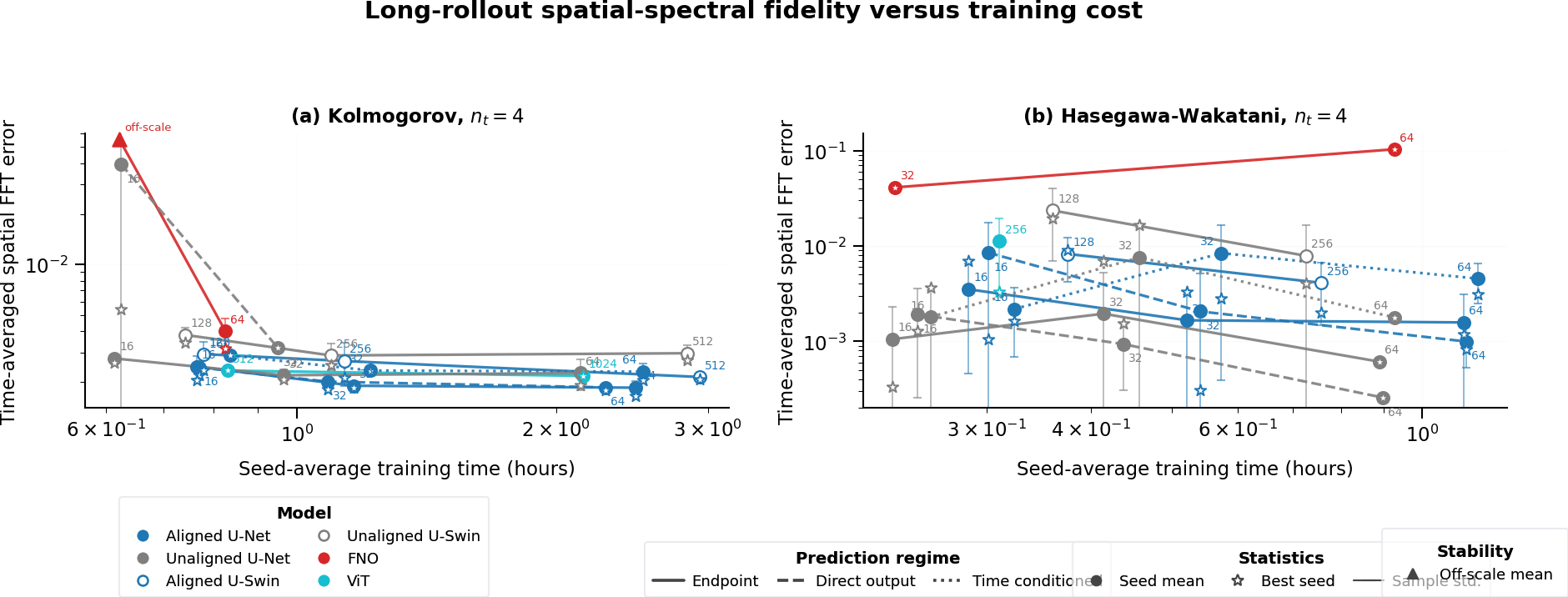}
\caption{\textbf{Long-rollout spatial-spectral fidelity versus measured training cost at $n_t=4$.} Time-averaged spatial FFT error for (a) Kolmogorov flow and (b) Hasegawa--Wakatani turbulence. Filled markers show seed means, open stars show best completed seeds, error bars show sample standard deviations, and numeric labels give hidden-channel counts. Upward triangles at the plot boundary denote off-scale seed means caused by unstable or extremely inaccurate long rollouts. Kolmogorov results show a clearer correspondence between alignment, finite-horizon accuracy, and spectral fidelity; HW exhibits greater model- and seed-dependent variation, motivating joint reporting of field and statistical metrics.}
\label{fig:app_supervised_fft_cost}
\end{figure*}

\paragraph{Long-rollout spatial-spectral fidelity.}
Figure~\ref{fig:app_supervised_fft_cost} compares the time-averaged spatial Fourier-spectrum error at $n_t=4$. The statistic is computed over the long autoregressive rollouts described in Appendix~\ref{app:systems}, separately for each held-out trajectory or segment before averaging. For Kolmogorov flow, the aligned convolutional models generally combine low finite-horizon error with favorable spectral fidelity. Several unaligned and FNO operating points have extremely large seed means because one or more runs become unstable; these values are marked as off-scale rather than compressing the stable region of the plot. Thus short-horizon accuracy alone can hide substantial differences in long-rollout behavior.

For Hasegawa--Wakatani turbulence, the relationship is less uniform. Several models with competitive step-16 error have broad seed variation in the spatial-Fourier metric, and the ordering can change across width and architecture. This behavior is expected to be more visible in statistical diagnostics because a long generated trajectory need not retain pointwise correspondence with a particular reference realization. The FFT comparison is therefore not used as a substitute for finite-horizon field error. Instead, the two metrics answer complementary questions: finite-horizon error evaluates pointwise trajectory prediction, while the Fourier statistic tests whether a long autonomous rollout retains the reference distribution of spatial scales.

\subsection{Multi-state prediction ablations}
\label{app:multistate_ablation_results}
The main text compares endpoint-only, direct multi-state, and queried-time prediction using the outer interval $n_t$. Here we expand the comparison across widths and report the interpretation of intermediate-state accuracy and cost.

\paragraph{Endpoint retention under direct multi-state output.}
Direct-output models emit all prescribed offsets through one final projection. At $n_t=4$, the 64-channel aligned Kolmogorov model obtains a best step-64 endpoint error of $0.077$, compared with $0.073$ for the matched endpoint-only model. The corresponding seed means remain close on the measured accuracy--training-cost plot, showing that the complete internal checkpoint sequence can be obtained without a large endpoint penalty. Because the projection width grows with the number of returned states while the encoder and decoder hierarchy are evaluated once, measured trajectory-generation time changes much less with $n_t$ than it would if the complete model were called independently at every checkpoint.

\paragraph{Interaction between alignment and block length.}
The strongest controlled evidence comes from the replicated 16-channel Kolmogorov comparison. The aligned and unaligned best step-64 errors are $0.103$ and $0.623$ at $n_t=2$, $0.140$ and $0.422$ at $n_t=4$, and $0.193$ and $0.354$ at $n_t=8$. Alignment therefore provides its largest relative benefit when the unaligned model must construct several future states from one input-time hierarchy. The advantage is also visible at step 16, but it grows after further autoregressive composition, supporting the interpretation that spatially aligned skips reduce error amplification as well as local block error.

Several 32-channel unaligned Kolmogorov direct-output configurations have only one completed run. They are included in the numerical release and the complete trade-off figures but are not used as the principal robustness comparison. By contrast, the aligned direct-output curves contain replicated runs and remain competitive with endpoint-only aligned models across widths.

\paragraph{Direct versus queried-time output.}
Direct and queried-time output solve related but distinct problems. Direct output assigns dedicated channels to a fixed discrete set of offsets and is computationally attractive when that grid is known in advance. Queried-time output shares a temporal representation and can accept a continuous-valued offset, but it reevaluates the conditioned finest branch for each requested time. For HW, the two parameterizations have similar finite-horizon accuracy through moderate $n_t$. For Kolmogorov flow, direct output becomes more accurate as the block length grows. These results establish system-dependent performance on training-represented offsets; they do not establish interpolation to offsets excluded from training.

\paragraph{Intermediate states and equation supervision.}
All intermediate states are retained for evaluation even though only the endpoint initializes the next autoregressive block. In the supervised experiments these states determine whether one hierarchy evaluation can reproduce the stored-data trajectory inside its outer interval. In the target-free experiments of Section~\ref{sec:temporal_refinement_results}, the same construction has an additional role: adjacent generated states define the shorter finite-difference intervals used by the governing-equation residual. Multi-state prediction therefore links the supervised architecture study to temporally refined equation supervision without requiring the outer autoregressive interval to be shortened.

\subsection{Temporal-refinement accuracy, spectral fidelity, and cost}
\label{app:physics_refinement_results}

The main text reports the principal finite-horizon temporal-refinement results. This appendix compares short and longer rollout horizons, reports long-rollout spectral statistics, and documents representative training and generation costs. All principal curves use 32-channel aligned convolutional models. Kolmogorov models use 96 epochs and learning rate $5\times10^{-4}$. The matched Hasegawa--Wakatani curves use 96 epochs and learning rate $10^{-4}$; the separately optimized direct-output curve uses 160 epochs and learning rate $10^{-4}$ and is visually distinguished throughout.

\subsubsection{Short- and longer-horizon field accuracy}\label{app:physics_refinement_horizons}
\begin{figure*}[t]
\centering
\includegraphics[width=\textwidth]{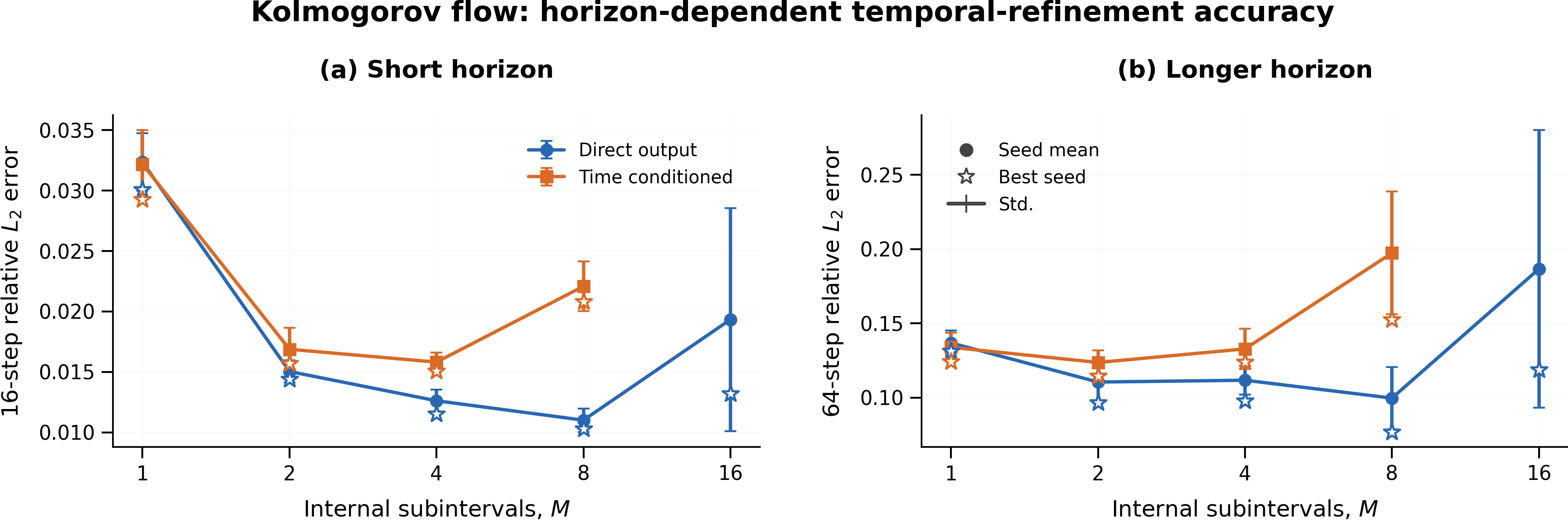}
\caption{\textbf{Kolmogorov horizon-dependent temporal-refinement accuracy.} Relative $L_2$ error after (a) 16 and (b) 64 stored-data forecast steps for 96-epoch direct-output and time-conditioned models. Filled markers show seed means, error bars show sample standard deviations, and open stars show best completed seeds.}
\label{fig:app_kolmogorov_horizon_refinement}
\end{figure*}

Figure~\ref{fig:app_kolmogorov_horizon_refinement} compares Kolmogorov errors at 16 and 64 rollout steps. Direct output improves through $M=8$ at both horizons: the seed-mean error decreases from $0.0324$ to $0.0110$ at step 16 and from $0.1368$ to $0.0996$ at step 64. At $M=16$, both errors and their seed dispersion increase. Time conditioning instead reaches its best region near $M=2$--$4$ and deteriorates at $M=8$. The short-horizon trend therefore largely persists through the longer rollout, while excessive refinement amplifies optimization sensitivity.

\begin{figure*}[t]
\centering
\includegraphics[width=\textwidth]{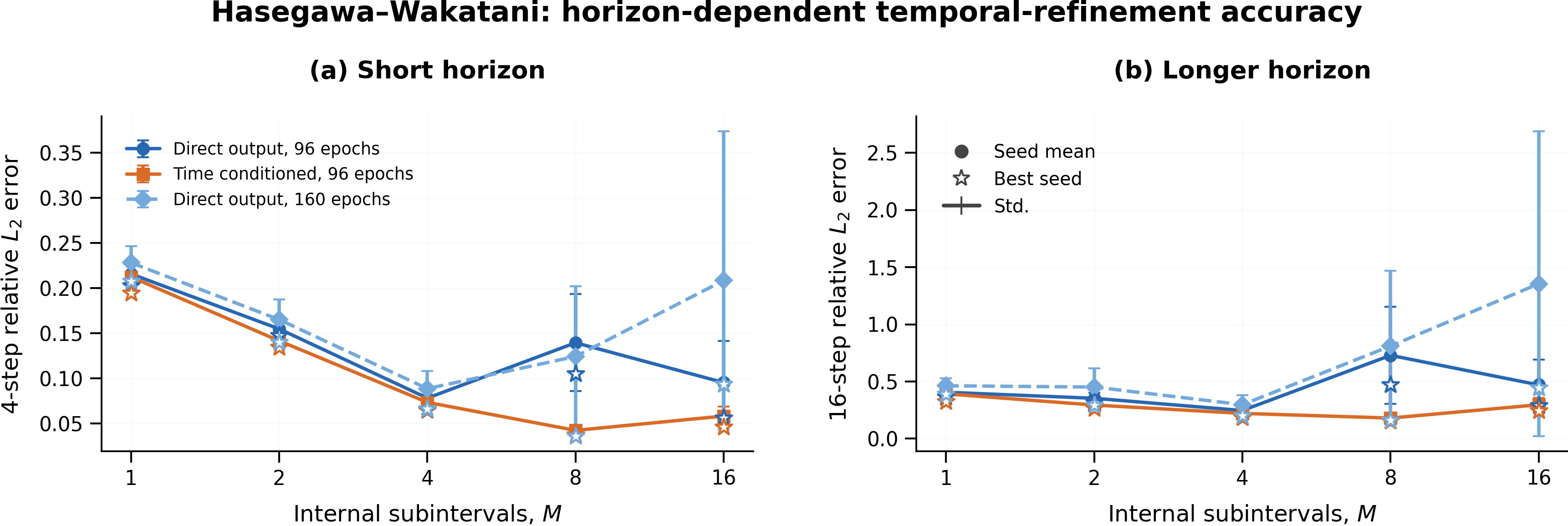}
\caption{\textbf{Hasegawa--Wakatani horizon-dependent temporal-refinement accuracy.} Relative $L_2$ error after (a) 4 and (b) 16 stored-data forecast steps. Solid curves show the matched 96-epoch results. The dashed light-blue curve shows separately optimized direct-output models trained for 160 epochs with learning rate $10^{-4}$. Filled markers show seed means, error bars show sample standard deviations, and open stars show best completed seeds.}
\label{fig:app_hw_horizon_refinement}
\end{figure*}

Figure~\ref{fig:app_hw_horizon_refinement} shows the corresponding Hasegawa--Wakatani comparison at 4 and 16 rollout steps. Under the matched 96-epoch budget, time conditioning improves through $M=8$ and remains tightly clustered across seeds. Direct output improves through $M=4$ but becomes strongly seed dependent at larger $M$. Longer direct-output training with a smaller learning rate recovers a competitive best run at $M=8$, but not a competitive seed mean. The distinction between best and average performance grows substantially from the 4-step to the 16-step horizon, showing that time conditioning primarily improves optimization reliability and suppresses autoregressive amplification of poorly optimized runs.

\subsubsection{Long-rollout spatial-spectral fidelity}\label{app:physics_refinement_spectral}
\begin{figure}[t]
\centering
\includegraphics[width=0.78\linewidth]{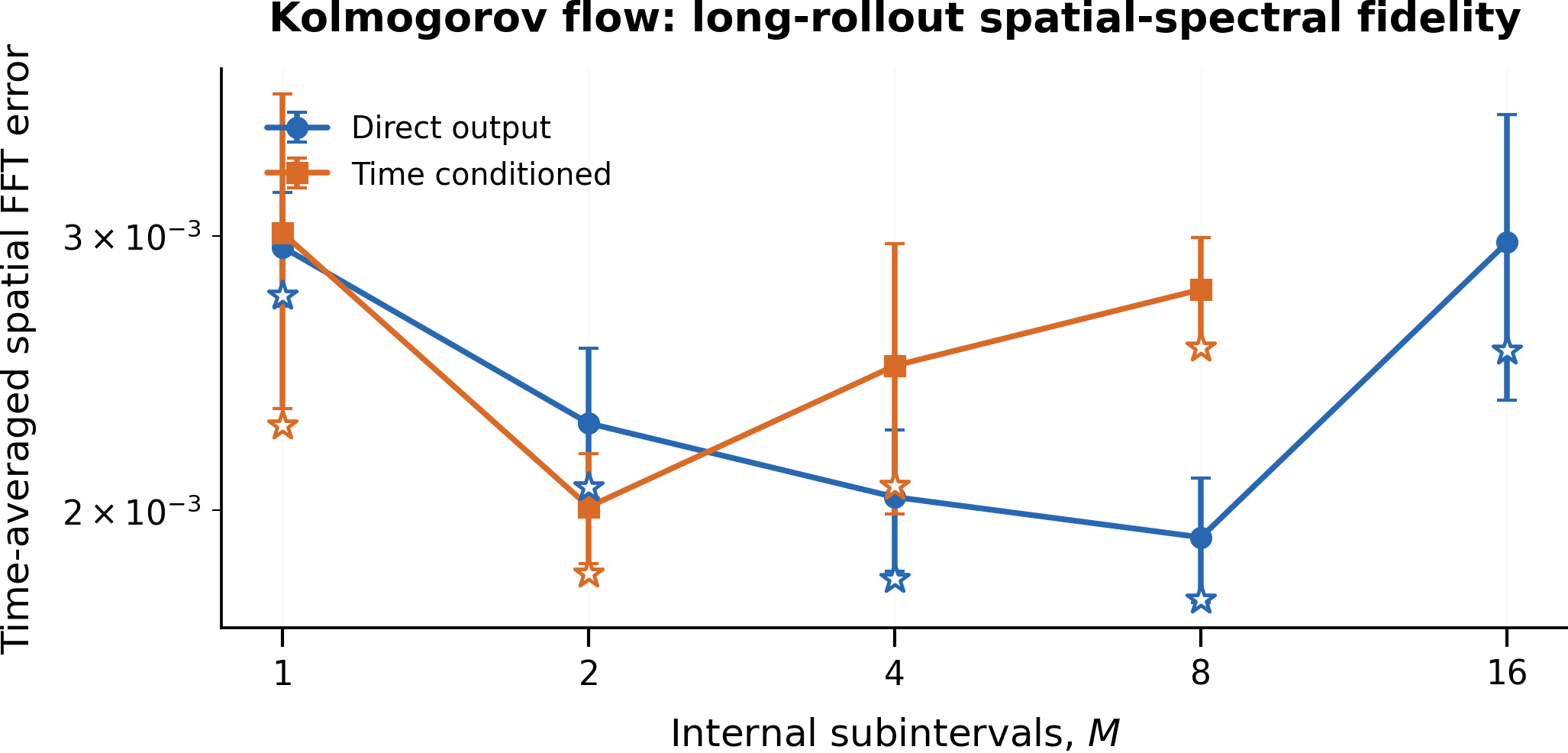}
\caption{\textbf{Kolmogorov long-rollout spatial-spectral fidelity.} Time-averaged spatial FFT error versus the number of internal subintervals for 96-epoch models. Filled markers show seed means, error bars show sample standard deviations, and open stars show best completed seeds.}
\label{fig:app_kolmogorov_fft_refinement}
\end{figure}

For Kolmogorov flow, improved finite-horizon accuracy is accompanied by improved long-rollout spatial statistics. For direct output, increasing refinement from $M=1$ to $M=8$ decreases the seed-average time-averaged spatial FFT error from $2.95\times10^{-3}$ to $1.92\times10^{-3}$ and the best-seed error from $2.75\times10^{-3}$ to $1.75\times10^{-3}$. Both statistics deteriorate at $M=16$, consistently with the intermediate optimum in field error. Figure~\ref{fig:app_kolmogorov_fft_refinement} reports the complete 96-epoch comparison.

\begin{figure*}[t]
\centering
\includegraphics[width=\textwidth]{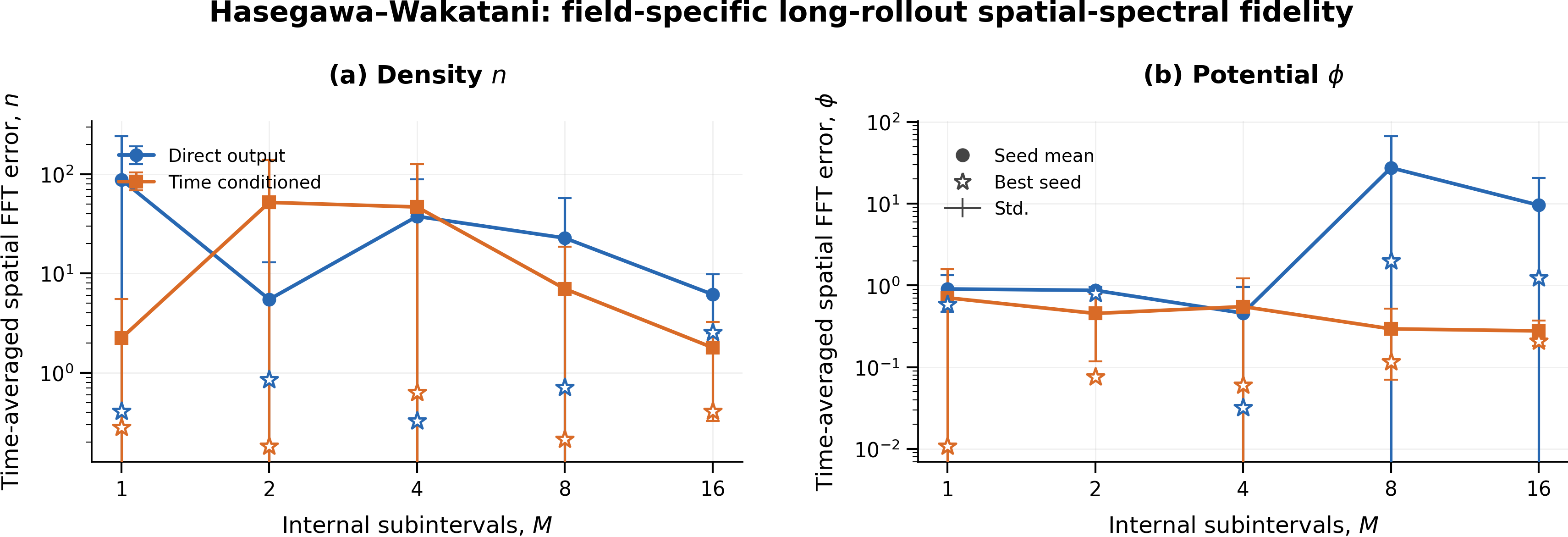}
\caption{\textbf{Hasegawa--Wakatani field-specific long-rollout spatial-spectral fidelity.} Time-averaged spatial FFT error for (a) density $n$ and (b) electrostatic potential $\phi$ using the matched 96-epoch protocol. Blue denotes direct output and orange denotes time conditioning. Filled markers show seed means, error bars show sample standard deviations, and open stars show best completed seeds. Logarithmic vertical axes accommodate the large seed variability of several configurations.}
\label{fig:app_hw_fft_refinement}
\end{figure*}

The Hasegawa--Wakatani state contains density $n$ and electrostatic potential $\phi$. Because averaging their FFT errors can conceal field-specific behavior, Figure~\ref{fig:app_hw_fft_refinement} reports them separately. For the potential, the time-conditioned seed-average FFT error decreases from $0.706$ at $M=1$ to $0.294$ at $M=8$ and $0.278$ at $M=16$. At the two largest refinement levels, time conditioning also lowers the seed-average density-spectrum error relative to direct output: $7.00$ versus $22.75$ at $M=8$ and $1.79$ versus $6.15$ at $M=16$. The intermediate density results remain strongly seed dependent, so temporal refinement does not yield a uniformly monotonic spectral improvement across both fields. Nevertheless, the finite-horizon benefit of time conditioning at large $M$ is accompanied by improved long-rollout spectral fidelity, particularly for the electrostatic potential.

\subsubsection{Computational cost}\label{app:physics_refinement_cost}
Table~\ref{tab:app_physics_accuracy_cost} reports representative operating points. Direct output emits all internal states jointly, so its measured trajectory-generation time is essentially independent of $M$. Time conditioning reevaluates the conditioned branch for each requested offset and therefore incurs query-dependent generation cost. At $M=8$, time-conditioned generation is approximately $3.4$ times slower than direct output for both systems in the present implementation. For Hasegawa--Wakatani, the additional 160-epoch direct-output optimization recovers a competitive best run but not a competitive seed mean.

\begin{table*}[t]
\centering
\small
\setlength{\tabcolsep}{4.0pt}
\caption{\textbf{Representative accuracy and cost for equation-supervised temporal refinement.} Kolmogorov reports 64-step relative $L_2$ error and 64-step trajectory-generation time; Hasegawa--Wakatani reports 16-step quantities. Times are seed averages. The 160-epoch Hasegawa--Wakatani row is a supplemental optimization setting rather than part of the matched 96-epoch comparison.}
\label{tab:app_physics_accuracy_cost}
\resizebox{\textwidth}{!}{%
\begin{tabular}{llrrrrrr}
\toprule
System & Output & $M$ & Epochs & Learning rate & Best & Mean $\pm$ std. & Train / generation time \\
\midrule
Kolmogorov & Direct & 1 & 96 & $5\times10^{-4}$ & 0.1311 & $0.1368\pm0.0085$ & 2.35 h / 2.58 s \\
Kolmogorov & Direct & 8 & 96 & $5\times10^{-4}$ & 0.0769 & $0.0996\pm0.0210$ & 2.32 h / 2.58 s \\
Kolmogorov & Time conditioned & 8 & 96 & $5\times10^{-4}$ & 0.1524 & $0.1973\pm0.0413$ & 3.07 h / 8.68 s \\
\midrule
Hasegawa--Wakatani & Direct & 1 & 96 & $10^{-4}$ & 0.3646 & $0.4062\pm0.0398$ & 1.81 h / 0.392 s \\
Hasegawa--Wakatani & Direct & 8 & 96 & $10^{-4}$ & 0.4709 & $0.7288\pm0.4253$ & 1.86 h / 0.391 s \\
Hasegawa--Wakatani & Time conditioned & 8 & 96 & $10^{-4}$ & 0.1517 & $0.1805\pm0.0309$ & 2.34 h / 1.075 s \\
Hasegawa--Wakatani & Direct & 8 & 160 & $10^{-4}$ & 0.1597 & $0.8102\pm0.6582$ & 3.08 h / 0.391 s \\
\bottomrule
\end{tabular}
}
\end{table*}

\subsection{Alignment under equation-supervised temporal refinement}
\label{app:physics_alignment_ablation_results}

The supervised experiments establish that spatial alignment improves
autoregressive forecasting, particularly when one hierarchical model
invocation returns several future states. We next test whether alignment
remains important when those internal states are trained without future-state
targets and are constrained only through the governing equations.

\paragraph{Experimental setting.}
We consider target-free equation-supervised training on Kolmogorov flow.
All models receive full-resolution current states, and no spatial reduction,
persistent unresolved-state augmentation, or super-resolution procedure is
used in this ablation. One complete model invocation advances the solution
over one stored-data interval, $\Delta t_{\mathrm{data}}$. The model produces
$M$ internal future states, which divide this outer interval into $M$
generated subintervals of duration
\begin{equation}
    \delta t = \frac{\Delta t_{\mathrm{data}}}{M}.
\end{equation}
The current state is prepended to the predicted sequence, and the
Kolmogorov-equation residual is evaluated between each pair of consecutive
generated states. Increasing $M$ therefore refines the temporal
discretization used for equation supervision without changing the outer
autoregressive interval or the number of complete hierarchy evaluations per
stored-data interval.

\begin{figure}[t]
    \centering
    \includegraphics[width=0.70\linewidth]{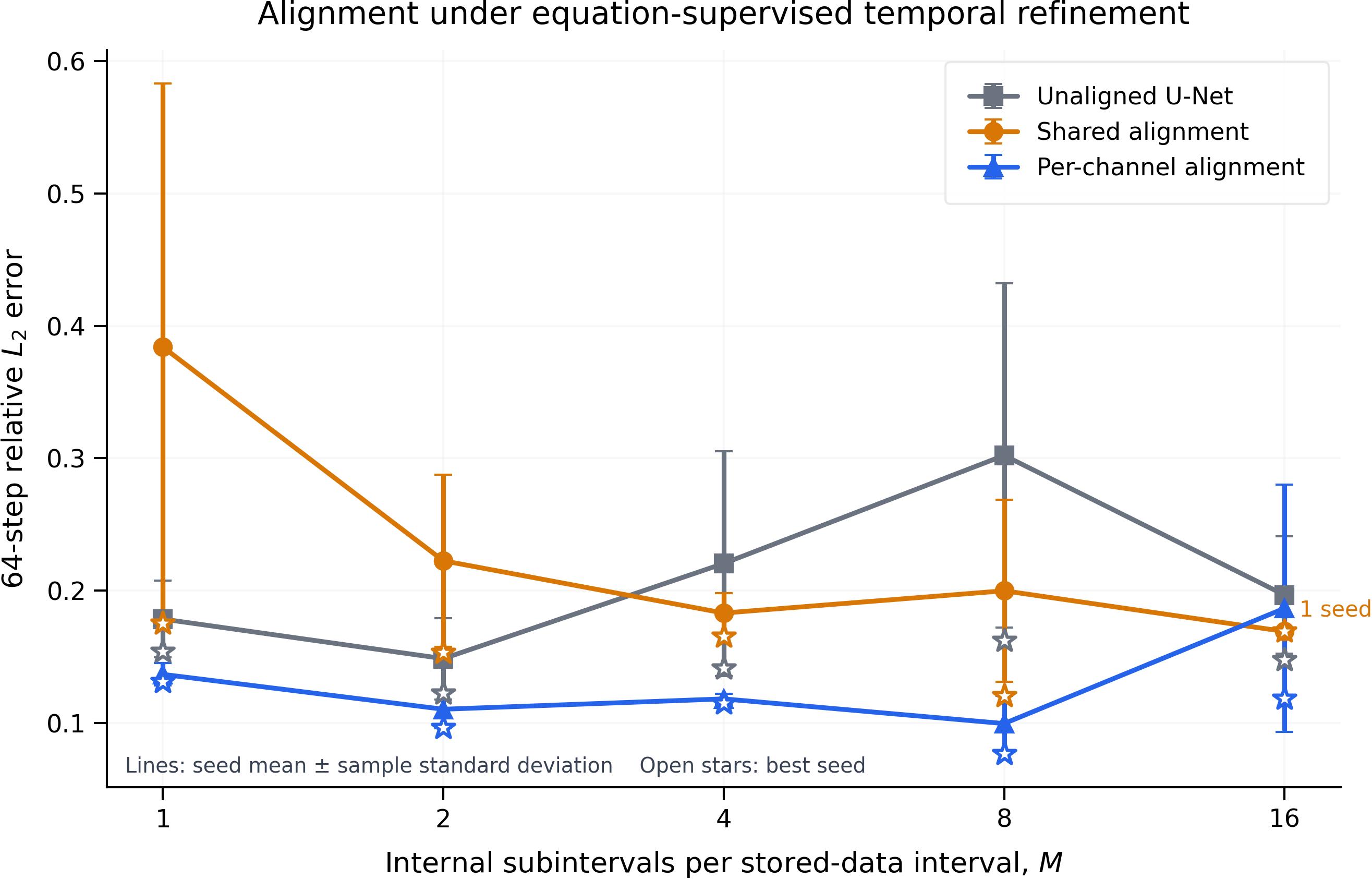}
    \caption{\textbf{Alignment under equation-supervised temporal refinement.}
    Kolmogorov-flow relative $L_2$ error after 64 stored-data forecast steps
    as a function of the number $M$ of internally generated subintervals in
    one stored-data interval. All models use full-resolution current states
    and are trained without future-state targets. Lines and filled markers
    show seed means, error bars show sample standard deviations, and open
    stars show the best completed seed. Per-channel alignment provides the
    lowest seed-mean error for $M\leq8$ and allows the model to benefit from
    temporal refinement through $M=8$. Shared alignment is less consistent,
    while the unaligned U-Net deteriorates when the internal output block is
    extended beyond $M=2$. The shared-alignment result at $M=16$ contains one
    completed seed and therefore has no error bar.}
    \label{fig:physics_alignment_ablation}
\end{figure}

We evaluate $M\in\{1,2,4,8,16\}$. All models use 32 hidden channels and a
learning rate of $5\times10^{-4}$. Performance is measured by relative $L_2$
error after 64 stored-data rollout steps. Except for the shared-alignment
configuration at $M=16$, which currently has one completed run, each point
contains three completed seeds. Figure~\ref{fig:physics_alignment_ablation}
shows seed means, sample standard deviations, and best completed seeds;
Table~\ref{tab:physics_alignment_ablation} reports the corresponding numerical
values.

\paragraph{Alignment variants.}
We compare three convolutional encoder--decoder models with otherwise matched
training settings:
\begin{itemize}
    \item \emph{Unaligned U-Net}: equal-resolution encoder and decoder
    representations are fused at matching grid indices without spatial
    warping.
    \item \emph{Shared alignment}: at each aligned skip, one decoder-predicted
    displacement field is applied to all latent encoder channels.
    \item \emph{Per-channel alignment}: each latent encoder channel receives
    an independently predicted displacement field before fusion with the
    decoder representation.
\end{itemize}
The aligned models use decoder-predicted correspondence at all skip
resolutions. Thus, displacement is inferred from the future-oriented decoder
path rather than from the input-time encoder feature. The comparison isolates
the absence or presence of skip alignment and, within the aligned
architecture, whether spatial correspondence is shared across latent channels
or resolved independently by channel.

\begin{table}[t]
    \centering
    \small
    \setlength{\tabcolsep}{4.2pt}
    \caption{\textbf{Numerical results for the equation-supervised alignment
    ablation in Figure~\ref{fig:physics_alignment_ablation}.}
    Best is the lowest 64-step relative $L_2$ error among completed seeds.
    Mean and sample standard deviation are calculated across the reported
    unique seeds. A standard deviation is not reported for shared alignment
    at $M=16$ because only one seed is available.}
    \label{tab:physics_alignment_ablation}
    \begin{tabular}{lrrrr}
        \toprule
        Model variant & $M$ & Best & Mean $\pm$ std. & Seeds \\
        \midrule
        Unaligned U-Net & 1  & 0.1538 & $0.1785 \pm 0.0290$ & 3 \\
        Unaligned U-Net & 2  & 0.1227 & $0.1487 \pm 0.0307$ & 3 \\
        Unaligned U-Net & 4  & 0.1413 & $0.2205 \pm 0.0849$ & 3 \\
        Unaligned U-Net & 8  & 0.1625 & $0.3022 \pm 0.1301$ & 3 \\
        Unaligned U-Net & 16 & 0.1477 & $0.1967 \pm 0.0444$ & 3 \\
        \midrule
        Shared alignment & 1  & 0.1754 & $0.3840 \pm 0.1990$ & 3 \\
        Shared alignment & 2  & 0.1531 & $0.2226 \pm 0.0650$ & 3 \\
        Shared alignment & 4  & 0.1656 & $0.1831 \pm 0.0152$ & 3 \\
        Shared alignment & 8  & 0.1206 & $0.1999 \pm 0.0688$ & 3 \\
        Shared alignment & 16 & 0.1692 & 0.1692 & 1 \\
        \midrule
        Per-channel alignment & 1  & 0.1311 & $0.1368 \pm 0.0085$ & 3 \\
        Per-channel alignment & 2  & 0.0964 & $0.1104 \pm 0.0143$ & 3 \\
        Per-channel alignment & 4  & 0.1150 & $0.1183 \pm 0.0039$ & 3 \\
        Per-channel alignment & 8  & 0.0769 & $0.0996 \pm 0.0210$ & 3 \\
        Per-channel alignment & 16 & 0.1186 & $0.1867 \pm 0.0934$ & 3 \\
        \bottomrule
    \end{tabular}
\end{table}

\paragraph{Per-channel alignment enables effective temporal refinement.}
Per-channel alignment produces the lowest seed-mean error at every refinement
level through $M=8$. Relative to the unaligned U-Net, it reduces the
seed-mean 64-step error by 23.4\%, 25.7\%, 46.4\%, and 67.0\% for
$M=1,2,4,$ and $8$, respectively. The growing separation through $M=8$
shows that alignment becomes particularly important when one model invocation
must construct a longer sequence of physically constrained internal states.

The strongest result occurs at $M=8$, the best tested refinement level for
the per-channel aligned model. Its seed-mean error is
$0.0996\pm0.0210$, compared with $0.1999\pm0.0688$ for shared alignment
and $0.3022\pm0.1301$ for the unaligned U-Net. Per-channel alignment
therefore reduces the mean error by 50.2\% relative to shared alignment and
67.0\% relative to the unaligned model. The corresponding best-seed errors
are $0.0769$, $0.1206$, and $0.1625$, respectively. The per-channel model
also has substantially lower seed dispersion than the unaligned model at this
refinement level.

\paragraph{Shared alignment is insufficient for consistent improvement.}
Using one displacement field for every latent channel provides a weaker and
more refinement-dependent benefit. Shared alignment is less accurate than
the unaligned U-Net at $M=1$ and $M=2$, but becomes more accurate at $M=4$
and $M=8$. This behavior indicates that the presence of a spatial warp is
not by itself sufficient. Latent channels generally encode different
features, and constraining all channels to retrieve information from the same
source locations can limit the usefulness of alignment. Allowing
channel-specific correspondence produces a consistent improvement over both
shared alignment and no alignment for $M\leq8$.

The shared-alignment point at $M=16$ has only one completed seed and should
not be used to rank the variants at that refinement level. The absence of
seed replication is indicated explicitly in
Figure~\ref{fig:physics_alignment_ablation} and
Table~\ref{tab:physics_alignment_ablation}.

\paragraph{Temporal refinement and spatial alignment interact.}
The three architectures respond differently as the residual interval is
refined. The unaligned U-Net improves from $M=1$ to $M=2$, but its mean error
then rises from $0.1487$ at $M=2$ to $0.2205$ at $M=4$ and $0.3022$ at
$M=8$. Temporal refinement alone is therefore insufficient to improve
forecasting. Although shorter residual intervals provide a more accurate
temporal discretization, the model must jointly construct a longer sequence
of internal states. Conventional equal-index skip fusion becomes increasingly
restrictive as those states depart from the input configuration.

In contrast, the per-channel aligned model retains low error throughout
$M=2,4,$ and $8$ and obtains its best performance at $M=8$. The result
supports an interaction between the two components of the method: temporally
resolved equation supervision is most effective when the hierarchical
representation also preserves spatial correspondence. Alignment is therefore
not only a supervised-forecasting modification. It contributes directly to
the model's ability to construct the internally resolved trajectory used by
the physics objective.

\paragraph{Excessive refinement remains difficult.}
Increasing the refinement from $M=8$ to $M=16$ does not produce an additional
improvement for the per-channel aligned model. Its seed mean rises from
$0.0996$ to $0.1867$, and its sample standard deviation increases from
$0.0210$ to $0.0934$. The large difference between its best-seed error,
$0.1186$, and seed mean indicates increased optimization sensitivity.
Consequently, alignment does not remove the intermediate optimum in temporal
refinement. Rather, it enables the model to benefit from refinement over a
substantially wider and more useful range. At still larger $M$, the increased
output dimension, number of jointly constrained internal states, and
optimization burden can outweigh the benefit of shorter residual intervals.

\paragraph{Conclusion.}
This ablation confirms that spatial alignment remains important when future
states are excluded from the training objective. Per-channel,
decoder-predicted alignment consistently provides the strongest results and
is particularly important at the temporal refinement level that gives the
best equation-supervised accuracy. The experiment therefore links the
paper's spatial and temporal contributions: accurate equation supervision
over short internal intervals depends on an architecture that can construct
those internal states without repeatedly fusing future-oriented decoder
representations with spatially stale, conventionally indexed encoder
features.

\subsection{Reduced-observation results and controls}
\label{app:reduced_observation_results_appendix}
\subsubsection{Dependence on observed spatial resolution}
\label{app:reduced_observation_resolution_results}
All reduced-observation experiments use target-free equation supervision, direct output, an outer prediction interval of one stored-data interval, eight internal temporal intervals, 32 hidden channels, learning rate $5\times10^{-4}$, and 144 training epochs. Each training input is block averaged in both spatial directions and restored to the $256\times256$ model grid by bilinear interpolation with periodic boundary handling. The persistent prediction-derived unresolved state is retained separately for each training example. Final rollouts begin from full-resolution held-out states and use the standard physical-time convention. A representative $1\times1$ rollout and corresponding spatial spectra are shown in Appendix~\ref{app:reduced_observation_trajectory_examples}.

Table~\ref{tab:reduced_observation_resolution_results} reports the accuracy and reduction-adapted training settings. Reducing the effective observed grid from $64\times64$ to $8\times8$ changes the best 64-step error from $0.0935$ to $0.0972$, despite a 64-fold decrease in observed spatial values. The error rises gradually to $0.1097$ for $2\times2$ observations and $0.1517$ for a spatially uniform $1\times1$ observation.

\begin{table*}[t]
\centering
\scriptsize
\setlength{\tabcolsep}{3.3pt}
\caption{\textbf{Kolmogorov training from spatially reduced current-state inputs.} All models use target-free equation supervision, direct output, $M=8$, 32 hidden channels, learning rate $5\times10^{-4}$, and 144 epochs. ``First'' and ``final'' refer to the first and eighth internally predicted states used to update the persistent prediction-derived unresolved state. The physics-time multiplier is applied only during training and is reset to one for evaluation. Noise levels are relative to the population standard deviation of the clean training field.}
\label{tab:reduced_observation_resolution_results}
\begin{tabular}{rrrrrllll}
\toprule
$r$ & Grid & Seeds & Best & Mean $\pm$ std. & State update & Time multiplier & Curriculum & Fresh noise \\
\midrule
4 & $64\times64$ & 3 & 0.0935 & $0.1021\pm0.0123$ & First & $1$ & None & None \\
32 & $8\times8$ & 3 & 0.0972 & $0.1148\pm0.0299$ & Final & $1$ & None & None \\
128 & $2\times2$ & 3 & 0.1097 & $0.1345\pm0.0388$ & Final & $10\rightarrow1$ & 20 epochs & None \\
256 & $1\times1$ & 3 & 0.1517 & $0.1947\pm0.0383$ & Final & $10\rightarrow1$ & 30 epochs & $0.1$, half-life 5 \\
\bottomrule
\end{tabular}
\end{table*}

\paragraph{Persistent-state update time.}
For $r=4$, the persistent state is updated from the first of eight internal predictions. The reduced input retains substantial spatial organization, and the early update limits displacement between that resolved structure and the prediction-derived unresolved state. For $r\in\{32,128,256\}$, the state is updated from the eighth and final internal prediction. At these stronger reductions, the observation contains less spatial organization, and the longer evolution interval allows initially missing structure to develop before it is retained.

\paragraph{Physics-time curriculum.}
For $r=128$ and $r=256$, the temporal interval used in the equation residual is enlarged early in training through a multiplicative curriculum. The multiplier decreases linearly from $10$ to $1$ over the first 20 epochs for $r=128$ and over the first 30 epochs for $r=256$. It remains equal to one for $r=4$ and $r=32$. Validation and final autoregressive evaluation always use the standard multiplier of one.

\paragraph{Symmetry breaking at $1\times1$.}
For $r=256$, the reduced and restored observation is spatially uniform. Independent zero-mean Gaussian white noise is added during training to break spatial symmetry. At epoch $e$, its standard deviation relative to the population standard deviation of the clean training field is
\begin{equation}
\sigma_{\mathrm{noise}}^{(e)}=0.1\,2^{-(e-1)/5}.
\end{equation}
The noise is sampled freshly and is not retained for a particular example. Persistent spatial structure is instead supplied by the prediction-derived unresolved state as it develops during optimization.

The gradual deterioration through the $2\times2$ observation shows that the governing equations and evolving prediction-derived state supply much of the information required to learn the transition. The larger error at $1\times1$ indicates that retaining coarse spatial organization remains beneficial, while the useful forecast accuracy obtained from a spatially uniform observation demonstrates the potential of the reduction-adapted procedure.

\subsubsection{Qualitative trajectory and spatial spectra from spatially uniform observations}
\label{app:reduced_observation_trajectory_examples}

\begin{figure*}[t]
\centering
\includegraphics[width=\textwidth]{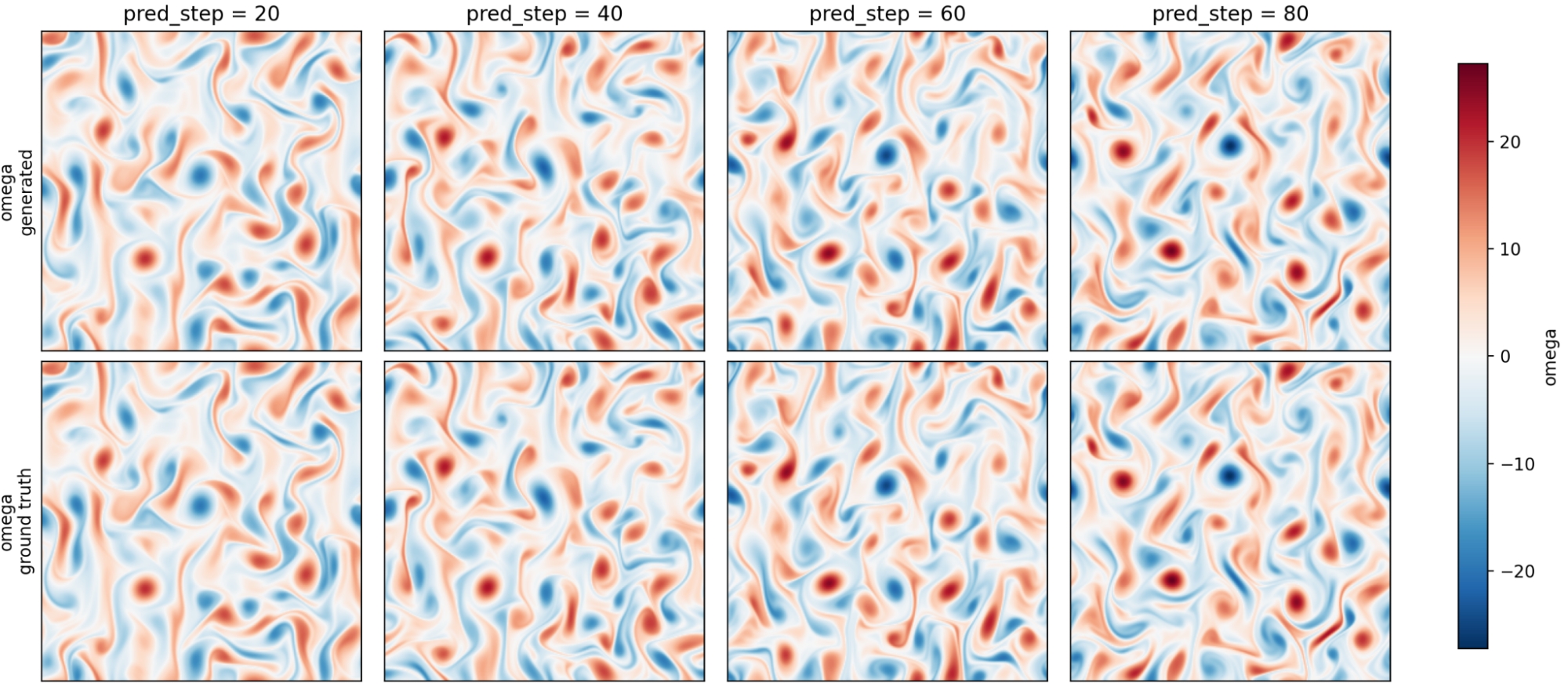}
\caption{\textbf{Kolmogorov trajectory generated after training from
spatially uniform current-state observations.} Top: autoregressively generated
vorticity fields from the best completed $1\times1$ reduced-observation run.
Bottom: corresponding reference fields from one held-out trajectory. Columns
show forecast steps 20, 40, 60, and 80, and all panels use the same vorticity
color scale. During training, each supplied current-state observation retains
only its spatial mean; decaying Gaussian white noise initially breaks spatial
symmetry, and equation supervision together with the persistent
prediction-derived unresolved state develops and retains spatial structure.
No future-state targets or spatially resolved current-state inputs are used
for training. Evaluation is initialized from a full-resolution held-out state
and is thereafter fully autoregressive. The displayed example is qualitative;
aggregate results over three seeds are reported in
Table~\ref{tab:reduced_observation_resolution_results}.}
\label{fig:app_kolmogorov_uniform_observation_trajectory}
\end{figure*}

Figure~\ref{fig:app_kolmogorov_uniform_observation_trajectory} shows an
autoregressive rollout from the best completed $1\times1$ reduced-observation
run. During training, each supplied current-state observation contains only
its spatial mean and therefore no spatially varying information from the
corresponding full-resolution field. Decaying Gaussian white noise breaks
spatial symmetry early in training, while equation supervision and the
persistent prediction-derived unresolved state allow spatial structure to
develop and be retained across optimization. No future-state targets or
spatially resolved current-state inputs are supplied during training. As in
all reduced-observation experiments, evaluation begins from a full-resolution
held-out state and then proceeds autoregressively without later reference
fields.

At the plotted scale, the generated vorticity fields are visually almost
indistinguishable from the corresponding reference fields through step 80,
the final displayed checkpoint. The rollout preserves the locations, signs,
amplitudes, and shapes of the dominant vortical structures, together with much
of the surrounding filamentary organization. Small differences can be found
upon close inspection of individual fine-scale filaments, particularly at the
later checkpoints, but no clear loss of spatial organization is apparent in
the displayed rollout.

\begin{figure}[t]
\centering
\includegraphics[width=0.50\textwidth]{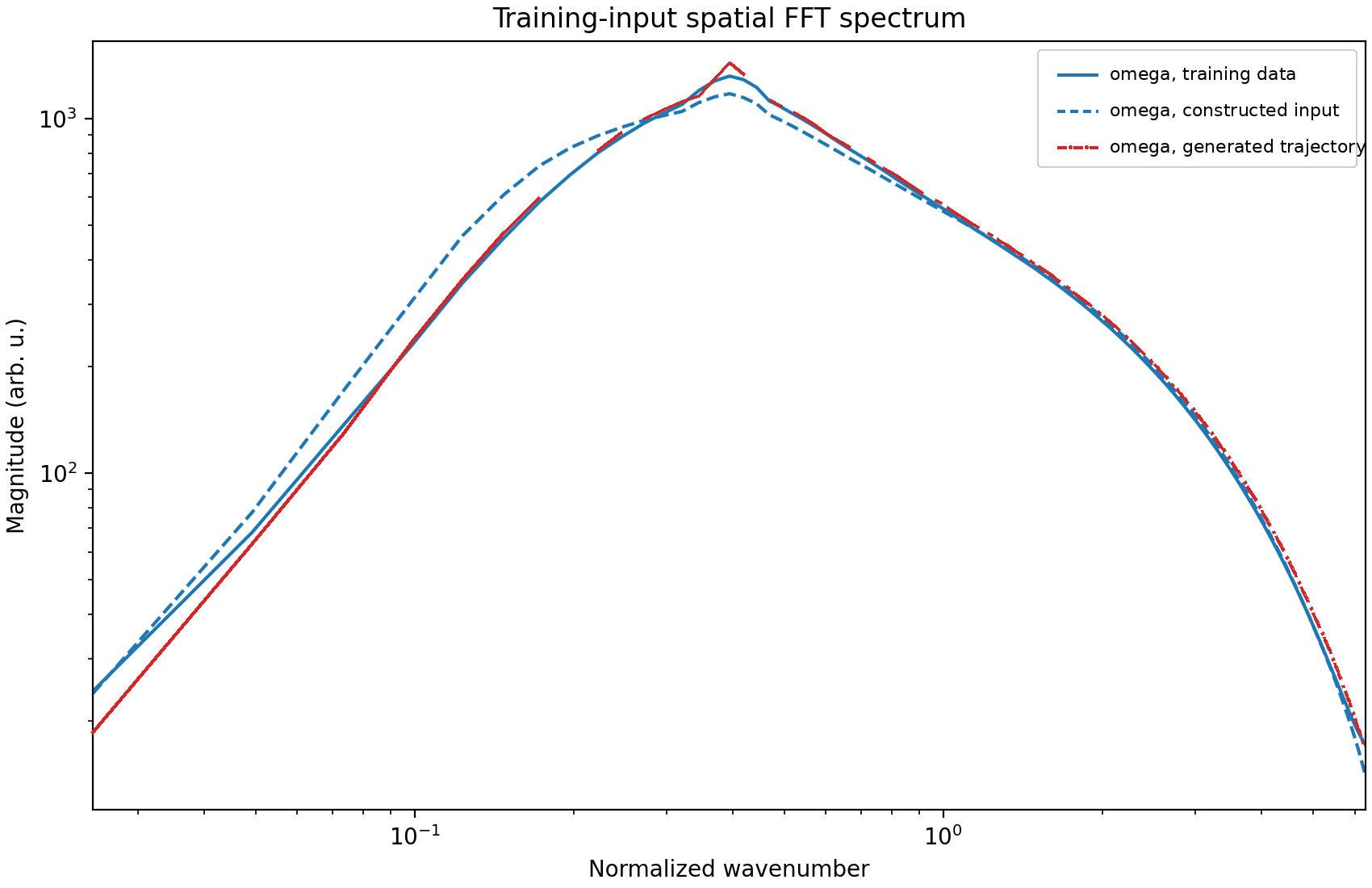}
\caption{\textbf{Spatial spectra of constructed training inputs and generated
trajectories in the spatially uniform observation regime.} The solid blue
curve shows the ground-truth training-state spectrum, the dashed blue curve
shows the spectrum of the effective model inputs at the end of training, and
the red dash-dotted curve shows the time-averaged spectrum of the generated
304-step autoregressive rollouts. For the $1\times1$ observation, the supplied
current state retains only its spatial mean, so the spatially varying part of
the effective training input is the persistent prediction-derived unresolved
state. The generated-rollout spectrum is computed separately for each of the
ten held-out trajectories and then averaged.}
\label{fig:app_kolmogorov_uniform_observation_spectrum}
\end{figure}

Figure~\ref{fig:app_kolmogorov_uniform_observation_spectrum} provides a
complementary view of the learned spatial structure. By the end of training,
the constructed inputs reproduce the principal distribution of vorticity
magnitude across spatial scales, despite beginning from observations with no
spatial variation. The generated autoregressive trajectories match the
reference spectrum even more closely across most represented wavenumbers.
Thus, the persistent prediction-derived state supplies training inputs with a
realistic multiscale distribution, while the learned transition maintains
that distribution during autonomous rollout.

These visualizations are illustrative rather than additional aggregate
comparisons: they use the best completed $1\times1$ model realization, and the
field panels show one held-out trajectory. The three-seed finite-horizon
errors in Table~\ref{tab:reduced_observation_resolution_results} remain the
primary quantitative comparison, while the generated-trajectory spectrum is
averaged over all ten held-out rollouts.

\subsubsection{Controls without persistent prediction-derived state}
\label{app:reduced_observation_controls}
\label{app:no_persistent_state_ablation}

We disable the persistent prediction-derived unresolved state and test whether
fresh Gaussian perturbations can instead supply useful unresolved variation.
The controls use spatial-reduction factors $r=4$ and $r=32$, corresponding to
effective observed grids of $64\times64$ and $8\times8$. All configurations
use direct output, eight internal residual intervals, 32 hidden channels,
learning rate $5\times10^{-4}$, batch size two, and 144 epochs. The reduced
fields are restored by bilinear interpolation with periodic boundary handling; evaluation begins from
full-resolution held-out states and uses neither reduction nor noise.

For noise level $\lambda$, independent zero-mean Gaussian noise with standard
deviation
\begin{equation}
    \sigma_{\mathrm{noise}}=\lambda\,\sigma_{\mathrm{clean,train}}
\end{equation}
is added to the reduced and restored input, where
$\sigma_{\mathrm{clean,train}}$ is the population standard deviation of the
clean training field. The perturbation is freshly sampled and has constant
amplitude throughout training. We test
$\lambda\in\{0,0.0125,0.025,0.05,0.1,0.2\}$ for both reductions and
additionally $\lambda=1.0$ for $r=4$. Each configuration uses three seeds.

\begin{table}[t]
    \centering
    \small
    \setlength{\tabcolsep}{3.5pt}
    \caption{\textbf{Fresh-noise controls without persistent prediction-derived
    state.} Noise level is relative to the clean training-field standard
    deviation. Best is the lowest 64-step relative $L_2$ error among three
    seeds; mean and sample standard deviation are across seeds.}
    \label{tab:no_persistent_state_noise_ablation}
    \begin{tabular}{rrrr}
        \toprule
        Reduction $r$ & Noise level & Best & Mean $\pm$ std. \\
        \midrule
        4  & 0      & 1.0644 & $1.1140 \pm 0.0645$ \\
        4  & 0.0125 & 0.2721 & $0.3461 \pm 0.0900$ \\
        4  & 0.025  & \textbf{0.2271} & $\mathbf{0.2443 \pm 0.0262}$ \\
        4  & 0.05   & 0.2821 & $0.3029 \pm 0.0235$ \\
        4  & 0.1    & 0.5460 & $0.5622 \pm 0.0153$ \\
        4  & 0.2    & 0.8598 & $1.0153 \pm 0.2217$ \\
        4  & 1.0    & 1.1546 & $1.3619 \pm 0.3069$ \\
        \midrule
        32 & 0      & 82.0755 & $(1.02 \pm 1.76)\times10^{14}$ \\
        32 & 0.0125 & 12.6456 & $(2.13 \pm 2.23)\times10^{4}$ \\
        32 & 0.025  & 2.3955 & $13.3879 \pm 15.8807$ \\
        32 & 0.05   & 1.1657 & $(3.92 \pm 6.78)\times10^{3}$ \\
        32 & 0.1    & 1.1073 & $58.6468 \pm 99.6438$ \\
        32 & 0.2    & \textbf{1.0450} & $538.7817 \pm 931.2583$ \\
        \bottomrule
    \end{tabular}
\end{table}

At $r=4$, performance varies nonmonotonically with noise amplitude. The
seed-mean error decreases from $1.1140$ without noise to
$0.2443\pm0.0262$ at $\lambda=0.025$, a $78.1\%$ reduction, then increases
for larger amplitudes. Moderate fresh variation therefore facilitates
equation-supervised learning, but only over a finite amplitude range. The best
fresh-noise control remains substantially worse than the matched persistent-state
result, $0.1021\pm0.0123$.

At $r=32$, increasing noise improves the best individual runs, but at least one
seed fails severely at every tested amplitude. The best-seed error reaches
$1.0450$ at $\lambda=0.2$, while the corresponding mean is
$538.8\pm931.3$; at $\lambda=0.025$, the best seed is $2.3955$ and the mean
is $13.39\pm15.88$. Thus, fresh perturbations can occasionally yield a finite
rollout from $8\times8$ observations but do not provide robust learning. The
matched persistent-state model instead obtains $0.1148\pm0.0299$.

Fresh noise supplies spatial variation but is resampled independently, is not
specific to a training example, and does not adapt to the model's generated
dynamics. The comparison therefore supports persistence and prediction-derived
adaptation as important under substantial spatial information loss, rather
than attributing the principal result merely to high-frequency input variation.

\section{Comparison with Transport-Aware Surrogate Architectures}
\label{app:sinenet_flowers_comparison}

\subsection{Architectural comparison}
We extend the comparison to \textbf{SineNet, FLOWERS}, and \textbf{ADRNet}, three recent surrogate architectures that are conceptually related to our model in that they address the difficulty of representing convective transport when spatial features become misaligned within a deep neural architecture.

The SineNet study identifies spatial misalignment in U-Net skip connections as an important source of prediction error and mitigates it by distributing each forecast transition across a sequence of U-shaped waves~\citep{zhang2024sinenet}. Each wave therefore represents a smaller effective temporal increment, reducing the spatial displacement that must be accommodated within a single encoder--decoder hierarchy. This approach improves correspondence indirectly, at the cost of additional sequential computation through multiple stacked U-Nets. In contrast, our model addresses the mismatch directly by applying learned warps to the skip connections.

FLOWERS uses learned multihead warping as its principal spatial-mixing operation~\citep{muser2026flowers}. Within each block, the model predicts several displacement fields, samples projected feature channels at the corresponding displaced coordinates, and combines the transported feature groups before passing them to the next operation. This adaptive sampling provides a flexible mechanism for representing transport throughout the network. However, it also replaces conventional local spatial mixing with a more elaborate displaced-sampling operation, including for processes such as diffusion and reaction that may already be represented efficiently by convolutional filters. Our aligned U-Net instead retains conventional convolutional processing within each encoder and decoder level and reserves learned warping for the temporally mismatched skip connections, where correspondence must be restored between input-time encoder features and future-oriented decoder features.

ADRNet also uses learned feature warping, but it does not employ a multiresolution encoder--decoder hierarchy~\citep{zakariaei2024advection}. Its organization is therefore closer to a full-resolution residual network (ResNet) than to a U-Net. Each ADRNet block updates the hidden state through a reaction--advection--diffusion decomposition inspired by numerical solvers such as $\Phi$Flow~\citep{holl2020phiflow}. The advection component uses essentially the same type of learned feature warp that we adopt for skip alignment, but ADRNet applies this operation within every full-resolution block as part of the state-transition operator. The transported state is then processed by learned convolutional updates representing diffusion and reaction.

Thus, the four approaches assign learned transport different architectural roles. ADRNet applies warping repeatedly within a full-resolution state-transition operator; FLOWERS uses displaced sampling as a general within-level spatial mixer; SineNet reduces the effective temporal evolution assigned to each U-shaped hierarchy; and our model applies warping selectively to restore correspondence at skip fusion. Further context and distinctions from learned transport and feature-alignment methods are provided in Appendix~\ref{app:related_alignment}, while implementation details of our alignment mechanism are given in Appendix~\ref{app:alignment_implementation}.

\subsection{Experimental protocol}
We adapted the official implementations of SineNet, FLOWERS, and ADRNet. SineNet and FLOWERS use the same number of represented resolution levels as the convolutional U-Nets: six resolutions connected by five factor-two transitions for Kolmogorov flow, and five resolutions connected by four transitions for Hasegawa--Wakatani turbulence. Hidden width doubles between adjacent levels. The SineNet implementation was modified only to make the number of resolution levels configurable, allowing its hierarchy to match the system-specific U-Net hierarchy. We evaluate SineNet with two and four waves, both using 16 channels at the finest resolution. Models with more than four waves were omitted because their measured training and inference times extended substantially beyond the cost range of the other displayed models.

FLOWERS uses finest-resolution widths of 64, 128, and 256 channels. Following the proportions of the original architecture, the numbers of displacement heads and feature groups are each set to one quarter of the hidden width. The tested ADRNet models contain four full-resolution blocks, with model capacity varied through the hidden width: 16, 32, and 64 channels for Kolmogorov flow, and 16 and 32 channels for Hasegawa--Wakatani turbulence.

All models use endpoint prediction and the common 48-epoch supervised protocol. They share the system-specific data partitions, optimizer family, epoch-wise learning-rate schedule, and evaluation procedure used for the other architecture comparisons. Learning rates were selected separately for each model family using the validation procedure in Appendix~\ref{app:experimental_protocol}, without reference to the final test results. For Kolmogorov flow, the selected base learning rates are $10^{-4}$ for SineNet and for the 64- and 128-channel FLOWERS models, $3\times10^{-5}$ for the 256-channel FLOWERS model, and $10^{-3}$ for ADRNet. For Hasegawa--Wakatani turbulence, the selected rates are $3\times10^{-4}$ for SineNet, $3\times10^{-5}$ for FLOWERS, and $10^{-3}$ for ADRNet.

Final statistics use seeds 2, 12, and 22. Errors are the relative $L_2$ errors defined in Eq.~\eqref{eq:relative_error}. Filled circles show seed means, open stars show the best seed, and error bars show sample standard deviations. Training time is the seed-averaged wall-clock time on the hardware specified in the reproducibility statement. Labels $w=x$ denote the number of SineNet waves, whereas $\mathrm{ch}=x$ denotes hidden width for the U-Net, FLOWERS, and ADRNet families.

\subsection{Comparative Results}
\label{app:sinenet_flowers_results}

\begin{figure*}[t]
\centering
\includegraphics[width=\textwidth]{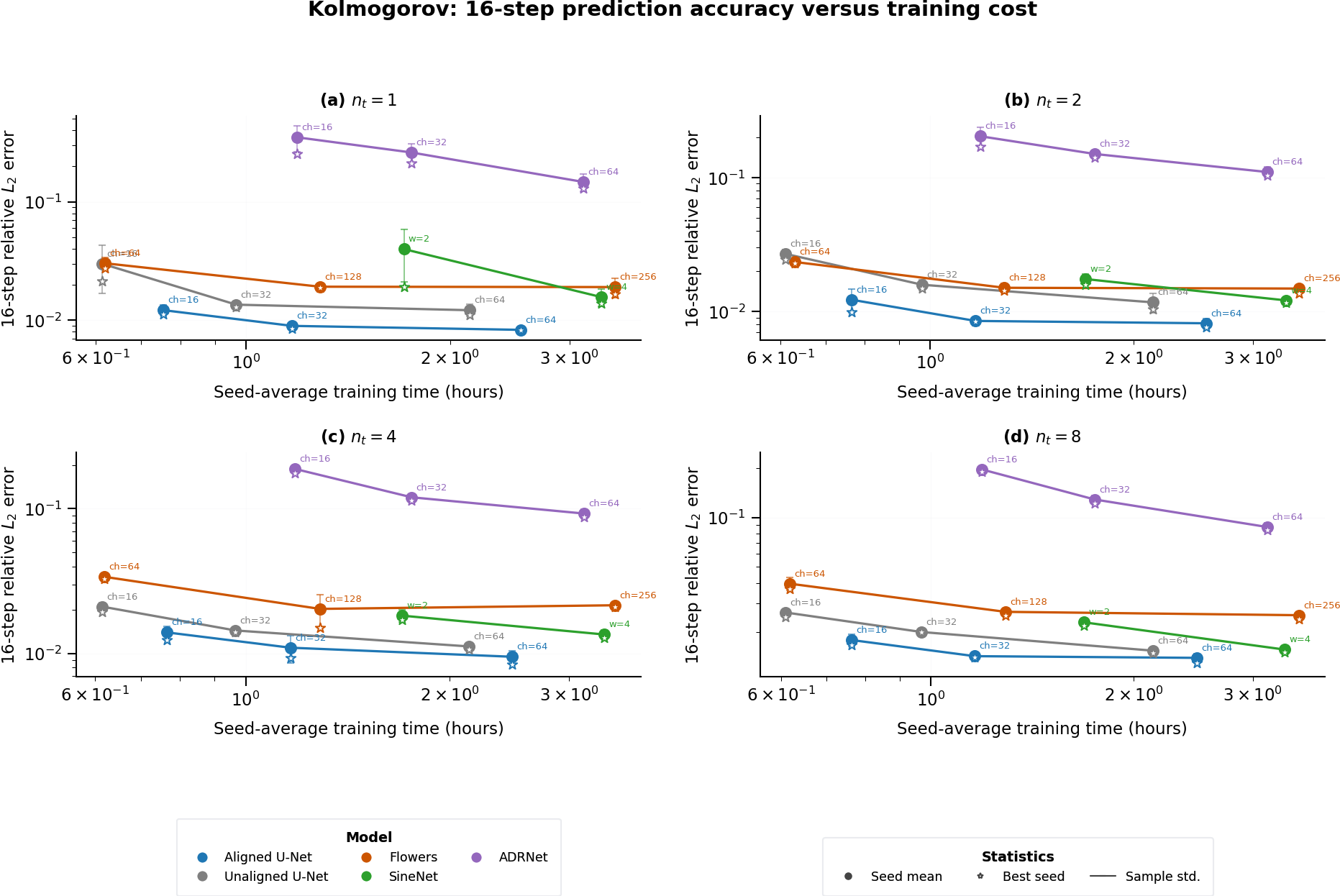}
\caption{\textbf{Kolmogorov 16-step accuracy--cost comparison with SineNet, FLOWERS, and ADRNet.} Relative $L_2$ error after 16 stored-data forecast steps versus seed-average wall-clock training time for endpoint-prediction models with outer intervals $n_t\in\{1,2,4,8\}$. Panels (a)--(d) correspond to increasing $n_t$. Filled circles show seed means, open stars show the best seed, and error bars show sample standard deviations. Curves connect tested sizes within a model family and represent model-family scaling rather than filtered Pareto fronts. Labels $\mathrm{ch}=x$ give hidden width for the U-Net, FLOWERS, and ADRNet families; labels $w=x$ give the number of SineNet waves, with its finest-resolution width fixed at 16 channels. All configurations use endpoint prediction and the common 48-epoch supervised protocol. The aligned U-Net provides the strongest overall accuracy--cost region.}
\label{fig:app_kolmogorov_16step_flowers_sinenet}
\end{figure*}

\begin{figure*}[t]
\centering
\includegraphics[width=\textwidth]{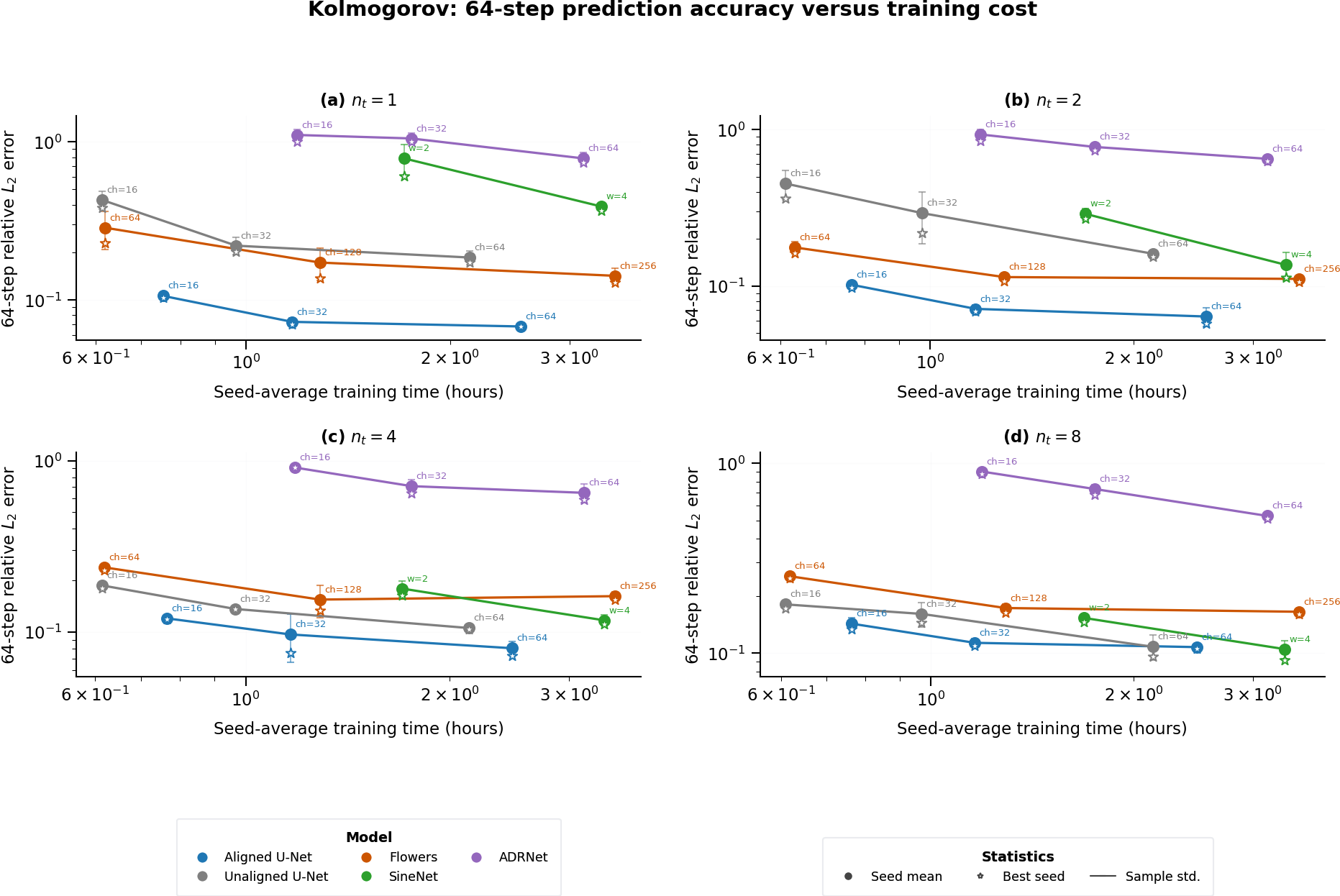}
\caption{\textbf{Kolmogorov 64-step accuracy--cost comparison with SineNet, FLOWERS, and ADRNet.} Relative $L_2$ error after 64 stored-data forecast steps for the same endpoint-prediction configurations shown in Fig.~\ref{fig:app_kolmogorov_16step_flowers_sinenet}. Plotting conventions are unchanged. Architecture-dependent differences increase after autoregressive composition. ADRNet remains behind the unaligned U-Net throughout the tested sweep, FLOWERS improves upon some unaligned-U-Net operating points but does not reach the aligned-U-Net region, and four-wave SineNet becomes competitive with the aligned U-Net only at $n_t=8$ and at higher training cost.}
\label{fig:app_kolmogorov_64step_flowers_sinenet}
\end{figure*}

\begin{figure*}[t]
\centering
\includegraphics[width=\textwidth]{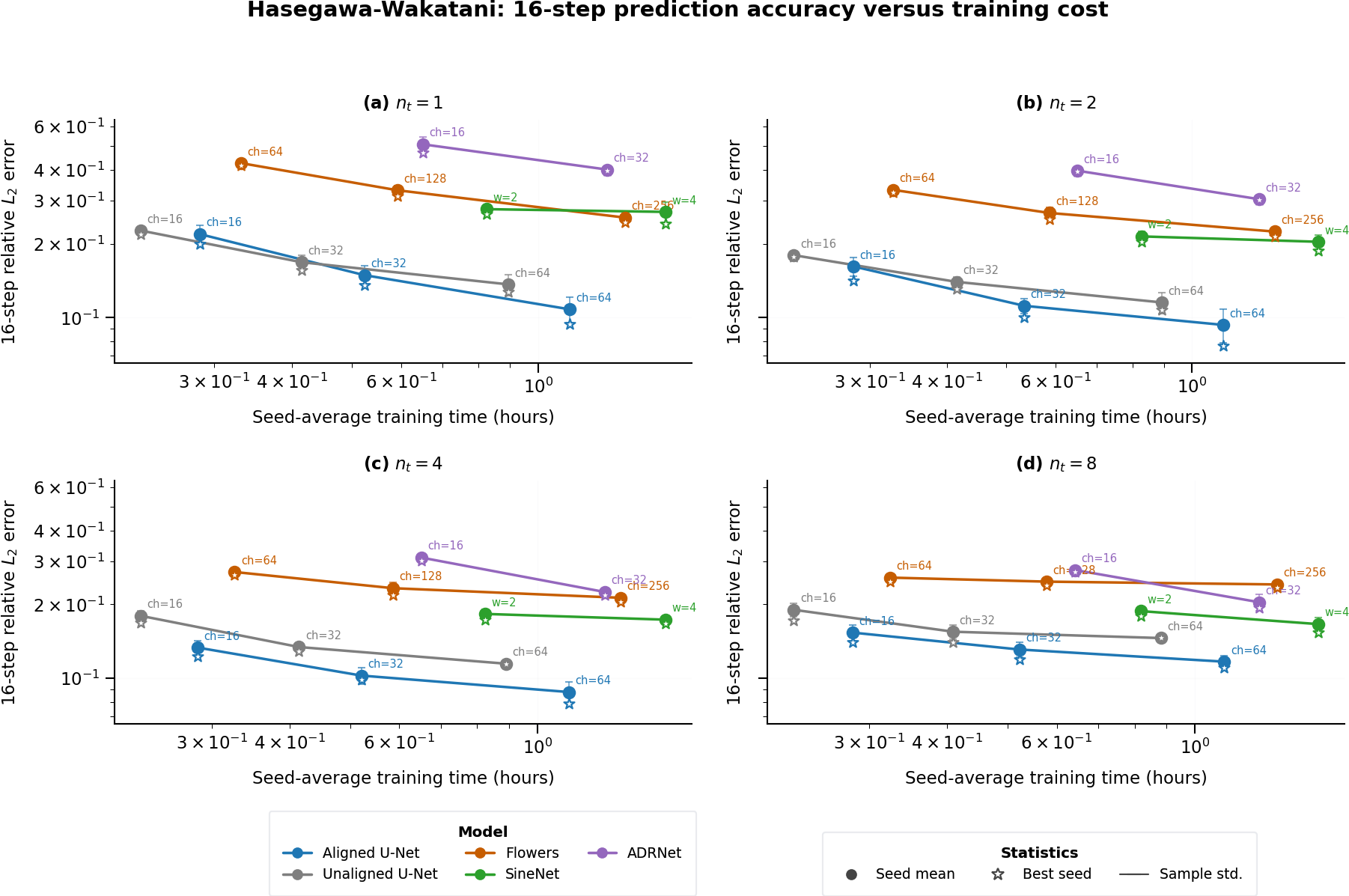}
\caption{\textbf{Hasegawa--Wakatani 16-step accuracy--cost comparison with SineNet, FLOWERS, and ADRNet.} Relative $L_2$ error after 16 stored-data forecast steps versus seed-average wall-clock training time for endpoint-prediction models with outer intervals $n_t\in\{1,2,4,8\}$. Panels (a)--(d) correspond to increasing $n_t$. Filled circles show seed means, open stars show the best seed, and error bars show sample standard deviations. Curves connect tested sizes within each family and represent model-family scaling rather than filtered Pareto fronts. Labels $\mathrm{ch}=x$ denote hidden width for the U-Net, FLOWERS, and ADRNet families; labels $w=x$ denote SineNet wave count, with 16 finest-resolution channels used for both SineNet variants. All models use endpoint prediction and the common 48-epoch supervised protocol. The aligned U-Net provides the strongest measured accuracy--cost region in every panel; unlike in Kolmogorov flow, none of the alternative architectures reaches this region at the longest tested prediction interval.}
\label{fig:app_hw_16step_flowers_sinenet}
\end{figure*}

Figures~\ref{fig:app_kolmogorov_16step_flowers_sinenet} and~\ref{fig:app_kolmogorov_64step_flowers_sinenet} compare the endpoint-prediction models after 16 and 64 autoregressive prediction steps on Kolmogorov flow. Figure~\ref{fig:app_hw_16step_flowers_sinenet} reports the corresponding 16-step comparison for Hasegawa--Wakatani turbulence.

Across both systems, increasing hidden width, or increasing SineNet from two to four waves, generally improves prediction accuracy at a higher measured training cost. The aligned U-Net provides the strongest overall accuracy--cost trade-off across the tested prediction intervals and rollout lengths. In most comparisons, it attains substatntially lower errors, often by factors of two or more, than the alternative architectures at equal or lower training cost. Its advantage generally becomes more pronounced after longer autoregressive composition, where differences in transition-level accuracy accumulate over the rollout.

The relative performance of the competing architectures depends strongly on the prediction interval. Considering the lowest seed-mean error within each tested model family, after 16 prediction steps at $n_t=1$, SineNet, FLOWERS, and ADRNet have respectively $1.89$, $2.30$, and $17.69$ times the error of the aligned U-Net. At $n_t=2$, the corresponding ratios are $1.48$, $1.82$, and $13.46$. SineNet becomes progressively more competitive as the prediction interval increases: its 16-step error ratio relative to the aligned U-Net decreases to $1.43$ at $n_t=4$ and $1.12$ at $n_t=8$. This trend indicates that distributing a forecast transition across several sequential U-shaped hierarchies is most useful when each prediction spans a larger physical-time interval.

The longer rollout further distinguishes the model families. After 64 prediction steps, the best SineNet error decreases from $5.74$ times the aligned-U-Net error at $n_t=1$ to $2.14$ at $n_t=2$, $1.46$ at $n_t=4$, and $0.98$ at $n_t=8$, where four-wave SineNet is marginally more accurate than the aligned U-Net but remains more expensive to train. FLOWERS exhibits a different dependence on $n_t$: its best 64-step error remains between $1.54$ and $2.09$ times the aligned-U-Net error, with the closest comparison occurring at $n_t=8$. ADRNet remains substantially less accurate throughout, although its relative gap narrows as $n_t$ increases: its best 64-step error decreases from $11.56$ times the aligned-U-Net error at $n_t=1$ to $10.18$, $8.07$, and $4.91$ times at $n_t=2$, $4$, and $8$, respectively.

These results distinguish the presence of learned warping from its architectural placement. Applying warping throughout a model, either as a full-resolution state-transition mechanism in ADRNet or as the general within-level spatial mixer in FLOWERS, does not by itself yield a favorable accuracy--cost trade-off. Within the tested configurations, learned transport is most effective when used selectively to correct the correspondence mismatch between input-time encoder features and future-oriented decoder features, while conventional multiresolution convolutional processing is retained elsewhere in the network.

\subsubsection{Kolmogorov flow}
The aligned U-Net's advantage is already apparent after 16 prediction steps and generally becomes more consequential after 64-step autoregressive composition. The principal system-specific trend is the increasing competitiveness of SineNet as the prediction interval grows.

At $n_t=2$, increasing the aligned U-Net width from 16 to 64 channels reduces the 16-step seed-mean error from $1.22\times10^{-2}$ to $8.17\times10^{-3}$, while increasing seed-averaged training time from 0.77 to 2.56 hours. Over a comparable cost range, FLOWERS improves from $2.34\times10^{-2}$ with 64 channels to $1.48\times10^{-2}$ with 256 channels, while the four-wave SineNet reaches $1.21\times10^{-2}$ after 3.36 hours. Thus, even the largest tested FLOWERS and SineNet configurations remain less accurate than the 16-channel aligned U-Net at this prediction interval, despite requiring approximately 4.6 and 4.4 times as much training time, respectively. The 64-channel ADRNet remains substantially less accurate, reaching a mean error of $1.10\times10^{-1}$ after 3.15 hours.

The ordering becomes less pronounced at larger prediction intervals. At $n_t=8$, the four-wave SineNet attains a 16-step mean error of $1.57\times10^{-2}$, compared with $1.40\times10^{-2}$ for the 64-channel aligned U-Net and $1.54\times10^{-2}$ for the 64-channel unaligned U-Net. SineNet therefore approaches U-Net accuracy in this regime, although its 3.35-hour training time remains higher than the 2.48 hours required by the aligned U-Net and the 2.14 hours required by the unaligned U-Net. The two-wave SineNet is less competitive, with an error of $2.30\times10^{-2}$. The difference between the two- and four-wave configurations supports the interpretation that SineNet benefits specifically from distributing a larger forecast transition across more waves.

The distinction is stronger after 64 autoregressive steps. At $n_t=1$, the aligned U-Net obtains mean errors of $1.06\times10^{-1}$, $7.26\times10^{-2}$, and $6.79\times10^{-2}$ at widths 16, 32, and 64, respectively. The corresponding FLOWERS errors are $2.86\times10^{-1}$, $1.72\times10^{-1}$, and $1.42\times10^{-1}$, while the four-wave SineNet reaches $3.90\times10^{-1}$. At this short interval, composing multiple waves does not provide a favorable accuracy--cost trade-off: the four-wave model requires 3.34 training hours but remains less accurate than even the 16-channel unaligned U-Net, which requires 0.61 hours.

At $n_t=8$, by contrast, the four-wave SineNet achieves the lowest 64-step seed-mean error in the comparison, $1.05\times10^{-1}$, narrowly below the 64-channel aligned U-Net at $1.08\times10^{-1}$. This gain comes at a higher training cost, 3.35 hours for SineNet compared with 2.48 hours for the aligned U-Net. The two-wave SineNet reaches $1.53\times10^{-1}$, again showing that additional waves are most useful when a forecast transition spans a larger physical-time interval. FLOWERS is less competitive in this regime: its best tested mean error is $1.65\times10^{-1}$ at 256 channels and 3.51 training hours.

ADRNet remains substantially less accurate across the Kolmogorov-flow intervals and rollout lengths. Its 64-channel model produces 16-step mean errors between $8.76\times10^{-2}$ and $1.47\times10^{-1}$ and 64-step errors between $5.29\times10^{-1}$ and $7.85\times10^{-1}$, while requiring approximately 3.15 training hours. The particularly large long-rollout errors indicate that inaccuracies introduced by its full-resolution state-transition blocks accumulate rapidly under autoregressive composition.

\subsubsection{Hasegawa--Wakatani turbulence}
The Hasegawa--Wakatani results differ principally in that the competing architectures remain separated from the aligned U-Net even at the longest tested interval. Four-wave SineNet consistently improves upon the two-wave configuration, and its relative gain is largest at $n_t=8$, but the improvement is insufficient to reach the aligned-U-Net accuracy--cost region.

At $n_t=8$, the four-wave SineNet obtains a 16-step seed-mean error of $0.1662$, compared with $0.1535$ for the 16-channel aligned U-Net and $0.1169$ for the 64-channel aligned U-Net. It also requires approximately 1.58 hours of training, compared with 0.283 hours for the 16-channel aligned model and 1.11 hours for the 64-channel aligned model. Thus, additional waves become more useful as the prediction interval grows, as in Kolmogorov flow, but the resulting improvement is smaller relative to the aligned U-Net.

FLOWERS and ADRNet remain more clearly separated. At $n_t=4$, the 256-channel FLOWERS model obtains a seed-mean error of $0.2127$ after approximately 1.36 hours of training, whereas the 64-channel aligned U-Net reaches $0.0880$ after approximately 1.12 hours. The aligned model therefore reduces the error by about 59\% while also requiring less training time. At the same interval, the 32-channel ADRNet obtains an error of $0.2247$ after approximately 1.28 hours, compared with $0.1026$ after approximately 0.522 hours for the width-matched aligned U-Net. ADRNet is therefore more than twice as inaccurate while requiring roughly 2.5 times as much training time.

Unlike in the Kolmogorov-flow comparison, none of the tested SineNet, FLOWERS, or ADRNet configurations enters the aligned-U-Net accuracy--cost region on Hasegawa--Wakatani turbulence. The persistent separation suggests that, for this system, reducing the temporal increment through sequential waves or applying learned transport throughout the state-transition operator does not compensate for the correspondence mismatch as effectively as direct skip alignment.

\section{Physical Interpretation and Hierarchical Structure of Learned Skip Displacements}
\label{app:learned_displacement_diagnostics}

The alignment ablations above establish that decoder-predicted displacement improves forecast accuracy. We next examine whether the magnitude of the learned correspondence correction is related to the advective scale of the underlying dynamics. This analysis is a diagnostic of the learned alignment fields, not a claim that latent-feature displacement recovers the physical flow map pointwise.

\paragraph{Models and learned-displacement statistic.}
We analyze 32-hidden-channel endpoint models with decoder-predicted, channel-shared alignment at all four skip resolutions. Channel-shared alignment is used here because it supplies one two-component displacement field per resolution and therefore permits a direct spatial diagnostic. For each selected source-to-endpoint pair, the signed sampling offsets applied to the encoder skip are converted from normalized grid-sampling coordinates to fractions of the corresponding physical domain extents. We then form the pointwise Euclidean magnitude and average over spatial positions. The plotted markers show means over trained seeds and the error bars show sample standard deviations. Models were trained with seeds 2, 12, and 22. The previously identified $n_t=1$, seed-22 displacement outlier is excluded from this diagnostic, so the $n_t=1$ statistics use two seeds while the remaining horizons use all three.

The outer interval $n_t$ has the same definition as elsewhere in the paper. One complete model invocation advances $n_t$ stored-data intervals. The interval represented by one stored frame is $1/32$ nondimensional time units for Kolmogorov flow and $0.5$ nondimensional time units for HW, so the physical prediction intervals are respectively
\begin{equation}
\Delta t_{\mathrm{K}}=\frac{n_t}{32},
\qquad
\Delta t_{\mathrm{HW}}=0.5n_t.
\label{eq:displacement_physical_intervals}
\end{equation}

\paragraph{Equation-derived finite-time displacement.}
For each evaluated interval, we construct an independent advective reference from the corresponding sequence of ground-truth states. For Kolmogorov flow, the streamfunction is recovered spectrally from vorticity using
\begin{equation}
\nabla^2\psi=-\omega,
\qquad
\mathbf{u}=(\partial_{x_2}\psi,-\partial_{x_1}\psi),
\label{eq:kolmogorov_displacement_velocity}
\end{equation}
with the zero Fourier mode of $\psi$ set to zero. For HW, the reference velocity is the potential-generated drift
\begin{equation}
\mathbf{v}_E=(\partial_z\phi,-\partial_x\phi),
\label{eq:hw_displacement_velocity}
\end{equation}
with component order matched to the spatial-array and Poisson-bracket convention used throughout the implementation.

The reference displacement is a finite-time departure-point displacement rather than instantaneous velocity multiplied by $\Delta t$. For every endpoint-grid coordinate $\mathbf{x}$, we integrate the characteristic backward from the prediction endpoint $t_1$ to its source time $t_0$,
\begin{equation}
\frac{d\mathbf{X}}{dt}=\mathbf{v}(\mathbf{X}(t),t),
\qquad
\mathbf{X}(t_1)=\mathbf{x},
\qquad
\boldsymbol{\delta}_{\mathrm{eq}}(\mathbf{x})=
\mathbf{X}(t_0)-\mathbf{x}.
\label{eq:backward_characteristic_displacement}
\end{equation}
This backward departure-point convention matches the sampling direction of the learned warp: an endpoint location retrieves the corresponding source-time feature. Characteristics are integrated by fourth-order Runge--Kutta with eight substeps per stored-data interval. The velocity is linearly interpolated in time between adjacent ground-truth frames and bilinearly interpolated in space. Coordinates are wrapped periodically during integration, and the final displacement uses the minimum periodic difference along each domain direction.

For domain lengths $(L_1,L_2)$, the signed components are normalized as $\widehat{\delta}_i=\delta_i/L_i$. At the finest level, the reported reference magnitude is
\begin{equation}
d_{\mathrm{eq},0}
=
\left\langle
\sqrt{\widehat{\delta}_{1,0}^2+\widehat{\delta}_{2,0}^2}
\right\rangle_{\mathbf{x}},
\label{eq:equation_displacement_magnitude}
\end{equation}
where $\langle\cdot\rangle_{\mathbf{x}}$ denotes a spatial average. To construct references at coarser feature resolutions, we recursively apply nonoverlapping $2\times2$ average pooling to the \emph{signed components} before forming the magnitude,
\begin{equation}
\widehat{\delta}_{i,\ell+1}
=\mathcal{P}_{2\times2}(\widehat{\delta}_{i,\ell}),
\qquad
d_{\mathrm{eq},\ell}
=
\left\langle
\sqrt{\widehat{\delta}_{1,\ell}^2+\widehat{\delta}_{2,\ell}^2}
\right\rangle_{\mathbf{x}}.
\label{eq:coarse_equation_displacement}
\end{equation}
Pooling signed components before taking their norm permits cancellation of unresolved, oppositely directed motion and measures the net displacement represented at each coarser resolution. For the plotted equation curve we show the finest-level reference, which is the direct comparison for the finest learned skip and the most direct representation of the physical advective scale.

\begin{figure*}[t]
\centering
\includegraphics[width=\textwidth]{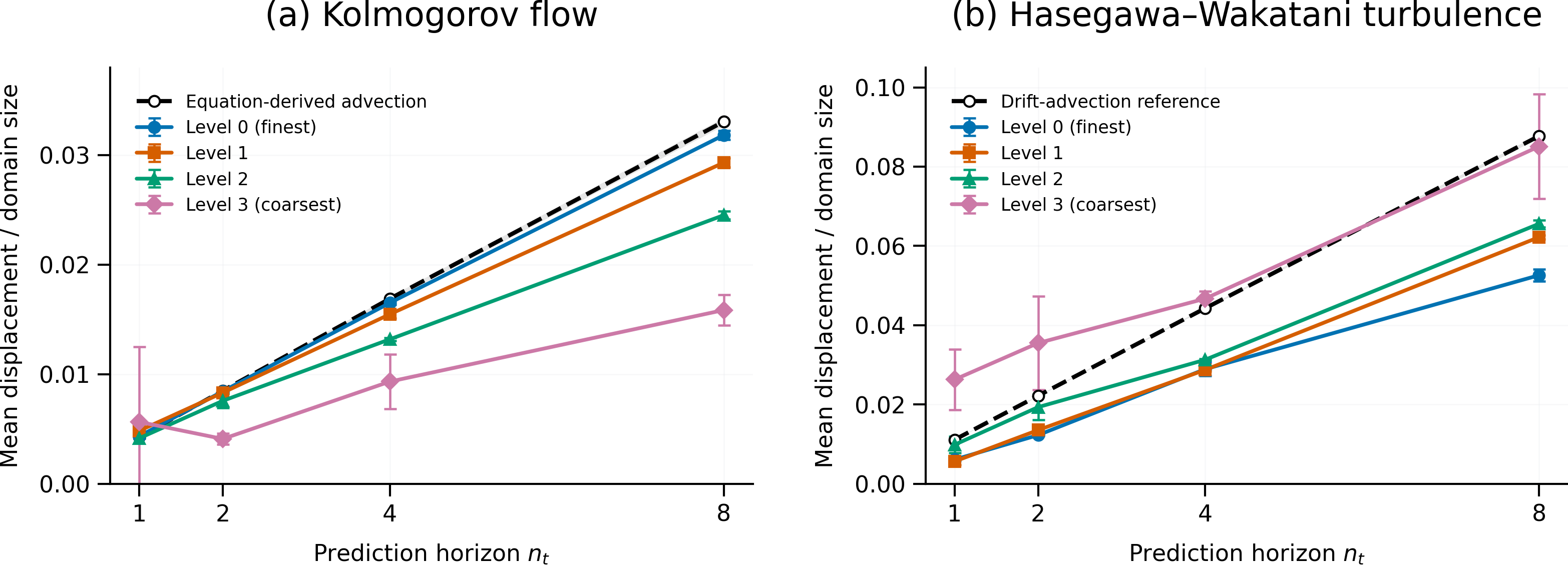}
\caption{\textbf{Learned skip displacement compared with equation-derived advection.} Mean displacement magnitude, normalized by the domain size, as a function of the single-step prediction horizon $n_t$ for \textbf{(a)} Kolmogorov flow and \textbf{(b)} Hasegawa--Wakatani turbulence. The panels use different vertical scales. Solid colored curves show decoder-predicted, channel-shared displacements at skip-resolution levels $\ell=0,\ldots,3$, with $\ell=0$ the finest. Markers and error bars show the mean and sample standard deviation across trained seeds. The black dashed curve shows the equation-derived finite-time advective displacement over the same source-to-endpoint interval. For Kolmogorov flow, whose single predicted field is vorticity and whose nonlinear transport is governed by the velocity recovered from that field, the finest-level learned displacement closely tracks the equation-derived reference. For HW, the dashed curve is instead a drift-advection reference for density and vorticity, not an exact displacement target for the jointly represented $(n,\phi)$ state: $n$ and $\omega=\nabla_\perp^2\phi$ are directly transported by the potential-generated drift, whereas $\phi$ is related nonlocally to the transported vorticity and is not directly self-advected because $[\phi,\phi]=0$. A channel-shared latent displacement may therefore be smaller than the density drift-advection reference while still providing an appropriate correspondence correction for the coupled representation. Time indices 64 and 16 are shown for Kolmogorov flow and HW, respectively; the alternate evaluated times give nearly identical displacement magnitudes and the same qualitative relationships.}
\label{fig:learned_vs_equation_displacement}
\end{figure*}

\paragraph{Representative trajectory times.}
We evaluated these statistics at two trajectory times for each system: time indices 16 and 64 for Kolmogorov flow, and time indices 4 and 16 for HW. The displacement magnitudes are insensitive to this choice. Across common horizons and resolution levels, the two HW evaluations differ by approximately $0.2\%$ on average and at most $0.6\%$; the two Kolmogorov evaluations differ by approximately $3.9\%$ on average and at most $7.5\%$, without changing the hierarchy-dependent trends or learned-to-equation relationships. Figure~\ref{fig:learned_vs_equation_displacement} therefore shows time index 64 for Kolmogorov flow and time index 16 for HW as representative examples.

\paragraph{Kolmogorov flow.}
At the finest skip resolution, the learned displacement closely follows the equation-derived displacement over all tested horizons. At the representative time index 64, the learned-to-reference ratios are approximately $1.02$, $0.99$, $0.98$, and $0.96$ for $n_t=1,2,4,$ and $8$, respectively. Thus, although the alignment module is given neither the velocity nor the equation-derived flow map, its finest-resolution correspondence correction recovers the characteristic advective scale to within a few percent.

The learned displacement becomes progressively smaller relative to the physical reference at deeper skip resolutions for $n_t\geq2$. This shows that the learned correction is hierarchy dependent rather than a copy of one displacement field across resolutions. One plausible explanation is that fine encoder features retain a more direct spatial representation of the input vorticity, whereas deeper features are spatially coarser and have undergone more extensive nonlinear transformation before decoder fusion. Their optimal latent correspondence therefore need not span the full material displacement represented by the finest physical field. This interpretation is consistent with, but not uniquely established by, the observed depth dependence. The coarsest level is also more seed dependent, particularly at the shortest interval.

\paragraph{Hasegawa--Wakatani turbulence.}
The HW results show a different relationship between learned and equation-derived displacement. At levels 0--2, the channel-shared learned shifts are generally below the drift-advection reference; at the finest level they are approximately $55$--$65\%$ of that reference across the tested horizons. This difference should not be interpreted as failure to recover a prescribed target. The reported reference is the backward displacement generated by the potential-derived $\mathbf{E}\times\mathbf{B}$ drift. In the HW equations, this drift directly transports density $n$ and vorticity $\omega=\nabla_\perp^2\phi$ through the brackets $[\phi,n]$ and $[\phi,\omega]$. The learned state, however, contains $(n,\phi)$ rather than $(n,\omega)$. Potential is obtained nonlocally from vorticity through the elliptic relation, and it has no direct self-advection term because $[\phi,\phi]=0$. Its spatial correspondence therefore need not match the material displacement of density.

The shared alignment predictor must provide one offset for all latent channels at a given resolution, including features associated with both physical fields and their coupled multiscale combinations. A learned displacement below the density drift-advection reference is therefore physically plausible: it can represent a correspondence compromise for the complete latent skip rather than an inaccurate estimate of density transport. Unlike Kolmogorov flow, HW does not show a systematic decrease of learned magnitude with hierarchy depth. This is also plausible because its skip correspondence reflects the joint effects of feature resolution, nonlocal coupling between $\omega$ and $\phi$, and the heterogeneous correspondence requirements of the two-field state.

\paragraph{Relation to per-channel alignment.}
The contrast between the systems provides a possible mechanistic motivation for channel-specific correspondence. Kolmogorov forecasting uses one physical state field, and the finest channel-shared displacement closely follows its dominant advective scale. HW forecasting instead uses a coupled $(n,\phi)$ state whose components do not share an identical direct material-advection relation. A single shared offset must serve this heterogeneous latent representation, whereas per-channel alignment permits features associated with different state components, structures, and scales to retrieve information from different source locations. This interpretation is consistent with the matched architecture ablations, in which per-channel alignment improves over shared alignment. The scalar shared-displacement diagnostic does not identify individual latent channels with $n$ or $\phi$, however, and therefore supports this explanation qualitatively rather than establishing it causally.

\paragraph{Scope.}
Agreement in characteristic magnitude does not establish pointwise recovery of the physical flow map. The learned offsets act on latent features and can incorporate correspondence corrections arising from deformation, nonlocal coupling, unresolved motion, and representation-dependent structure. Conversely, prescribing the equation-derived field would require a known velocity and finite-time characteristic integration and would impose material advection as the correspondence target for every latent channel. Decoder-predicted alignment remains applicable when the equations or advecting velocity are unavailable and allows the optimal latent correspondence to differ from physical tracer motion.

\section{Three-dimensional isotropic-turbulence experiments} \label{app:3d_isotropic_turbulence}

\paragraph{Physical System and Dataset.}
To test alignment on a three-dimensional system with vortex stretching, we additionally evaluate aligned and unaligned U-Nets on forced three-dimensional homogeneous isotropic turbulence using the dataset introduced by FactFormer~\citep{li2023factformer}. The dataset was generated by direct numerical simulation in the triply periodic domain $\Omega=(0,2\pi)^3$ using the spectral Galerkin solver from \texttt{spectralDNS}~\citep{mortensen2016high}. The velocity $\mathbf{u}$ and pressure $p$ satisfy the forced incompressible Navier--Stokes equations \begin{align} \frac{\partial \mathbf{u}}{\partial t} +(\mathbf{u}\cdot\nabla)\mathbf{u} &= -\frac{1}{\rho}\nabla p +\nu\nabla^2\mathbf{u} +\mathbf{f}, \label{eq:app_3d_isotropic_momentum}\\ \nabla\cdot\mathbf{u}&=0, \label{eq:app_3d_isotropic_incompressibility} \end{align} with periodic boundary conditions in all three spatial directions. Here, $\rho$ is the constant fluid density, $\nu$ is the kinematic viscosity, and $\mathbf{f}$ is the large-scale external forcing used to maintain statistically stationary homogeneous isotropic turbulence. The initial conditions follow Rogallo~\citep{rogallo1981numerical}, while the forcing configuration follows Lamorgese et al.~\citep{lamorgese2005direct}, as specified by the source dataset. Written in vorticity form, the dynamics contain the term $(\boldsymbol{\omega}\cdot\nabla)\mathbf{u}$, where $\boldsymbol{\omega}=\nabla\times\mathbf{u}$, which represents vortex stretching and vanishes in the corresponding two-dimensional dynamics.

The simulation has Taylor-scale Reynolds number $\mathrm{Re}_{\lambda}=84$, where \begin{equation} \mathrm{Re}_{\lambda} = \frac{u_{\mathrm{rms}}\lambda}{\nu}, \qquad \lambda = \sqrt{\frac{15\nu u_{\mathrm{rms}}^2}{\varepsilon}}, \end{equation} with $u_{\mathrm{rms}}$ denoting the root-mean-square value of one velocity component and $\varepsilon$ the mean kinetic-energy dissipation rate. Each stored state contains the pressure and three velocity components on a $60\times60\times60$ grid. The source dataset contains 1,000 training trajectories and 100 test trajectories, each comprising 20 frames over one simulation-time unit. The numerical solver uses a time step of $0.005$, while the stored data have a frame interval of $0.05$.

\paragraph{Models and Training Protocol.}
We compare aligned and unaligned three-dimensional U-Nets with three resolution levels. The models have 16 or 32 hidden channels at the finest resolution and use a channel-expansion factor of two between successive resolution levels. All models use a learning rate of $3\times10^{-3}$ and relative $L_2$ loss for both training and evaluation. We consider outer prediction intervals $n_t\in\{2,4\}$ and evaluate the relative $L_2$ error after eight stored-data steps. Each configuration is evaluated using seeds 2, 12, and 22 and is trained on a single NVIDIA B200 GPU. To approximately match the measured cost of aligned and unaligned models of the same width, the aligned models are trained for 16 epochs and the unaligned models for 22 epochs.

\begin{figure*}[t]
\centering
\includegraphics[width=\textwidth]{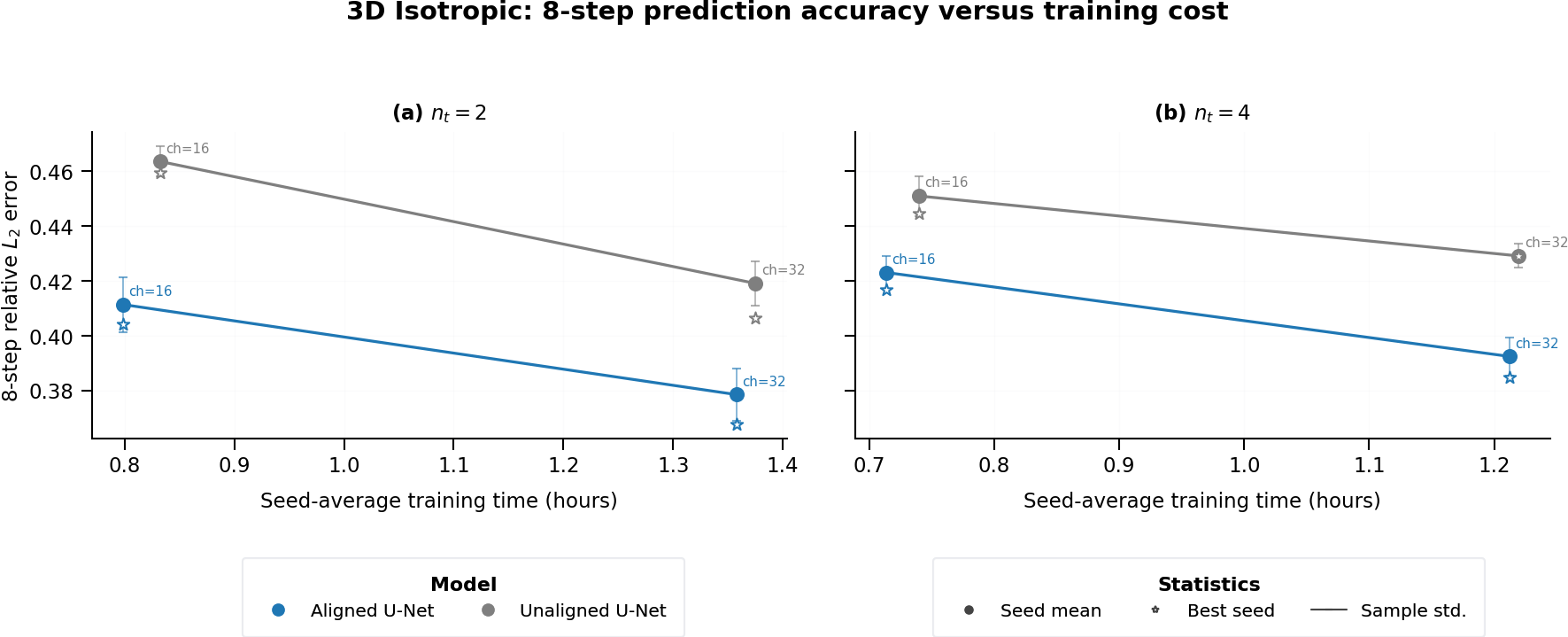}
\caption{\textbf{Alignment on three-dimensional isotropic turbulence.} Eight-step relative $L_2$ error versus seed-average wall-clock training time for outer prediction intervals (a) $n_t=2$ and (b) $n_t=4$. Aligned and unaligned three-dimensional U-Nets use finest-resolution widths of 16 and 32 channels. Aligned models are trained for 16 epochs and unaligned models for 22 epochs to approximately match the measured training costs of each same-width pair. Filled circles show seed means, open stars show the best seed, and error bars show sample standard deviations over seeds 2, 12, and 22. Alignment improves every matched-width comparison. Moreover, at both prediction intervals, the 16-channel aligned model slightly outperforms the 32-channel unaligned model while requiring approximately $42\%$ less measured training time.}
\label{fig:app_3d_isotropic_alignment}
\end{figure*}

All models use a base learning rate of $3\times10^{-3}$ and are trained on a single NVIDIA B200 GPU. To obtain closely matched measured training costs for each aligned--unaligned width pair, aligned models are trained for 16 epochs and unaligned models for 22 epochs. Final statistics use seeds 2, 12, and 22. Filled markers in Fig.~\ref{fig:app_3d_isotropic_alignment} show seed means, error bars show sample standard deviations, and open stars show the best completed seed.

\paragraph{Accuracy–Cost Results.}
Alignment improves the measured accuracy--training-cost trade-off at both prediction intervals. At $n_t=2$, the 16-channel aligned model obtains an eight-step seed-mean error of $0.4114\pm0.0101$, compared with $0.4636\pm0.0056$ for the similarly priced 16-channel unaligned model. The 32-channel aligned and unaligned errors are $0.3785\pm0.0094$ and $0.4191\pm0.0081$, respectively. At $n_t=4$, the corresponding errors are $0.4231\pm0.0060$ versus $0.4510\pm0.0073$ at 16 channels and $0.3925\pm0.0070$ versus $0.4291\pm0.0044$ at 32 channels. Thus, alignment reduces the seed-mean error by approximately 6--11\% across the four matched-width comparisons.

The width comparison gives a complementary interpretation of this gain. At both $n_t=2$ and $n_t=4$, the 16-channel aligned model is slightly more accurate than the 32-channel unaligned model: $0.4114$ versus $0.4191$ at $n_t=2$ and $0.4231$ versus $0.4291$ at $n_t=4$. The narrower aligned model also requires substantially less training time. At $n_t=2$, its seed-average training time is $0.799$ hours, compared with $1.375$ hours for the 32-channel unaligned model; at $n_t=4$, the corresponding times are $0.714$ and $1.220$ hours. Thus, alignment allows a model with half the finest-resolution width to match or slightly improve upon the accuracy of the wider unaligned model while reducing measured training time by approximately $42\%$. These results extend the principal alignment trend to a three-dimensional turbulent system with vortex stretching and substantially more spatial degrees of freedom.

\section{Unresolved-state update time and prediction-time curriculum}
\label{app:reduced_observation_training_controls}

The persistent unresolved-state mechanism introduces two training choices that become especially consequential as the observed spatial information is reduced: the internal predicted time from which the unresolved component is copied, and the temporary enlargement of the prediction interval at the beginning of training. We isolate both effects in Kolmogorov flow. These experiments use the same target-free equation-supervised setting as Appendix~\ref{app:reduced_observation_results_appendix}: direct output, one stored-data outer interval, eight internal intervals, 32 hidden channels, learning rate $5\times10^{-4}$, and seeds 2, 12, and 22. Unless the number of epochs is explicitly varied, training lasts 144 epochs. All tabulated uncertainties are sample standard deviations over the three seeds, and the seed minimum is reported separately to preserve the convention used for the reduced-observation results above.

\begin{figure*}[t]
\centering
\includegraphics[width=0.94\textwidth]{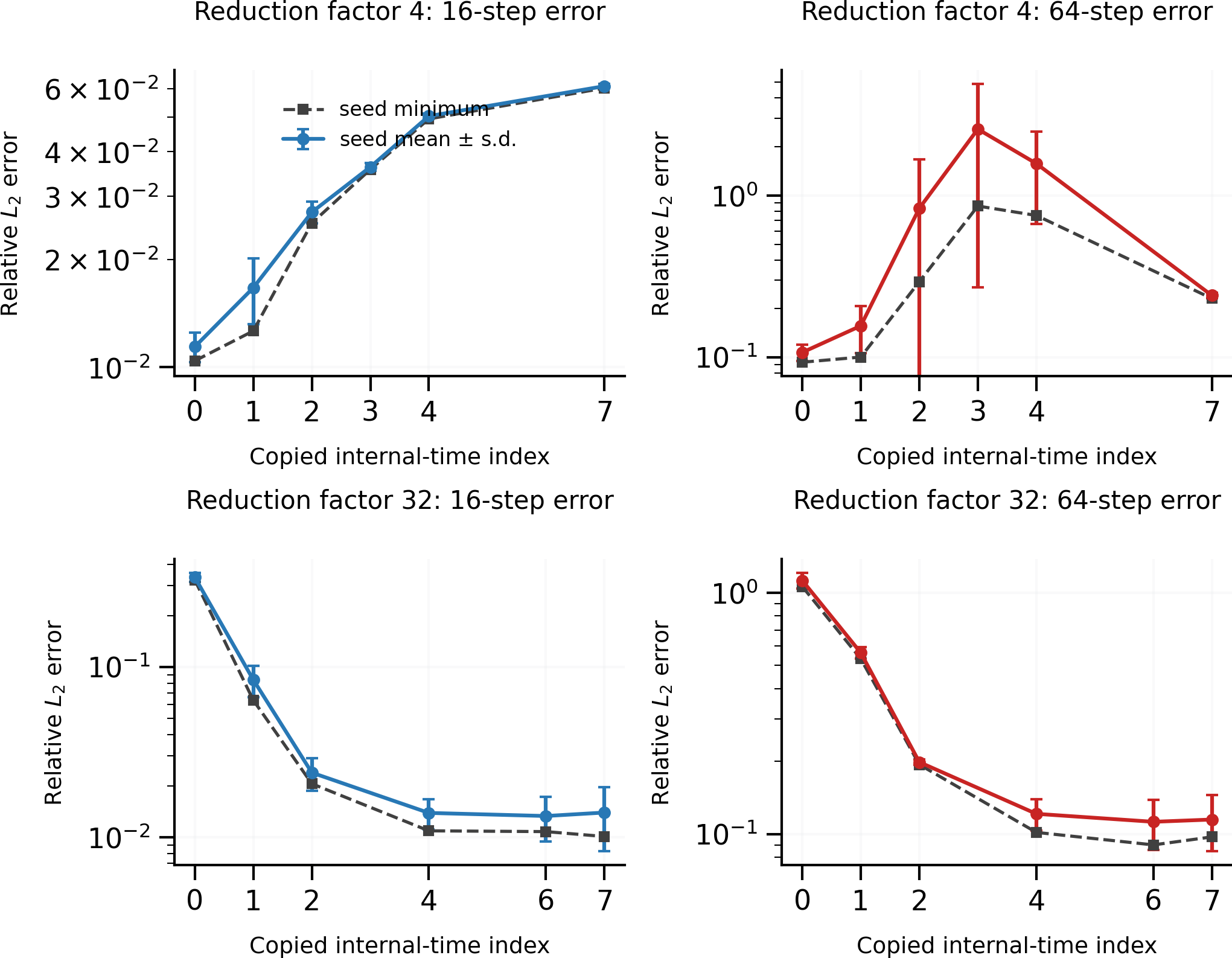}
\caption{\textbf{Dependence on the internal time used to update the persistent unresolved state.} Curves show seed means with sample-standard-deviation error bars; dashed curves show seed minima. At reduction factor 4, the earliest internal prediction is preferred because later unresolved components become spatially mismatched with the still informative low-resolution observation. At factor 32, the ordering reverses: later internal predictions allow missing scales to develop, and indices 4--7 form a broad low-error plateau. Logarithmic vertical axes expose both the well-performing and unstable regimes.}
\label{fig:copy_index_ablation}
\end{figure*}

\paragraph{Internal time used to update the unresolved state.}
For an internal prediction $\widehat{u}_j$, the persistent high-frequency component is formed as $h_j=\widehat{u}_j-\mathcal{R}_r(\widehat{u}_j)$, where $\mathcal{R}_r$ applies the same reduction and restoration operator used for the observed training state. Varying the copy index $j$ therefore changes the physical time represented by the prediction-supplied unresolved component while leaving the observed low-frequency state and all other training settings fixed. Figure~\ref{fig:copy_index_ablation} and Table~\ref{tab:copy_index_ablation} report 16-step and 64-step rollout errors for reduction factors 4 and 32.

\begin{table*}[t]
\centering
\scriptsize
\setlength{\tabcolsep}{5.0pt}
\caption{\textbf{Complete copy-index ablation for Kolmogorov reduced-observation training.} Every entry uses three seeds. Errors are relative $L_2$ rollout errors. Bold identifies the lowest seed mean within each reduction factor and evaluation horizon; differences among late indices at factor 32 are small relative to their seed variation.}
\label{tab:copy_index_ablation}
\begin{tabular}{cccccc}
\toprule
Reduction & Copy index & 16-step minimum & 16-step mean $\pm$ s.d. & 64-step minimum & 64-step mean $\pm$ s.d. \\
\midrule
4  & \textbf{0} & \textbf{0.0104} & \textbf{0.0114 $\pm$ 0.0011} & \textbf{0.0935} & \textbf{0.1074 $\pm$ 0.0126} \\
4  & 1 & 0.0126 & 0.0167 $\pm$ 0.0035 & 0.1006 & 0.1567 $\pm$ 0.0505 \\
4  & 2 & 0.0252 & 0.0271 $\pm$ 0.0019 & 0.2933 & 0.8324 $\pm$ 0.8356 \\
4  & 3 & 0.0357 & 0.0362 $\pm$ 0.0009 & 0.8599 & 2.5653 $\pm$ 2.2943 \\
4  & 4 & 0.0494 & 0.0503 $\pm$ 0.0009 & 0.7520 & 1.5713 $\pm$ 0.9026 \\
4  & 7 & 0.0602 & 0.0610 $\pm$ 0.0008 & 0.2312 & 0.2412 $\pm$ 0.0087 \\
\midrule
32 & 0 & 0.3243 & 0.3362 $\pm$ 0.0195 & 1.0599 & 1.1225 $\pm$ 0.0821 \\
32 & 1 & 0.0637 & 0.0839 $\pm$ 0.0177 & 0.5316 & 0.5631 $\pm$ 0.0306 \\
32 & 2 & 0.0206 & 0.0239 $\pm$ 0.0052 & 0.1939 & 0.1984 $\pm$ 0.0047 \\
32 & 4 & 0.0109 & 0.0139 $\pm$ 0.0028 & 0.1015 & 0.1212 $\pm$ 0.0182 \\
32 & \textbf{6} & 0.0108 & \textbf{0.0133 $\pm$ 0.0039} & \textbf{0.0901} & \textbf{0.1123 $\pm$ 0.0264} \\
32 & 7 & \textbf{0.0101} & 0.0139 $\pm$ 0.0057 & 0.0972 & 0.1148 $\pm$ 0.0299 \\
\bottomrule
\end{tabular}
\end{table*}

At reduction factor 4, index 0 is best at both evaluation horizons. Moving the copy point from index 0 to index 7 increases the mean 16-step error from $0.0114$ to $0.0610$, a factor of 5.4, and the mean 64-step error from $0.1074$ to $0.2412$, a factor of 2.2. Intermediate indices 2--4 are particularly unstable over 64 steps. This behavior is consistent with cross-scale desynchronization: a factor-4 observation retains substantial spatial structure, whereas the unresolved component copied from a later internal prediction has already been transported relative to that observed low-frequency field. Copying the earliest internal state minimizes this mismatch.

The trend reverses at factor 32. The mean 16-step error decreases from $0.3362$ at index 0 to $0.0133$ at index 6, and the mean 64-step error decreases from $1.1225$ to $0.1123$, corresponding to reductions of approximately 96\% and 90\%, respectively. Indices 4, 6, and 7 perform similarly relative to their seed variation, so the result supports a broad preference for later internal times rather than a uniquely optimal index. At this reduction, little fine spatial structure remains in the observation. The initial internal prediction consequently supplies an immature unresolved component, while later equation-constrained predictions have had sufficient modeled physical time for missing scales to develop.

Together, these sweeps identify a tradeoff between \emph{synchronization} and \emph{unresolved-scale development}. When the observation retains substantial spatial structure, temporal compatibility between its low-frequency component and the copied high-frequency component dominates. As retained spatial information decreases, sufficient model-generated evolution before the cache update becomes more important. The reversal between factors 4 and 32 therefore explains the resolution-dependent update choice rather than treating it as an unrelated tuned hyperparameter.

\paragraph{Prediction-time curriculum versus a larger training budget.}
We next separate the effect of the enhanced-time curriculum from the effect of additional optimization. ``Boost'' denotes an initial prediction-time multiplier of 10 that decays to 1; evaluation always uses the unmodified physical-time convention. The no-boost models use a multiplier of 1 throughout. Table~\ref{tab:curriculum_epoch_ablation} compares 144-epoch boosted training with no-boost training for 144 and 240 epochs at reduction factors 128 and 256. The factor-128 runs use decay parameter 20 and no added training noise. The factor-256 runs use decay parameter 30 and the same training-noise amplitude 0.1 as the spatial-mean-only regime reported above. In all cases the unresolved state is copied from the final internal time, index 7.

\begin{table*}[t]
\centering
\scriptsize
\setlength{\tabcolsep}{4.5pt}
\caption{\textbf{Prediction-time curriculum and training-budget controls at severe spatial reduction.} Each entry uses three seeds. ``Boost'' uses an initial prediction-time multiplier of 10 decayed to 1; ``no boost'' uses multiplier 1 throughout. At factor 128, longer no-boost training matches the boosted regime. At factor 256, the tested longer no-boost regime does not recover and is unstable; individual values for the divergent row are reported in the text.}
\label{tab:curriculum_epoch_ablation}
\begin{tabular}{clcccc}
\toprule
Reduction & Training regime & 16-step minimum & 16-step mean $\pm$ s.d. & 64-step minimum & 64-step mean $\pm$ s.d. \\
\midrule
128 & No boost, 144 epochs & 0.0478 & 0.0490 $\pm$ 0.0012 & 0.3669 & 0.4056 $\pm$ 0.0339 \\
128 & No boost, 240 epochs & 0.0134 & \textbf{0.0136 $\pm$ 0.0002} & \textbf{0.1058} & \textbf{0.1269 $\pm$ 0.0205} \\
128 & Boost, 144 epochs & \textbf{0.0125} & 0.0153 $\pm$ 0.0042 & 0.1097 & 0.1345 $\pm$ 0.0388 \\
\midrule
256 & No boost, 144 epochs & 0.8715 & 0.8880 $\pm$ 0.0227 & 1.3113 & 1.3623 $\pm$ 0.0720 \\
256 & No boost, 240 epochs & 0.8432 & 12.0726 $\pm$ 19.3338 & 3.0129 & 3555.7402 $\pm$ 6145.1684 \\
256 & Boost, 144 epochs & \textbf{0.0169} & \textbf{0.0242 $\pm$ 0.0063} & \textbf{0.1517} & \textbf{0.1947 $\pm$ 0.0383} \\
\bottomrule
\end{tabular}
\end{table*}

At factor 128, increasing no-boost training from 144 to 240 epochs reduces the mean 16-step error from $0.0490$ to $0.0136$ and the mean 64-step error from $0.4056$ to $0.1269$, reductions of 72.2\% and 68.7\%. The 240-epoch no-boost model is statistically comparable to the 144-epoch boosted model and has slightly lower seed-mean errors. Thus, at factor 128 the enhanced-time curriculum is not required for the final accuracy; a larger training budget provides an alternative route to constructing a useful unresolved state.

At factor 256, simply extending the tested no-boost training does not substitute for enhanced prediction time. The 144-epoch no-boost runs fail consistently, and the 240-epoch errors are strongly skewed: the individual 16-step errors are $0.9774$, $34.3972$, and $0.8432$, while the 64-step errors are $12.6404$, $10651.5674$, and $3.0129$ for seeds 2, 12, and 22. By contrast, the boosted 144-epoch regime obtains mean errors of $0.0242$ and $0.1947$ at 16 and 64 steps and remains successful across all three seeds. This comparison does not establish that no alternative optimizer or schedule could recover the mean-only regime without the boost. It shows that, under the tested optimization setup, increasing the modeled physical evolution time is substantially more effective than merely extending training.

The two reduction factors therefore distinguish optimization time from physical development time. At factor 128, where the restored observation retains a $2\times2$ spatial representation, additional optimization eventually reaches the same accuracy as the curriculum. At factor 256, the restored input contains only the spatial mean, and repeated optimization over the same short prediction interval does not reliably construct the missing nonconstant components. Temporarily increasing the prediction interval provides a direct opportunity for those components to develop under equation supervision. Because the learning-rate schedule is parameterized by the total epoch count, the 144- and 240-epoch experiments compare complete training budgets rather than identical schedules with only additional terminal updates. We therefore interpret the factor-256 result as evidence for the usefulness of the tested curriculum in the limiting mean-only regime, not as a universal necessity claim.

\paragraph{Scope and robustness interpretation.}
These controls show that the reduced-observation procedure is governed by a common mechanism but not by a single resolution-independent optimum. The dominant constraint changes as spatial information is removed: synchronization dominates at modest reduction, unresolved-scale development dominates at stronger reduction, and stabilization becomes important when no nonconstant observed mode remains. The factor-32 plateau across late copy indices and the factor-128 agreement between boosted and longer no-boost training indicate that the successful results do not depend on one isolated numerical setting. The spatial-mean-only factor-256 case remains the most specialized regime and is presented as a limiting demonstration rather than as evidence that curricula and perturbations are unnecessary at every observation level.

\end{document}